\documentclass[11pt]{article}
\usepackage{fullpage}
\usepackage{parskip}

\usepackage{amsmath,amssymb,amsthm}
\usepackage{mathtools}
\usepackage{bm}
\usepackage{bbm}
\usepackage{thm-restate}

\usepackage{booktabs}
\usepackage{enumitem}
\usepackage{graphicx}

\usepackage{xcolor}
\usepackage{xspace}
\usepackage{microtype}

\usepackage[english]{babel}
\usepackage[utf8x]{inputenc}
\usepackage[T1]{fontenc}
\usepackage{booktabs}
\usepackage{array}
\usepackage{subcaption}
\usepackage[lined,boxed,ruled,norelsize,linesnumbered]{algorithm2e}

\newtheorem{theorem}{Theorem}
\newtheorem{lemma}{Lemma}
\newtheorem{fact}{Fact}
\newtheorem{corollary}{Corollary}
\newtheorem{proposition}{Proposition}
\newtheorem{definition}{Definition}
\newtheorem{model}{Model}

\newtheorem{problem}{Problem}

\newtheorem{remark}{Remark}

\usepackage{hyperref}
\hypersetup{
  colorlinks=true,
  linkcolor=blue!70!black,
  citecolor=blue!70!black,
  urlcolor=blue!70!black
}

\newcommand{\defeq}{\coloneqq}

\newcommand{\R}{\mathbb{R}}

\newcommand{\N}{\mathbb{N}}
\newcommand{\Z}{\mathbb{Z}}

\renewcommand{\epsilon}{\varepsilon}
\newcommand{\Sym}{\mathbb{S}}
\newcommand{\PSD}{\Sym_{\succeq \mzero}}
\newcommand{\eps}{\varepsilon}
\newcommand{\poly}{\mathrm{poly}}
\newcommand{\polylog}{\mathrm{polylog}}

\newcommand{\vphi}{\boldsymbol{\varphi}}

\newcommand{\veps}{\boldsymbol{\eps}}
\newcommand{\pr}[2]{
    \ifthenelse{\equal{#1}{}}{
        \mathbb{P}\left[ #2 \right]
    }
    {
        \underset{#1}{\mathbb{P}}\left[ #2 \right]
    }
}
\newcommand{\ex}[2]{
    \ifthenelse{\equal{#1}{}}{
        \mathbb{E}\left[ #2 \right]
    }
    {
        \underset{#1}{\mathbb{E}}\left[ #2 \right]
    }
}
\newcommand{\var}[2]{
    \ifthenelse{\equal{#1}{}}{
        \mathrm{Var}\left( #2 \right)
    }
    {
        \underset{#1}{\mathrm{Var}}\left( #2 \right)
    }
}
\newcommand{\E}{\mathbb{E}}
\newcommand{\Prob}{\mathbb{P}}
\renewcommand{\Pr}{\Prob}
\newcommand{\Var}{\mathrm{Var}}
\newcommand{\Cov}{\mathrm{Cov}}
\newcommand{\1}{\mathbf{1}}
\newcommand{\0}{\mathbf{0}}

\newcommand{\iid}{\mathrm{i.i.d.}}
\newcommand{\indep}{\perp\!\!\!\perp}
\newcommand{\ind}{\mathbb{I}}
\newcommand{\Normal}{\mathcal{N}}
\newcommand{\Unif}{\mathrm{Unif}}

\newcommand{\TV}{\mathrm{TV}}
\newcommand{\KL}{\mathrm{KL}}

\newcommand{\simiid}{\sim_{\iid}}

\newcommand{\dd}{\mathrm{d}}
\newcommand{\abs}[1]{\left|#1\right|}
\newcommand{\norm}[1]{\left\lVert#1\right\rVert}
\newcommand{\normtwo}[1]{\left\lVert#1\right\rVert_2}

\newcommand{\normop}[1]{\left\lVert#1\right\rVert_{\mathrm{op}}}
\newcommand{\normF}[1]{\left\lVert#1\right\rVert_{\mathrm{F}}}

\newcommand{\norms}[1]{\lVert#1\rVert}

\newcommand{\normsop}[1]{\lVert#1\rVert_{\mathrm{op}}}

\newcommand{\ip}[2]{\left\langle #1,#2\right\rangle}
\newcommand{\ips}[2]{\langle #1,#2\rangle}

\newcommand{\Par}[1]{\left(#1\right)}
\newcommand{\Brack}[1]{\left[#1\right]}
\newcommand{\Brace}[1]{\left\{#1\right\}}

\newcommand{\diag}{\mathbf{diag}}
\newcommand{\Id}{\mathbf{I}}

\newcommand{\ma}{{\mathbf{A}}}
\newcommand{\mb}{{\mathbf{B}}}
\newcommand{\mc}{{\mathbf{C}}}
\newcommand{\md}{{\mathbf{D}}}

\newcommand{\mf}{{\mathbf{F}}}
\newcommand{\mg}{{\mathbf{G}}}
\newcommand{\mh}{{\mathbf{H}}}

\newcommand{\mj}{{\mathbf{J}}}

\newcommand{\mm}{{\mathbf{M}}}

\newcommand{\mq}{{\mathbf{Q}}}

\newcommand{\ms}{{\mathbf{S}}}
\newcommand{\mt}{{\mathbf{T}}}
\newcommand{\muu}{{\mathbf{U}}}

\newcommand{\mw}{{\mathbf{W}}}
\newcommand{\mx}{{\mathbf{X}}}
\newcommand{\my}{{\mathbf{Y}}}

\newcommand{\mlam}{{\mathbf{\Lambda}}}

\newcommand{\va}{{\mathbf{a}}}
\newcommand{\vb}{{\mathbf{b}}}
\newcommand{\vc}{{\mathbf{c}}}

\newcommand{\ve}{{\mathbf{e}}}

\newcommand{\vg}{{\mathbf{g}}}
\newcommand{\vh}{{\mathbf{h}}}

\newcommand{\vm}{{\mathbf{m}}}
\newcommand{\vn}{{\mathbf{n}}}

\newcommand{\vp}{{\mathbf{p}}}
\newcommand{\vq}{{\mathbf{q}}}

\newcommand{\vs}{{\mathbf{s}}}
\newcommand{\vt}{{\mathbf{t}}}
\newcommand{\vu}{{\mathbf{u}}}
\newcommand{\vv}{{\mathbf{v}}}
\newcommand{\vw}{{\mathbf{w}}}
\newcommand{\vx}{{\mathbf{x}}}
\newcommand{\vy}{{\mathbf{y}}}
\newcommand{\vz}{{\mathbf{z}}}
\newcommand{\vmu}{{\boldsymbol{\mu}}}
\newcommand{\vlam}{{\boldsymbol{\lambda}}}
\newcommand{\vth}{{\boldsymbol{\theta}}}
\newcommand{\vbeta}{{\boldsymbol{\beta}}}
\newcommand{\vbetas}{{\vbeta^\star}}

\newcommand{\calA}{{\mathcal{A}}}
\newcommand{\calB}{{\mathcal{B}}}
\newcommand{\calC}{{\mathcal{C}}}

\newcommand{\calE}{{\mathcal{E}}}
\newcommand{\calF}{{\mathcal{F}}}
\newcommand{\calG}{{\mathcal{G}}}

\newcommand{\calI}{{\mathcal{I}}}

\newcommand{\calK}{{\mathcal{K}}}

\newcommand{\calM}{{\mathcal{M}}}
\newcommand{\calN}{{\mathcal{N}}}
\newcommand{\calO}{{\mathcal{O}}}
\newcommand{\calP}{{\mathcal{P}}}

\newcommand{\calR}{{\mathcal{R}}}
\newcommand{\calS}{{\mathcal{S}}}
\newcommand{\calT}{{\mathcal{T}}}

\newcommand{\calX}{{\mathcal{X}}}

\newcommand{\bbE}{{\mathbb{E}}}

\newcommand{\bbP}{{\mathbb{P}}}

\newcommand{\bbS}{{\mathbb{S}}}

\newcommand{\sfP}{{\mathsf{P}}}

\DeclareMathOperator*{\argmax}{arg\,max}
\DeclareMathOperator{\Tr}{Tr}

\DeclareMathOperator{\supp}{supp}

\definecolor{burntorange}{rgb}{0.8, 0.33, 0.0}

\DeclareMathOperator{\Ent}{Ent}
\DeclareMathOperator{\Dir}{Dir}
\DeclareMathOperator{\Cat}{Cat}

\DeclareMathOperator{\Law}{Law}

\newcommand{\LearnGMM}{\mathsf{LearnGMM}}
\newcommand{\hma}{\widehat \ma}
\newcommand{\hmm}{\widehat \mm}
\newcommand{\hmw}{\widehat \mw}
\newcommand{\hms}{\widehat \ms}
\newcommand{\hmu}{\widehat \muu}
\newcommand{\hvmu}{\widehat \vmu}
\newcommand{\hvlam}{\widehat \vlam}
\newcommand{\hvv}{\widehat \vv}
\newcommand{\hvw}{\widehat \vw}
\newcommand{\hsig}{\widehat \sigma}
\newcommand{\vhth}{\widehat \vth}
\newcommand{\vths}{{\vth^\star}}
\newcommand{\dvw}{{\dot{\vw}}}
\newcommand{\msig}{\boldsymbol{\Sigma}}
\newcommand{\vX}{\mathbf{X}}
\newcommand{\diff}{\mathrm{d}}
\newcommand{\mzero}{\boldsymbol{0}}
\newcommand{\valpha}{\boldsymbol{\alpha}}
\newcommand{\lazy}{\mathsf{lazy}}
\newcommand{\half}{\frac 1 2}
\newcommand{\lam}{\lambda}
\newcommand{\sig}{\sigma}
\newcommand{\poisson}{\mathsf{poisson}}
\newcommand{\met}{\mathrm{m}}
\newcommand{\tpi}{\widetilde{\pi}}
\newcommand{\hnu}{\widehat \nu}
\newcommand{\id}{\mathbf{I}}
\newcommand{\vxn}{\vx_{[n]}}
\newcommand{\iotan}{\iota_{[n]}}

\newcommand{\vmuk}{\vmu_{[k]}}
\renewcommand{\phi}{\varphi}
\newcommand{\hvth}{\widehat{\vth}}
\newcommand{\bvth}{\bar{\vth}}
\newcommand{\Orb}{\textup{Orb}}
\newcommand{\tPi}{\widetilde{\Pi}}
\newcommand{\hc}{\hat{c}}
\newcommand{\LGS}{\mathsf{LiftedGMMSampler}}
\newcommand{\LMS}{\mathsf{LiftedMLRSampler}}
\newcommand{\tvth}{\tilde{\vth}}
\newcommand{\tc}{\tilde{c}}
\newcommand{\hvx}{\hat{\vx}}
\newcommand{\BPS}{\mathsf{BallProxSampler}}
\newcommand{\bvx}{\bar{\vx}}
\newcommand{\vxi}{\boldsymbol{\xi}}
\newcommand{\BG}{\mathsf{BallGaussian}}
\newcommand{\vmus}{\vmu^\star}
\newcommand{\vws}{\vw^\star}
\newcommand{\iotas}{\iota^\star}
\newcommand{\vmuks}{\vmuk^\star}
\newcommand{\bvmu}{\bar{\vmu}}

\newcommand{\vD}{\mathbf{D}}
\newcommand{\LearnMLR}{\mathsf{LearnMLR}}

\newcommand{\PreprocessMLR}{\mathsf{PreprocessMLR}}
\newcommand{\SampleMLR}{\mathsf{SampleMLR}}

\newcommand{\vrho}{\boldsymbol{\rho}}
\newcommand{\bara}{\bar{a}}
\newcommand{\vbetask}{\vbetas_{[k]}}
\newcommand{\hvbeta}{\widehat{\vbeta}}
\newcommand{\yn}{y_{[n]}}
\newcommand{\LearnMLRB}{\mathsf{LearnMLRBasic}}
\newcommand{\hiota}{\widehat{\iota}}
\newcommand{\vgamma}{\boldsymbol{\gamma}}
\title{Posterior Sampling in Gaussian Mixture Models \\ Beyond the Clusterability Threshold}
\author{Syamantak Kumar\thanks{University of Texas at Austin, \texttt{syamantak@utexas.edu}} \and Purnamrita Sarkar\thanks{University of Texas at Austin, \texttt{purna.sarkar@austin.utexas.edu}} \and Kevin Tian\thanks{University of Texas at Austin, \texttt{kjtian@cs.utexas.edu}} \and Yusong Zhu\thanks{University of Texas at Austin, \texttt{zhuys@utexas.edu}}}
\date{}

\begin{document}
\allowdisplaybreaks
\maketitle

\begin{abstract}

Posterior sampling is a natural framework for quantifying uncertainty in Bayesian hierarchical models when latent variables cannot be reliably estimated. This work studies posterior sampling in one of the most well-studied latent variable models: \emph{Gaussian mixture models} (GMMs). GMMs exhibit a particularly strong contrast between estimation and posterior sampling. Even weak clustering (recovering latent labels) is provably impossible at low signal-to-noise ratios $\sigma^{-1} \ll 1$, whereas posterior sampling is always information-theoretically well-defined (albeit with a na\"ive runtime of $\exp(\Omega(n))$, where $n$ is the sample size).

We design a polynomial-time algorithm for sampling from the posterior distribution of a GMM over $\R^d$ with $k = o(d)$ components, each with an i.i.d.\ mean $\sim \calN(\0_d, \frac 1 d \id_d)$ and covariance $\sigma^2 \id_d$, under a Dirichlet prior on mixing weights. Our algorithm draws $n = d^3\cdot \poly(k, (1 + \sigma))$ samples and runs in $nd^2\cdot\poly(k, (1 + \sigma))$ time, at any $\sigma > 0$ (including those precluding clustering), and also extends to nonuniform Dirichlet priors. To our knowledge, this is the first provable polynomial-time GMM posterior sampler even for $k = 3$ and a uniform prior.

En route to our main result, we develop a general toolkit for posterior sampling in hierarchical Bayesian models, consisting of two ingredients: \emph{estimation as preconditioning}, and \emph{functional inequalities for mixtures}. These tools are synthesized from the existing literature, and have a particularly rich interplay in the context of Gibbs sampling with latent variables. We demonstrate the flexibility of our toolkit by applying it to design an analogous posterior sampler for \emph{mixtures of linear regressions}, as well as showing that it recovers known results on mixing in Bayesian probit regression \cite{LeeZ26, AZ26} and Ising models \cite{EKZ22, AJKPV21}.
\end{abstract}

\thispagestyle{empty}
\newpage

\tableofcontents
\thispagestyle{empty}
\newpage

\pagenumbering{arabic}

\section{Introduction}\label{sec:intro}
Latent variable models, a framework for explaining observed data through unobserved structure, are a cornerstone tool in statistical inference~\cite{bishop2006pattern}. Their applications are numerous, and popular examples include mixture models, network models (e.g., stochastic block models), and topic models (e.g., latent Dirichlet allocation) \cite{holland1983stochastic,hoff2002latent,blei2003latent}. Latent variable models are characterized by their hierarchical nature, in that unknown parameters describe common structure shared across observations. While a substantial body of work in statistics and machine learning has focused on estimating this latent structure from observed data, \emph{posterior sampling} offers an alternative even in modeling regimes where estimation is provably impossible.

A motivating example, and our focus, is clustering in \emph{Gaussian mixture models} (GMMs), one of the most well-studied problems in algorithmic statistics \cite{Dasgupta99, AroraK01, VempalaW04, MoitraV10, HK13, RegevV17, HopkinsL18, LiuL22}. Consider a GMM in $\R^d$ with $k$ spherical components, where a component label $i \in [k]$ is first drawn from mixture weights $\vw \in \Delta_k$,\footnote{See Section~\ref{ssec:notation} for the notation used in this paper.} and then we observe a sample $\vx \sim \calN(\vmu_i, \sigma^2 \id_d)$. Assuming a minimum mean separation $\min_{(i, j) \in [k] \times [k]: i\neq j} \norm{\vmu_i - \vmu_j}_2 = 1$ as a normalization, $\sigma^{-1}$ is naturally interpreted as a signal-to-noise ratio (SNR): as $\sigma \to \infty$ the observations degenerate to pure noise, and as $\sigma \to 0$, clustering (recovering the component labels of samples) becomes trivial. In particular, the feasibility of clustering exhibits a natural threshold: perfect clustering is information-theoretically impossible unless $\sigma^{-1} \gg \sqrt{\log n}$ (matched up to a subpolynomial factor by the state-of-the-art algorithm of \cite{LiuL22}). For SNRs significantly below this threshold, the exact clustering problem becomes even more challenging: 
when $k = 2$ and $\sigma^{-1} \ll 1$, the Neyman-Pearson lemma precludes any nonvanishing advantage over random guessing.

In low SNR regimes, the meaningful task becomes \emph{uncertainty quantification}, or accurately representing our uncertainty over labels. Interestingly, if we place appropriate priors on the parameters $\vw$ and $\vmuk \defeq (\vmu_1, \ldots, \vmu_k)$, \emph{posterior sampling} is always information-theoretically feasible: for standard setups involving a Dirichlet prior on $\vw$ and Gaussian prior on $\vmuk$, it can be brute forced in $\approx k^n$, where $n$ is the sample complexity. The key question in Bayesian GMMs is therefore computational: when can we design an efficient posterior sampler? This question is particularly interesting when $\sigma^{-1} \ll 1$, because in large SNR regimes, standard results on posterior contraction (cf.\ Proposition 4, \cite{KSTZ25}) reduce posterior sampling to deterministic clustering.

This problem has received extensive treatment in the literature, which has repeatedly documented computational challenges in sampling from GMM posteriors, including difficulties in handling symmetries with respect to relabeling the parameter indices (``label switching''), as well as slow mixing of standard Gibbs and Metropolis-Hastings samplers, both in theory and practice \cite{CeleuxHR00, Stephens00, JHS05, TD14}. A variety of Bayesian mixture sampling algorithms have been proposed, including data augmentation Gibbs sampling \cite{DieboltR94}, permutation-based methods \cite{FruhwirthS01, Geweke07}, perfect simulation \cite{casella2002perfect, mukhopadhyay2012perfect}, and more recent non-reversible and collapsed samplers \cite{AscolaniMZ25, Newman26}; while some establish asymptotic convergence or exactness guarantees, none provide end-to-end polynomial-time bounds for posterior sampling. Closer in spirit to our work, \cite{MouHWBJ19} establish polynomial mixing for a modified \emph{tempered posterior} in a symmetric, two-component GMM, while \cite{MaCJFJ19} analyze Langevin sampling under relatively restrictive assumptions. Our work is therefore motivated by the following open question on Bayesian GMMs.
\begin{gather*}\emph{Can we posterior sample in GMMs with a Dirichlet-Gaussian prior in } \poly(n) \emph{ time,} \\
\emph{given } n = \poly(d, k, (1 + \sigma)) \emph{ samples, at any SNR }\sigma^{-1} > 0?
\end{gather*}
\subsection{Our results}
Our main result answers this question affirmatively in high-dimensional settings $d \gg k$.

\begin{theorem}[Informal, see Theorem~\ref{thm:main_gmm_formal}]\label{thm:main_gmm_informal}
Let $\sigma>0$ and $k = o(d)$. If $\vw \sim \Dir(\valpha)$ for known $\valpha \in \R^k_{> 0}$ $\vmu_i \simiid \calN(\0_d, \frac1  d \id_d)$ for all $i \in [k]$, and we observe $n$ i.i.d.\ samples from $\sum_{i \in [k]} \vw_i \calN(\vmu_i, \sigma^2 \id_d)$ for
\[n = \Omega\Par{d^3\cdot \poly\Par{k, (1 + \sigma), \frac 1 \tau, \log d}},\]
where $\tau$ is a high-probability lower bound on the smallest entry of $\vw$,
there is an algorithm that samples to within high accuracy of the joint posterior distribution over sample labels, in time
\[O\Par{nd^2 \cdot \poly\Par{k, (1 + \sigma), \frac 1 \tau, \log n}}.\]
\end{theorem}

We provide some comments on Theorem~\ref{thm:main_gmm_informal}. Its guarantees are specified in terms of a minimum weight threshold $\tau \le \frac 1 k$, whose form is given in Lemma~\ref{lem:prior-concentration}; such a dependence is inherent to our approach, because if some component is not represented, then we will not receive sufficient observations to recover it. If the prior parameters $\valpha$ are sufficiently large (e.g., $\min_{i \in [k]} \valpha_i = \Omega(\log \frac 1 \delta)$), then all dependences on the failure parameter $\delta$ in Theorem~\ref{thm:main_gmm_informal} are polylogarithmic; otherwise, we inherit a $\poly(\frac 1 \delta)$ dependence solely through the Dirichlet threshold $\tau$. Finally, Theorem~\ref{thm:main_gmm_informal}'s sample complexity has a polynomial dependence on $\sigma$ (but not $\sigma^{-1}$); we do not view this as restrictive, as the $\sigma \to \infty$ regime collapses to pure noise, but we leave removing this dependence as an open problem.

Our proof goes through a more general framework for designing and analyzing localized Gibbs samplers in Bayesian inference, expanded upon in Sections~\ref{ssec:overview} and~\ref{sec:framework}. 

The first ingredient in our framework is a principle extracted from \cite{KSTZ25} that we call \emph{estimation as preconditioning} (Proposition~\ref{prop:precondition}). This principle states that if there exists an estimation algorithm for the latent parameters in a Bayesian model, then a high-probability region of the posterior localizes to within the estimation radius of the true parameters. We use this principle algorithmically, by  repurposing an estimator to ``precondition'' the posterior geometry by removing irregularities, i.e., regions with unfavorable curvature. In Theorem~\ref{thm:main_gmm_informal}, we apply Proposition~\ref{prop:precondition} to the underlying GMM parameters $\vth \defeq (\vw, \vmu_{[k]})$, which are recoverable to arbitrary accuracy given enough observations \cite{HK13}. This sidesteps the hardness of estimating the sample labels at large $\sigma$. 

The second ingredient is an easy-to-use bound on the mixing time of Gibbs samplers, for joint distributions expressible as a mixture over an exponential family (Proposition~\ref{prop:gibbs_mixture}). This tool is derived from a body of related work developing \emph{functional inequalities for mixtures} \cite{BlowerB06, OttoR07, GOVW09, Lel09, MouHWBJ19, GeLR20}, and an intermediate step, Lemma~\ref{lem:mixture}, is a specialization of a more general result by \cite{Srinivasan26}. Nevertheless, Proposition~\ref{prop:gibbs_mixture} is broadly applicable to standard setups in Bayesian latent variable models, and we showcase its flexibility by using it to recover several mixing time bounds in probit regression and Ising models in Appendix~\ref{app:applications}.

We next highlight three features of the model considered in Theorem~\ref{thm:main_gmm_informal} (Model~\ref{model:gmm}). Firstly, it tolerates any $\sigma > 0$, showing that posterior sampling is polynomial-time tractable even when clustering is impossible. It also applies to arbitrary $k = o(d)$ (as opposed to e.g., $k = 2$ in \cite{MouHWBJ19}), and finally it holds for arbitrary (possibly non-uniform) Dirichlet parameters $\valpha$. 

This last property is notable from the perspective of the literature on label switching, which observed that GMM posteriors become dramatically simpler when components are symmetric \cite{CeleuxHR00, FruhwirthS01, Geweke07}. Indeed, \cite{Geweke07} makes explicit an earlier observation by \cite{CeleuxHR00} that for uniform $\valpha = \alpha\1_k$, quotienting the parameter space by permutations essentially fixes label switching, highlighting the relative difficulty of non-uniform priors. Moreover, \cite{Geweke07} observed empirically (see Sections 3.1 to 3.2 of that work) that after collapsing the parameter space, standard Markov chains actually do mix well empirically. Our development of Theorem~\ref{thm:main_gmm_informal} is reflective of these findings: indeed, combining \emph{estimation as preconditioning} with our new posterior curvature bounds in Appendix~\ref{app:curvature} is already enough to recover the specialization of Theorem~\ref{thm:main_gmm_informal} to uniform $\valpha$ (cf.\ Remark~\ref{rem:specialization}). This can be seen as a theoretical justification for the observations in \cite{Geweke07}. To handle non-uniform $\valpha$, we explicitly decompose the parameter space via an auxiliary permutation variable (see Section~\ref{subsec:gmm-model}), and analyze an augmented Gibbs chain through our formalism in Proposition~\ref{prop:gibbs_mixture}.

Regarding the assumptions made by Theorem~\ref{thm:main_gmm_informal}, for simplicity, our Model~\ref{model:gmm} focuses on the ``undercomplete regime'' with $k \ll d$ and uniform component variances $\sigma^2$. The setting $k \ll d$ is natural in many high-dimensional applications \cite{McLachlanBP02, BouveyronGS07}, and our model tolerates some component non-uniformity through the prior parameters on $\vw$. 

We believe that neither restriction is inherent to our approach. Existing GMM parameter estimators readily handle $k = \poly(d)$ components (e.g., Theorem 5.1, \cite{BhaskaraCMV14}), albeit using much more samples and time, and there are natural generalizations of our curvature bounds in Appendix~\ref{app:curvature} to $k \gg d$. Furthermore, non-uniform component covariances distributed according to a common prior preserve the exponential family mixture structure used by Proposition~\ref{prop:gibbs_mixture}, but complicates the cost of parameter estimation. In order to state concrete sample complexity and runtime bounds, and simplify our exposition, we chose to focus on the setting of Model~\ref{model:gmm}, which already exposes many of the documented algorithmic challenges on the GMM posterior landscape.

Our techniques straightforwardly extend to the setting of \emph{mixtures of linear regressions} (MLRs), a popular model in the economics literature \cite{Qua72, QuandtR78, DeVeaux89} with Bayesian formulations dating to \cite{VieleT02, HurnJR03}. This problem has also received extensive treatment in algorithmic statistics \cite{chaganty2013spectral, YCS16, ZhongJD16, LiL18, ChenLS20, DiakonikolasK20}, with additional discussion deferred to Section~\ref{sec:mlr}.

\begin{theorem}[Informal, see Theorem~\ref{thm:main_mlr_formal}]\label{thm:main_mlr_informal}
Let $\sigma>0$ and $k = o(d)$. If $\vw \sim \Dir(\valpha)$ for known $\valpha \in \R^k_{> 0}$, $\vbeta_i \simiid \calN(\0_d, \frac1  d \id_d)$ for all $i \in [k]$, and we observe $n$ samples $\{\vxn, y_{[n]}\}$ where $y_j \sim \sum_{i \in [k]} \vw_i \calN(\vbeta_i^\top \vx_j, \sigma^2 )$ for random features $\vx_j \sim \calN(\0_d, \id_d)$, and
\[n = \Omega\Par{d^3\cdot \poly\Par{k, (1 + \sigma), \frac 1 \tau, \log d}},\]
where $\tau$ is a high-probability lower bound on the smallest entry of $\vw$,
there is an algorithm that samples to within high accuracy of the joint posterior distribution over sample labels, in time
\[O\Par{nd^2 \cdot \poly\Par{k, (1 + \sigma), \frac 1 \tau, \log n}}.\]
\end{theorem}

Finally, we note that the polynomial dependences on $k, \sigma, \frac 1 \tau, \log d$ are somewhat large in Theorems~\ref{thm:main_gmm_formal} and~\ref{thm:main_mlr_formal}. This is largely due to our black-box use of the learning results in \cite{HK13, YCS16, CMPC21}; the further overhead of our sampler is relatively mild. The leading-order $d^3$ dependence of Theorem~\ref{thm:main_gmm_informal}'s sample complexity is inherited losslessly from \cite{HK13}, as $\tau$ is independent of $d$. Our reduction-based Theorems~\ref{thm:main_gmm_formal} and~\ref{thm:main_mlr_formal} provide additional motivation to improve the sample complexities in \cite{HK13, YCS16, CMPC21}, which we leave to important future work.
\subsection{Our techniques}\label{ssec:overview}
We now provide an overview of our proofs of Theorems~\ref{thm:main_gmm_informal} and~\ref{thm:main_mlr_informal}.

\textbf{Toolkit for hierarchical posterior sampling.} Our theorems follow as applications of a broader toolkit of potentially broader interest in designing posterior sampling algorithms, developed in Section~\ref{sec:framework}. This toolkit consists of two independent ingredients, adapted from prior work, that are particularly synergistic when tackling multimodal latent variable models. 

The first ingredient, Proposition~\ref{prop:precondition}, is a geometric characterization about the posterior density $\pi(\vth \mid \vphi)$, where $\vphi$ are arbitrary observations induced by latent parameters $\vths \sim \pi$. In short, Proposition~\ref{prop:precondition} states that if there exists \emph{any estimator} $\calA$ that recovers $\vths$ to within distance $r$ from the observations $\vphi$, with high probability over a prior draw $\vths \sim \pi$, then the posterior $\pi(\cdot \mid \vphi)$ \emph{localizes} to a ball of distance $O(r)$ around $\vths$. This principle, which follows from an exchangeability argument, is known as the LCV lemma \cite{LiuCV2017, BhattHKRS18} and appears to have been rediscovered by several different communities; we expand on its history in Section~\ref{ssec:precondition}.

Proposition~\ref{prop:precondition} has implications to posterior sampling, where it can directly leverage efficient estimation algorithms to truncate a posterior density to a localized, high-probability region. If this region is then shown to have favorable geometric properties, this principle is essentially a sampling-to-estimation reduction. We therefore call Proposition~\ref{prop:precondition} \emph{estimation as preconditioning} when it is used to tame the posterior. These ideas were developed by \cite{KSTZ25, KSTZ26} in the context of Bayesian sparse linear regression, where sparse recovery algorithms were first used to learn obvious ``heavy'' coordinates in the support, leading to greater uniformity on the residual tail. In this paper, we use estimation as preconditioning to obtain improved geometry in a different way, by proving curvature of the population Hessian at the true parameters $\vths$, and using localization and Hessian Lipschitz bounds to transfer these bounds to neighborhoods of learned estimates $\vhth \approx \vths$.

The second ingredient, Proposition~\ref{prop:gibbs_mixture}, is adapted from the literature on \emph{functional inequalities for mixtures}, discussed in Section~\ref{subsec:mixture-inequalities}. In particular, it is a streamlined presentation of the recent framework \cite{Srinivasan26}, specialized to distributions expressible as \emph{mixtures of exponential families},
\begin{equation}\label{eq:mix_intro}\pi \defeq \int \pi_{\vv} \nu(\vv) \dd \vv,\quad \pi_{\vv}(\omega) \propto \exp\Par{\ip{\vs(\vv)}{\vt(\omega)}} \mu(\omega), \end{equation}
for a base measure $\mu \in \calP(\Omega)$, a mixing measure $\nu \in \calP(\R^d)$, a \emph{sufficient statistic} $\vt: \Omega \to \R^d$, and a function $\vs: \R^d \to \R^d$, see Section~\ref{ssec:expfam} and \eqref{eq:mixture}, \eqref{eq:component}. Such mixtures are common in hierarchical Bayesian settings, where $\vv$ indexes a latent variable or other auxiliary information. 

In applications where we wish to sample from \eqref{eq:mix_intro}, Proposition~\ref{prop:gibbs_mixture} is a user-friendly result that proves \emph{functional inequalities} (e.g., Poincar\'e or log-Sobolev inequalities, cf.\ Section~\ref{ssec:markov-prelim}) for Gibbs sampling, a simple algorithm that alternates conditional draws $\vv \mid \omega$ and $\omega \mid \vv$ from the joint distribution of $\vv \sim \nu$, $\omega \sim \pi_{\vv}$. Proposition~\ref{prop:gibbs_mixture} reduces proving such inequalities to three bounds. The first two are a uniform covariance bound on $\vt(\omega)$ under any $\pi_{\vv}$, and an operator norm bound on $\vs$'s Jacobian. If each $\vv$ indexes a ``mode'' of the mixture $\pi = \E_{\vv \sim \nu}[\pi_{\vv}]$, or $\Omega$ is discrete, then the components $\pi_{\vv}$ concentrate and these bounds are typically straightforward.

The third bound required by Proposition~\ref{prop:gibbs_mixture} amounts to showing that the marginal on the latent $\vv$ has a curved (strongly convex) potential, which provides the base geometry used to argue rapid mixing. In our GMM setting, we show that our preconditioning via Proposition~\ref{prop:precondition} precisely provides the needed base curvature needed for analyzing our Gibbs sampler.

\textbf{Curvature under localization.} As a warmup, we now consider the case of symmetric Dirichlet priors $\valpha = \alpha \1_k$ in Model~\ref{model:gmm}. As mentioned, one challenge with applying our framework in Section~\ref{sec:framework} to Bayesian clustering in GMMs is the fact that estimating the latent labels, indexing the components where each observation is drawn, is provably impossible when $\sigma \gg 1$.

We instead apply Proposition~\ref{prop:precondition} with estimators for the latent \emph{parameters} $\vths \defeq (\vws, \vmus_{[k]})$ in Model~\ref{model:gmm}. Given enough samples $\vxn \defeq \{\vx_1, \ldots, \vx_n\}$, there is a rich body of work that shows how to identify $\vths$ to arbitrary precision from a finite sample size $n$, at arbitrary component variances $\sigma > 0$, see e.g., \cite{HK13, BhaskaraCMV14}. Further, given a draw from the posterior marginal of $\vths$ under Model~\ref{model:gmm}, it is then straightforward to conditionally draw the per-sample labels, which become independent (Lemma~\ref{lem:sample_assignments}). This reduces our label sampling problem to posterior sampling $\vths$.

Our next step is to characterize the posterior density of $\vths$ after conditioning on $\vths \in \calB  \defeq \{\vth: \norms{\bvth - \vth}_2 = O(r)\}$, for learned parameter estimates $\bvth \in \Delta_k \times (\R^d)^k$, which for small radii $r > 0$ loses little mass (by Proposition~\ref{prop:precondition}). As was noted in \cite{CeleuxHR00, Stephens00, JHS05}, even after localization, a computational challenge in posterior sampling $\vths$ is the presence of $k!$ modes, due to invariance of the observation laws under relabeling the components. This corresponds to existing estimation guarantees being defined with respect to a permutation-invariant metric (cf.\ Proposition~\ref{prop:parameter_est}).

Na\"ively, this causes a great deal of multimodality, e.g., the localized region becomes a union of $k!$ permuted copies of $\calB$, where the orbit of $\vth = (\vw, \vmuk)$ is all vectors that can be formed by re-indexing the $\vmuk$ and coordinates of $\vw$ consistently by a permutation $c \in \calS_k$.
However, in the symmetric case, this issue goes away \cite{CeleuxHR00, FruhwirthS01, Geweke07}, and we can simply restrict to $\vth \in \calB$ and apply a random permutation at the end. We expand upon this point in Remark~\ref{rem:specialization}.

The remaining task is to prove that the posterior density of $\vths$ restricted to $\calB$ exhibits sufficient curvature (i.e., that its potential $V$ satisfies $\nabla^2 V \succeq \lam \id_d$ pointwise on $\calB$). The potential $V$ consists of two terms from the prior, and an empirical likelihood term:
\begin{equation}\label{eq:potential_intro}V(\vth) = n\ell_n(\vth; \vxn) + \frac d 2 \sum_{i \in [k]} \norm{\vmu_i}_2^2 - \log\Par{\sum_{c \in \calS_k}\prod_{i \in [k]} \vw_i^{\valpha_{c(i)} - 1}},\end{equation}
see \eqref{eq:fisher_def}. Note that for uniform $\valpha$, $\prod_{i \in [k]} \vw_i^{\valpha_{c(i)} - 1}$ is independent of $c \in \calS_k$.

The main difficulty is lower bounding $\nabla^2 \ell_n$, given multimodal observations $\vxn$.
Appendices~\ref{ssec:FI_bound} and~\ref{ssec:param-perturb} derive this bound for $\vth \in \calB$ by applying the following decomposition:
\begin{equation}\label{eq:hess_decompose_intro}\nabla^2 \ell_n(\vth; \vxn) = \calI(\vths) + \Par{\nabla^2 \ell_n(\vths; \vxn) - \calI(\vths)} + \Par{\nabla^2 \ell_n(\vth; \vxn) - \nabla^2 \ell_n(\vths; \vxn)}.\end{equation}
Here, $\calI(\vths) \defeq  \E_{\vx \sim p_{\vths}}[\nabla^2 \ell(\vths; \vx)]$ denotes the \emph{Fisher information matrix} at the true parameters $\vths$, where $p_{\vths}$ and $\ell(\vths; \cdot)$ are the GMM likelihood and its negative logarithm at $\vths$.

To continue, Appendix~\ref{ssec:FI_bound} first lower bounds the Fisher information using the classical \emph{Cram\'er-Rao inequality} (Lemma~\ref{lem:test-function-information}), at careful test functions derived from the Hermite polynomials (orthogonal polynomials under Gaussian measure). These test functions allow us to isolate the role of each component separately, in a similar way as they were used in the tensor decomposition-based learning algorithms of \cite{HK13}.
The second term in \eqref{eq:hess_decompose_intro} is then controlled using empirical concentration (i.e., a matrix Bernstein argument), and the third term applies a uniform Hessian Lipschitz bound with our localization assumption $\vth \in \calB$, guaranteeing $\norm{\vth - \vths}_2 = O(r)$. 

The problem has now reduced to sampling from a well-conditioned density $V$ restricted to a Euclidean ball $\calB$. While close variants of this problem have been studied \cite{BEL18, ShenTL20, LiuC26}, we are not aware of any previous sampler that directly considers this setting, beyond generic convex body samplers that do not take advantage of the additional structure afforded by Euclidean balls. We give a self-contained solution to this constrained sampling problem in Appendix~\ref{app:ball-rgo}, based on adapting the framework of \cite{LeeST21} with a custom proximal oracle.

\textbf{Lifting to non-uniform mixtures via Gibbs sampling.} We next discuss how to extend our localization-based sampler to handle non-uniform Dirichlet priors. The key challenge in this setting is that the marginal distribution of the parameters $\vth$ no longer collapses uniformly across different permutations of components, as seen from the normalizing constant in \eqref{eq:potential_intro}'s dependence on $c$. The conditional masses of each permutation $c \in \calS_k \mid \vth$, corresponding to actual parameters induced by permuting $\vth$'s components by $c$, are
\[\propto \prod_{i \in [k]} \vw_i^{\valpha_{c(i)} - 1} \propto \exp\Par{\sum_{i \in [k]} (\log \vw_i) \valpha_{c(i)}}.\]
These conditional distributions are exactly of the form \eqref{eq:mix_intro}, identifying $(\omega, \vv)$ with $(c, \vth)$, and defining $\vt(c) \defeq \{\valpha_{c(i)}\}_{i \in [k]}$ and $\vs(\vw) \defeq \{\log \vw_i\}_{i \in [k]}$. This specialization of \eqref{eq:mix_intro} admits particularly straightforward bounds on the covariance of $\vt(c)$, and the Jacobian of $\vs$ is simply $\vw \to \diag(\vw)^{-1}$, which is controlled by lower bounds on the coordinates of a $\Dir(\valpha)$ draw. Finally, curvature of the $\vth$ marginal was already supplied by the previous argument (Appendices~\ref{ssec:FI_bound},~\ref{ssec:param-perturb}), so we have all of the pieces required to conclude rapid mixing using Proposition~\ref{prop:gibbs_mixture}.

Finally, our sampler for non-uniform GMMs simply represents the orbit of $\calB$ as arising from a pair $(\vth, c) \in \calB \times \calS_k$, representing the relabeling of $\vth$'s components by $c$. For small enough estimation radii $r$, we show that the components of the orbit do not intersect, so Gibbs sampling $(\vth, c)$ from an appropriate ``lifted'' distribution, and applying the permutation $c$ to $\vth$, recovers a draw from the localized posterior over $\vth$, after accounting for symmetry breaking.

Although our final sampler uses Gibbs sampling, it departs from the classical approach of \cite{DieboltR94}, who proposed a data augmentation strategy for mixture models that alternates conditional draws between the labels and latent parameters $\vth$. Our algorithm instead directly samples from the marginal distribution on $\vth$, but sidesteps the multimodality by representing this marginal as a mixture over conditional distributions on permutations $c \in \calS_k$, with a strongly log-concave mixing measure over $\calB$. This formulation is consistent with \eqref{eq:mix_intro}, allowing us to apply our toolkit.

\textbf{Mixtures of linear regressions.} We conclude by discussing our extension to MLRs, which largely follows the same roadmap used to establish Theorem~\ref{thm:main_gmm_informal}. As before, our first step is to precondition the posterior by localizing the underlying parameters $\vth = (\vw, \vb_{[k]})$, consisting of mixture weights and regression coefficients $\vbeta_i \in \R^d$, to an orbit of a small Euclidean ball $\calB$. For this step, we show in Appendix~\ref{ssec:molr-posterior-concentration} how to repurpose an existing estimator from \cite{YCS16, CMPC21}.

The rest of our argument is completely identical, up to developing slightly different tools for handling the different pieces of the Hessian decomposition \eqref{eq:hess_decompose_intro} used to control posterior curvature at $\vth \in \calB$. For example, our Fisher information lower bound uses test functions derived from orthogonal polynomials for the linear regression likelihood (see \eqref{eq:mf_def}), and our empirical concentration and Hessian Lipschitzness bounds are also appropriately modified for the new model.

One technical issue specific to the MLR setting is how to handle extremely high SNRs, $\sigma \ll 1$, where clustering is actually easy. This arises because the sample complexity of our learners scale with $\poly(\frac 1 \sigma)$, due to a required estimation radius of $r \ll \sigma$ for ensuring potential curvature at $\vth \in \calB$, since our Hessian Lipschitz constant has a $\poly(\frac 1 \sigma)$ dependence. In the GMM setting, we give a simple argument in Proposition~\ref{prop:small-noise-sampling} that simply applies Proposition~\ref{prop:precondition} to conclude that, because all labels are jointly learnable with high probability when $\sigma^2 \ll \frac 1 {\log n}$, the posterior is almost a deterministic point mass. For MLRs, this involves a more involved argument: even if the regression coefficients are pairwise separated $\norms{\vbeta_i - \vbeta_j}_2 \ge 1$ for all $i \neq j$, distinguishing the actual observations involves distinguishing $y \sim \calN(\vbeta_i^\top \vx, \sigma^2)$ or $y \sim \calN(\vbeta_j^\top \vx, \sigma^2)$, which for a random draw $\vx \sim \calN(\0_d, \id_d)$ is actually impossible with probability $\Omega(\sigma)$. We instead show in Appendix~\ref{ssec:molr-low-noise} that if $\sigma$ is sufficiently small, learning parameters is enough to pin a large fraction of labels, and these pinned labels supply enough curvature to obtain a sample complexity independent of $\sigma^{-1}$.

\subsection{Related work}
Here we review results on provably rapid and slow mixing in latent variable models, and variational methods for posterior approximation. As we discussed much of the relevant literature directly concerning Models~\ref{model:gmm} and~\ref{model:molr} already, here we mainly focus on other related results.

\textbf{Rapid and slow mixing in other latent variable models.}
For Bayesian community detection,
~\cite{ZhuoGao2021} establish polynomial mixing
for a Metropolis-Hastings sampler targeting a tempered posterior
over community assignments modulo label permutations, under
exact-recovery signal conditions and sufficiently accurate
initialization.
Using related frameworks to our Proposition~\ref{prop:gibbs_mixture},~\cite{LeeZ26} recently established polynomial-time mixing
guarantees for data-augmentation samplers in Bayesian probit,
logit, and Lasso regression,~\cite{AZ26} provide mixing bounds for
high-dimensional probit data augmentation, while~\cite{AscolaniLZ26} study entropy
contraction for Gibbs samplers under log-concavity; in Appendix~\ref{app:probit}, we discuss these works in more depth. For Bayesian sparse linear regression, polynomial-time sampling guarantees have been established under variable-selection consistency conditions~\cite{MC_YWJ16} and through log-concave measure decomposition~\cite{montanari2026provably}.
Recently,~\cite{KSTZ25} obtain polynomial-time
Gaussian spike-and-slab posterior sampling at any signal-to-noise
ratio, with sample complexity sublinear in $d$, with further improvements obtained by~\cite{KSTZ26}.

Conversely, exponentially slow mixing has been established
for a Gibbs sampler in a simple latent Dirichlet allocation
model~\cite{jonasson2017slow}.
Model misspecification can also create posterior bottlenecks
that cause exponentially slow mixing in genomic motif
discovery~\cite{woodard2013convergence} and phylogenetic
inference~\cite{mossel2006limitations}.
These lower bounds concern particular Markov chains rather
than posterior sampling in general. Of particular relevance to our work is \cite{TD14}, who prove mixing time lower bounds for a collapsed Gibbs sampler on the label space of a GMM following Model~\ref{model:gmm} with uniform $\valpha$.
The same authors~\cite[Theorem~9(b)]{TD19} show in a later work that approximate sampling from the parameter posterior is NP-hard in the worst case over observations, even for two-component GMMs with unknown common variance.
We instead require success only with high probability over observations drawn from Model~\ref{model:gmm}, where $\sigma^2$ is known.
In particular, their reduction relies on duplicating observations, an event of probability zero under Model~\ref{model:gmm}.

\textbf{Variational inference.}
Another approach to posterior approximation is variational
inference, which optimizes over a tractable family of
distributions~\cite{blei2017variational}. This approach has been applied to GMMs \cite{Attias99, CorduneauB01}, as well as other latent variable models, including topic models~\cite{blei2003latent},
Dirichlet process mixtures~\cite{blei2006variational}, and
stochastic block models~\cite{latouche2012variational}.
The variational objective can be non-convex, and iterative
algorithms may converge to uninformative local
optima~\cite{sarkar2021random}.
Positive results establish that  variational updates recover community
assignments from sufficiently accurate initializations~\cite{zhang2020theoretical}, or
characterize the asymptotic distribution of the optimal
variational posterior without guaranteeing that an algorithm
finds it~\cite{wang2019frequentist}.
Even successful optimization over a restricted variational
family need not give a small total variation error relative
to the true posterior, which is the guarantee achieved by Theorems~\ref{thm:main_gmm_informal} and~\ref{thm:main_mlr_informal}. 
\section{Preliminaries}\label{sec:prelim}

\subsection{Notation}\label{ssec:notation}

\textbf{General notation.} For $d\in\N$, let $[d]\defeq\{1,\ldots,d\}$. We use $\calS_k$ to denote the permutation group on $[k]$. 
Vectors are denoted in lowercase boldface and matrices in uppercase boldface. We use $\0_d$ and $\1_d$ for the all-zeroes and all-ones vectors in $\R^d$, $\Id_d$ for the $d\times d$ identity matrix, and $\0_{m\times n}$ for the $m\times n$ all-zeroes matrix. When the ambient dimension is clear, we let $\ve_i$ denote the $i^{\text{th}}$ standard basis vector. For $p \in [1, \infty]$, $\norms{\cdot}_p$ denotes the $\ell_p$ norm of a vector. We use $\normsop{\cdot}$, $\normF{\cdot}$, and $\Tr(\cdot)$ for the $\ell_2$-induced operator norm, Frobenius norm, and trace of a matrix. The sets $\Sym^{d\times d}$ and $\PSD^{d\times d}$ denote the symmetric and positive semidefinite (PSD) $d\times d$ matrices, respectively. We use the standard Loewner order on $\Sym^{d \times d}$, i.e., for $\ma,\mb \in \Sym^{d \times d}$, $\ma\preceq\mb$ means $\mb-\ma \in \PSD^{d \times d}$.

All inner products between multilinear forms of compatible dimension are Frobenius inner products, i.e., the standard inner product when flattening out the multilinear form as a vector.

\textbf{Probability.} We use $X\indep Y$ to denote that random variables $X$ and $Y$ are independent, and $\ind_{\mathcal E}$ for the $0$-$1$ indicator of an event $\mathcal E$. We denote the set of probability measures over a standard Borel space $\Omega$ by $\calP(\Omega)$, identified with their densities when convenient. We use $\Delta_k \defeq \{\vw \in \R^k_{\ge 0}: \sum_{i \in [k]} \vw_i = 1\}$ to denote the standard probability simplex on $[k]$.

For two probability measures $\pi,\mu \in \calP(\Omega)$, we define the total variation distance
\[
    \TV(\pi,\mu)\defeq \frac12\int_\Omega |\pi(\omega)-\mu(\omega)|\mathrm{d}\omega,
\]
and the $\chi^2$ and KL divergences, which may be infinite,
\[
    \chi^2\Par{\pi \| \mu} \defeq \int_\Omega \Par{\frac{\pi(\omega)}{\mu(\omega)} - 1}^2 \mu(\omega) \dd \omega,\quad\KL(\pi\|\mu)\defeq \int_\Omega \pi(\omega)\log\frac{\pi(\omega)}{\mu(\omega)}\mathrm{d}\omega.
\]
For a measure $\mu \in \calP(\Omega)$ and $f: \Omega \to \R$, we write $\E_\mu [f]=\int_\Omega f(\omega) \mu(\omega) \dd \omega $ and
\[
    \Var_\mu[f] \defeq \E_\mu[f^2]-(\E_\mu[f])^2,
    \quad
    \Ent_\mu[f]\defeq \E_\mu[f\log f]-(\E_\mu [f])\log(\E_\mu[f]),
    \label{eq:variance-entropy-definitions}
\]
where $0 \log 0 \defeq 0$. When $\Ent_\mu$ is applied to $f$ it is assumed that $f$ is nonnegative. Comparing the above displays gives the standard facts that $\chi^2(\pi\|\mu) = \Var_\mu[\frac \pi \mu ]$ and $\KL(\pi\|\mu) = \Ent_\mu[\frac \pi \mu]$. We also use $\Cov[X]$ to denote the covariance matrix of a vector-valued random variable $X$, and more generally, for vector-valued $X, Y$, we let $\Cov[X, Y] \defeq \E[XY^\top] - \E[X]\E[Y]^\top$ entrywise.

\textbf{Standard distributions.} We set up notation for common distribution families in this paper. For $\vw \in \Delta_k$, we write $\Cat(\vw)$ to denote the categorical distribution induced by $\vw$ (i.e., $i \sim \Cat(\vw)$ takes the value $i = j$ with probability $\vw_j$).
We write $\Normal(\boldsymbol{\mu},\boldsymbol{\Sigma})$ for the multivariate Gaussian with mean $\boldsymbol{\mu}\in\R^d$ and covariance $\boldsymbol{\Sigma}\in\PSD^{d\times d}$. For $\valpha \in \R^k_{>0}$ we let $\Dir(\valpha)$ denote the Dirichlet distribution with parameters $\valpha$, i.e., the distribution over $\vx \in \Delta_k$ with density $\propto \prod_{i \in [k]} \vx_i^{\valpha_i - 1}$.

\textbf{Computational model.} We work in the real RAM model, where standard operations take $O(1)$ time. We also assume that explicit one-dimensional sampling, CDF, or inverse CDF evaluation takes $O(1)$ time; our applications only use this for standard distributions (e.g., uniform or Gaussian).

\subsection{Markov chains and functional inequalities}\label{ssec:markov-prelim}

Let $\sfP$ be a Markov kernel reversible with respect to a probability measure $\pi \in \calP(\Omega)$. Its Dirichlet form is a bilinear operator on functions $f, g: \Omega \to \R$:
\begin{equation}
    \mathcal E_{\sfP}(f,g)
    \defeq \frac12\iint_{\Omega \times \Omega}
    \bigl(f(\omega)-f(\omega')\bigr)
    \bigl(g(\omega)-g(\omega')\bigr)
    \pi(\omega)\sfP(\omega,\omega') \dd \omega \dd \omega'.
    \label{eq:dirichlet-form}
\end{equation}
For $\lam > 0$, we say that $\sfP$ satisfies a $\lambda$-Poincar\'e inequality ($\lambda$-PI) if
\begin{equation}
    \Var_\pi[f]\leq \frac1\lambda\mathcal E_{\sfP}(f,f)
    \label{eq:markov-pi}
\end{equation}
for every square-integrable $f$. We say that it satisfies a modified log-Sobolev inequality ($\lambda$-MLSI) if
\begin{equation}
    \Ent_\pi[f] \leq \frac1\lambda\mathcal E_{\sfP}(f,\log f)
    \label{eq:markov-mlsi}
\end{equation}
for every positive $f$ for which the two sides are finite. It is well-known that these functional inequalities imply quantitative convergence to stationarity, which we recall here.

\begin{proposition}[Chapters 12 and 13, \cite{LevinPW09}, and Theorem 2.4, \cite{BT06}]\label{prop:fi_to_mix}
Let $\sfP$ be a reversible Markov kernel with respect to $\pi \in \calP(\Omega)$, and let $\lazy(\sfP)$ denote the kernel that at each step, transitions according to $\sfP$ or does not transition, each with probability $\half$. If $\sfP$ satisfies a $\lambda$-PI, then 
\[\chi^2\Par{\nu\lazy(\sfP) \| \pi} \le \Par{1 - \frac \lam 2}^2\chi^2\Par{\nu \| \pi},\text{ for all } \nu \in \calP(\Omega): \chi^2(\nu \| \pi) < \infty.\]
Moreover, let $\poisson(\sfP)$ denote the kernel that at each step, generates $n \in \Z_{\ge 0}$ according to the Poisson distribution with rate $1$, and then transitions according to $\sfP^n$. If $\sfP$ satisfies a $\lam$-MLSI, then
\[\KL\Par{\nu\poisson(\sfP) \| \pi} \le \exp(-\lambda)\KL\Par{\nu \| \pi},\text{ for all }\nu \in \calP(\Omega): \KL(\nu \| \pi) < \infty. \]
\end{proposition}
\subsection{Exponential family calculus}\label{ssec:expfam}

This paper frequently uses the calculus of exponential families, which we briefly recall here. Let $\pi \in \calP(\Omega)$, and let $\vt: \Omega \to \R^d$ be a vector-valued function (the ``sufficient statistic''). For a \emph{linear tilt} $\vv \in \R^d$, we define the \emph{tilted distribution} $\calT_{\vv, \vt}\pi$ to be the distribution with density
\begin{equation}\label{eq:expfam}\calT_{\vv, \vt}\pi(\omega) \propto \exp\Par{\ip{\vv}{\vt(\omega)}} \pi(\omega).\end{equation}
We also denote the normalizing constant of $\calT_{\vv, \vt}\pi$ by
\begin{equation}\label{eq:Zdef}Z_{\vt}(\vv) \defeq \int_\Omega \exp\Par{\ip{\vv}{\vt(\omega)}} \pi(\omega)\dd \omega.\end{equation}
Whenever $\vt$ is the identity function, we omit it from subscripts for simplicity.
The normalizing constant of exponential families admits the following convenient calculus.
\begin{fact}\label{fact:cgf}
Let $\pi \in \calP(\Omega)$, $\vt: \Omega \to \R^d$, and $\vv \in \R^d$. Then if $Z_{\vt}$ is finite in a neighborhood of $\vv$,
\[\nabla \log Z_{\vt}(\vv) = \E_{\calT_{\vv, \vt}\pi}[\vt],\quad \nabla^2 \log Z_{\vt}(\vv) = \Cov_{\calT_{\vv, \vt}\pi}[\vt], \]
and for any bounded $f: \Omega \to \R$,
\[\nabla_{\vv} \Par{\E_{\calT_{\vv, \vt}\pi}[f]} = \Cov_{\calT_{\vv, \vt}\pi}[\vt, f].\]
\end{fact}

We record an elementary consequence of Fact~\ref{fact:cgf}.

\begin{lemma}\label{lem:mgf_cov}
Let $\pi \in \calP(\Omega)$ and $\vt: \Omega \to \R^d$. Then the following conditions are equivalent: 
\begin{equation}\label{eq:cov_cond}\Cov_{\calT_{\vv, \vt}\pi}[\vt] \preceq \beta \Id_d\text{ for all } \vv \in \R^d,\end{equation}
and
\begin{equation}\label{eq:mgf_cond}\log\E_{\calT_{\vv, \vt}\pi}\Brack{\exp\Par{\ip{\vu}{\vt - \E_{\calT_{\vv, \vt}\pi}[\vt]}}} \le \frac{\beta}{2}\norm{\vu}_2^2 \text{ for all } \vu,\vv \in \R^d.\end{equation}
\end{lemma}
\begin{proof}
Let $F(\vv) \defeq \log Z_{\vt}(\vv)$, so that a direct calculation shows that the left-hand side of \eqref{eq:mgf_cond} is 
\begin{equation}\label{eq:kl-breg}\log\Par{\exp\Par{-\ip{\vu}{\E_{\calT_{\vv, \vt}\pi}[\vt]}} \frac{Z_{\vt}(\vv + \vu)}{Z_{\vt}(\vv)}} = F(\vv + \vu) - F(\vv) - \ip{\nabla F(\vv)}{\vu},\end{equation}
where we used Fact~\ref{fact:cgf}. Thus, the condition \eqref{eq:mgf_cond} states that $F$ is $\beta$-smooth (Section 1.2.2, \cite{Nesterov04}).
Moreover, Fact~\ref{fact:cgf} shows that \eqref{eq:cov_cond} is equivalent to
\[\nabla^2 F(\vv) \preceq \beta \Id_d \text{ for all } \vv \in \R^d.\]
The claim follows because this is also equivalent to $\beta$-smoothness (Theorem 2.1.5, \cite{Nesterov04}).
\end{proof}
\section{Hierarchical Posterior Sampling Toolkit}
\label{sec:framework}

In this section, we develop two ingredients of a toolkit for posterior sampling in hierarchical Bayesian settings. The first, \emph{estimation as preconditioning}, is introduced in Section~\ref{ssec:precondition} and is based on a result known as the LCV lemma by the information theory community \cite{LiuCV2017, BhattHKRS18}. The second, \emph{functional inequalities for mixtures}, is a framework for proving Poincar\'e and log-Sobolev inequalities adapted from \cite{Srinivasan26}, along with its specialization to Gibbs chains. 

While these tools have been previously used in isolation to understand the geometry of posterior distributions and analyze sampling algorithms, it is their interplay in the design of posterior samplers for hierarchical Bayesian settings that particularly motivates this paper. 

\subsection{Estimation as preconditioning}\label{ssec:precondition}

Posterior landscapes in Bayesian statistics can often exhibit highly nonuniform behavior, depending on what signal the observations provide. A recent precursor to this work \cite{KSTZ25} shows how in such settings, frequentist point estimators can be applied in a preprocessing step to tame the posterior geometry. This strategy is made quantitative through the following fact, which is known in the information theory community as the LCV lemma \cite{LiuCV2017, BhattHKRS18}. It is worth noting that this fundamental fact appears to have been discovered in several different forms \cite{Donoho02, Mackay03, KudekarKMPU16}; indeed, we first learned of this result from \cite{JalalADPDT21}.

\begin{proposition}[Proposition 4, \cite{KSTZ25}]\label{prop:precondition}
Let $\met(\cdot, \cdot)$ be a metric over $\Omega \times \Omega$, $\eps > 0$, $\delta \in (0, 1)$, and $\pi \in \calP(\Omega)$. Let $\omega \sim \pi$, let $\calF: \Omega \to \Omega'$ be an arbitrary (possibly randomized) forward operator, and let $\phi = \calF(\omega)$ be observations. If any (possibly randomized) estimator $\calA: \Omega' \to \Omega$ satisfies
\[\Pr\Brack{\met\Par{\calA(\phi), \omega} > \eps} \le \delta,\]
where probabilities are over $\omega$, $\calF$, and $\calA$, then letting $\widehat{\omega}$ be a random sample from the posterior distribution $\pi(\cdot \mid \phi)$,
\[\Pr\Brack{\met\Par{\widehat{\omega}, \omega} > 2\eps} \le 2\delta.\]
\end{proposition}

The message of Proposition~\ref{prop:precondition} is that if any estimator can take observations of a draw $\omega \sim \pi$ and recover it up to low error except with low probability, then a random draw from the posterior distribution also has this recovery guarantee, up to constant factors. This can be interpreted as a statement about posterior localization, i.e., a good estimator certifies that the posterior mass is concentrated in a ball. However, it can also impact the design of efficient samplers, by restricting Markov chains to regions where they exhibit favorable mixing behavior.

As an example of the utility of Proposition~\ref{prop:precondition}, \cite{KSTZ25} showed how to use frequentist estimators for sparse linear regression to sample from spike-and-slab posteriors at any SNR. In particular, they applied sparse recovery algorithms with $\ell_\infty$ guarantees to first estimate ``heavy'' signal coordinates substantially above the noise level. After restricting their sampler to always include these coordinates, which loses negligible total variation distance to the true posterior due to Proposition~\ref{prop:precondition}, the remaining posterior landscape was much more well-behaved.

In our clustering setting, there are information-theoretic barriers to using Proposition~\ref{prop:precondition} below certain SNRs (see \cite{BanksMVVX18} for a related precise statement). In a hierarchical Bayesian model, however, Proposition~\ref{prop:precondition} can instead be applied to estimators for an auxiliary latent variable. To quantify the algorithmic effect of this auxiliary preconditioning, we turn to Section~\ref{subsec:mixture-inequalities}.

\subsection{Functional inequalities for mixtures}\label{subsec:mixture-inequalities}

Recently, \cite{Srinivasan26} built upon a line of ``two-scale criteria''  \cite{BlowerB06, OttoR07, GOVW09, Lel09, MouHWBJ19, GeLR20} to give a general framework for proving functional inequalities for measures expressible as mixtures. Here, we specialize \cite{Srinivasan26} to mixtures of members of an exponential family (Section~\ref{ssec:expfam}), and derive an easy-to-use two-scale criterion. Specifically, let
\begin{equation}\label{eq:mixture}\pi \defeq \int \pi_{\vv} \nu(\vv) \dd \vv \in \calP(\Omega),\end{equation}
where $\vv \in \R^d$ is drawn from a mixing measure $\nu \in \calP(\R^d)$, and each component $\pi_{\vv} \in \calP(\Omega)$ satisfies, for a common base measure $\mu \in \calP(\Omega)$ and sufficient statistic $\vt: \Omega \to \R^d$,
\begin{equation}\label{eq:component}\pi_{\vv} \defeq \calT_{\vv,\vt} \mu.\end{equation}

Lemma~\ref{lem:mixture} proves variance and entropy comparison inequalities for $\pi$, assuming the mixing measure $\nu$ and components $\pi_{\vv}$ are appropriately controlled. While these are not PIs or LSIs on their own, they imply PIs and LSIs when the Markov kernel of interest $\sfP$ can be decomposed into kernels $\sfP_{\vv}$ by component $\vv$. In such cases, Lemma~\ref{lem:mixture} can lift PIs or LSIs for each component pair $(\sfP_{\vv}, \pi_{\vv})$ into a corresponding functional inequality for $(\sfP, \pi)$.

We elaborate on this lifting technique in Appendix~\ref{app:applications}, and apply it to Glauber dynamics in Ising models and data augmentation Markov chains in econometrics. Our main applications only require the specialization of this technique to \emph{Gibbs samplers}, derived in Proposition~\ref{prop:gibbs_mixture}.

\begin{lemma}[Adapted from Theorem 3.2, \cite{Srinivasan26}]
\label{lem:mixture}
In the setting of \eqref{eq:mixture}, \eqref{eq:component}, let $\lambda > 0$, $\beta \ge 0$, and assume that $Z_{\vt}(\vv) < \infty$ for all $\vv \in \R^d$.
\begin{enumerate}
\item If for all $\vv \in \R^d$ and all smooth $g: \R^d \to \R$ with $\E_\nu[g^2] < \infty$,
\begin{equation}\label{eq:var_assumptions}
\Cov_{\pi_{\vv}}[\vt] \preceq \beta \Id_d,\quad \Var_\nu[g] \le \frac 1 \lambda \E_\nu\Brack{\norm{\nabla g}_2^2}, \\
\end{equation}
then all $f: \Omega \to \R$ with $\E_\pi[f^2] < \infty$ satisfy
\[\Var_\pi[f] \le \Par{1 + \frac \beta \lambda} \E_{\vv \sim \nu}\Brack{\Var_{\pi_{\vv}}[f]}.\]\label{item:variance_mix}
\item If for all $\vu, \vv \in \R^d$ and all smooth $g: \R^d \to \R_{>0}$ with $\Ent_\nu[g]<\infty$,
\begin{equation}\label{eq:ent_assumptions}
\log\E_{\pi_{\vv}}\Brack{\exp\Par{\ip{\vu}{\vt - \E_{\pi_{\vv}}[\vt]}}} \le \frac \beta 2 \norm{\vu}_2^2,\quad \Ent_\nu[g] \le \frac 1 {2\lambda} \E_\nu\Brack{\frac{\norm{\nabla g}_2^2}{g}},
\end{equation}
then all $f: \Omega \to \R_{> 0}$ with $\Ent_\pi[f] < \infty$ satisfy
\[\Ent_\pi[f] \le \Par{1 + \frac \beta \lam}\E_{\vv \sim \nu}\Brack{ \Ent_{\pi_{\vv}}[f]}.\]\label{item:entropy_mix}
\end{enumerate}
\end{lemma}

\begin{proof}
Our proof strategy is to apply variance and entropy decomposition by conditioning on $\vv$, and then control the terms corresponding to the conditional mean 
\[m_f(\vv) \defeq \E_{\pi_{\vv}}[f]\]
by using the assumptions, the identities in Fact~\ref{fact:cgf}, and variants of convex duality. Throughout, we assume $f$ is bounded so Fact~\ref{fact:cgf} applies, and lift this assumption at the end.

To prove Item~\ref{item:variance_mix}, the law of total variance gives
\begin{equation}\label{eq:totvar}
 \Var_\pi[f]=\E_{\vv \sim \nu}\Brack{\Var_{\pi_{\vv}}[f]}+\Var_\nu[m_f].
\end{equation}
To control the second term $\Var_\nu[m_f]$, we use the second assumption in \eqref{eq:var_assumptions}, which requires a bound on $\nabla m_f$. For every $\vv \in \R^d$ and unit vector $\vu \in \R^d$, Fact~\ref{fact:cgf}, the Cauchy-Schwarz inequality, and the first assumption in \eqref{eq:var_assumptions} respectively imply
\[
 \ip{\vu}{\nabla m_f(\vv)}^2
 =\Cov_{\pi_{\vv}}[\ip{\vu}{\vt},f]^2
 \leq\Var_{\pi_{\vv}}[\ip{\vu}{\vt}]\Var_{\pi_{\vv}}[f]
 \leq\beta\Var_{\pi_{\vv}}[f].
\]
Maximizing over unit vectors $\vu$ shows that
\[
 \normtwo{\nabla m_f(\vv)}^2\leq\beta\Var_{\pi_{\vv}}[f],
\]
and combining with the second assumption in \eqref{eq:var_assumptions} gives
\[\Var_\nu[m_f] \le \frac \beta \lambda \E_{\vv \sim \nu}[\Var_{\pi_{\vv}}[f]].\]
Combining with \eqref{eq:totvar} establishes Item~\ref{item:variance_mix}. Similarly, to prove Item~\ref{item:entropy_mix}, the law of total entropy gives
\begin{equation}
 \Ent_\pi[f]=\E_{\vv \sim \nu}\Brack{\Ent_{\pi_{\vv}}[f]}+\Ent_\nu[m_f].
 \label{eq:total-entropy}
\end{equation}
To control the second term, we again bound $\nabla m_f$. Fix $\vv \in \R^d$ and a unit vector $\vu \in \R^d$, and define a random variable $h$ (as a function of $\omega \in \Omega$) and measure $\rho \in \calP(\Omega)$ by
\[h \defeq \ip{\vu}{\vt - \E_{\pi_{\vv}}[\vt]},\quad \rho = \frac{f}{m_f(\vv)}\pi_{\vv}.\]
Then Fact~\ref{fact:cgf} and a direct calculation respectively give
\[\ip{\vu}{\nabla m_f(\vv)} = \E_{\pi_{\vv}}[fh],\quad \KL\Par{\rho \| \pi_{\vv}} = \frac{\Ent_{\pi_{\vv}}[f]}{m_f(\vv)}.\]
Now for all $c \in \R$, the definition of $\rho$, the Donsker-Varadhan variational representation of KL divergence, and the first assumption in \eqref{eq:ent_assumptions} respectively imply
\[\frac{c \E_{\pi_{\vv}}[fh]}{m_f(\vv)}= c \E_\rho[h] \le \KL\Par{\rho \| \pi_{\vv}} + \log \E_{\pi_{\vv}}[\exp(c h)] \le \KL\Par{\rho \| \pi_{\vv}}+ \frac{\beta c^2}{2}. \]
Choosing the optimal $c = \pm\sqrt{\frac 2 \beta \KL(\rho \| \pi_{\vv})}$ (to match signs with $\E_{\pi_{\vv}}[fh]$) and squaring then yields
\[\ip{\vu}{\nabla m_f(\vv)}^2 = \E_{\pi_{\vv}}[fh]^2 \le 2\beta m_f(\vv)\Ent_{\pi_{\vv}}[f].\]
Finally, maximizing over unit vectors $\vu$ and combining with the second assumption in \eqref{eq:ent_assumptions} shows 
\[\Ent_\nu[m_f] \le \frac \beta \lambda \E_{\vv \sim \nu}\Brack{\Ent_{\pi_{\vv}}[f]},\]
and Item~\ref{item:entropy_mix} follows by combining this with \eqref{eq:total-entropy}. Note that when $\beta = 0$, the choice of $c$ no longer applies, but this case follows by a limiting argument.

We finally handle the boundedness issue by truncation. For $M > 0$, let $f_M$ be $f$ clipped to $[-M, M]$. Then $f_M \to f$ in $L^2(\pi)$ by dominated convergence, and thus both sides of Item~\ref{item:variance_mix} converge as $M \to \infty$. Similarly, for Item~\ref{item:entropy_mix}, we apply dominated convergence to $f_M$ and $f_M\log f_M$.
\end{proof}

We briefly remark on the assumptions \eqref{eq:var_assumptions}, \eqref{eq:ent_assumptions} used by Lemma~\ref{lem:mixture}. The first assumption in \eqref{eq:ent_assumptions} is equivalent to the first assumption in \eqref{eq:var_assumptions}, as shown by Lemma~\ref{lem:mgf_cov}. On the other hand, it is a classical fact that the second assumption in \eqref{eq:ent_assumptions} is strictly stronger than the second assumption in \eqref{eq:var_assumptions}, which can be recovered by taking $g \gets 1 + \epsilon g$ in \eqref{eq:ent_assumptions} for vanishing $\eps$. Indeed, these conditions are continuous-time analogs of a PI \eqref{eq:markov-pi} and LSI \eqref{eq:markov-mlsi}, when the Dirichlet form $\calE$ corresponds to the Langevin dynamics. For further background, we recommend Section 5.1 of \cite{Ledoux01}.

We now specialize Lemma~\ref{lem:mixture} to Gibbs sampling (i.e., alternating sampling from conditional distributions) on a joint space. Let $\nu \in \calP(\R^m)$ and let $\vs: \R^m \to \R^d$ be differentiable on the support of $\nu$. Following the notation \eqref{eq:component}, define a joint density $\tpi$ over $(\vw, \omega) \in \R^m \times \Omega$ by
\begin{equation}\label{eq:joint}\tpi(\vw, \omega) = \nu(\vw) \pi_{\vs(\vw)}(\omega).\end{equation}
In other words, $\tpi$ differs from the mixture $\pi$ \eqref{eq:mixture} in two ways. First, it is a joint density that ``remembers'' the component index $\vw$. Second, the components are measures tilted by $\vs(\vw)$, so equivalently, $\nu$ in \eqref{eq:mixture} is the pushforward of $\nu$ above by $\vs$.

The transitions of the Gibbs kernel $\sfP$ on $\Omega$ are as follows: from $\omega \in \Omega$, we draw
\begin{equation}\label{eq:gibbs_kernel}\vw \sim \tpi(\cdot \mid \omega),\quad \omega' \sim \tpi(\cdot \mid \vw) = \pi_{\vs(\vw)},  \end{equation}
and step to $\omega'$. Here, we abused notation and denoted  $\vw$-conditional distributions by $\tpi(\cdot \mid \omega)$ and $\omega$-conditional distributions by $\tpi(\cdot \mid \vw)$. We provide some basic facts about Gibbs sampling.

\begin{lemma}\label{lem:gibbs}
In the setting of \eqref{eq:component}, \eqref{eq:joint}, the Gibbs kernel $\sfP$ \eqref{eq:gibbs_kernel} is reversible with respect to
\[\pi = \int \pi_{\vs(\vw)} \nu(\vw) \dd \vw,\]
and its Dirichlet form satisfies
\[\calE_{\sfP}\Par{f, g} = \E_{\vw \sim \nu}\Brack{\Cov_{\pi_{\vs(\vw)}}\Brack{f, g}}.\]
\end{lemma}
\begin{proof}
For the first item, we directly compute
\begin{align*}\pi(\omega) \sfP(\omega, \omega') &=\pi(\omega) \int \tpi(\vw \mid \omega) \pi_{\vs(\vw)}(\omega') \dd \vw \\
&= \int \tpi(\vw, \omega)\pi_{\vs(\vw)}(\omega') \dd \vw = \int \nu(\vw)\pi_{\vs(\vw)}(\omega)\pi_{\vs(\vw)}(\omega')\dd \vw.\end{align*}
This last expression is clearly symmetric in $(\omega, \omega')$, proving reversibility. For the second item, 
\begin{align*}
\calE_{\sfP}(f, g) &= \half \int \Par{\iint_{\Omega \times \Omega}(f(\omega)-f(\omega'))(g(\omega)-g(\omega')) \pi_{\vs(\vw)}(\omega)\pi_{\vs(\vw)}(\omega')\dd\omega\dd\omega'} \nu(\vw) \dd \vw \\
&= \half \int \Par{2\E_{\pi_{\vs(\vw)}}\Brack{fg} - 2\E_{\pi_{\vs(\vw)}}\Brack{f}\E_{\pi_{\vs(\vw)}}\Brack{g}} \nu(\vw)\dd\vw =  \E_{\vw \sim \nu}\Brack{\Cov_{\pi_{\vs(\vw)}}\Brack{f, g}},
\end{align*}
where the first line plugged our earlier derivation of $\pi(\omega)\sfP(\omega,\omega')$ into the definition \eqref{eq:dirichlet-form}, and the second used that $\omega, \omega'$ are i.i.d.\ $\sim \pi_{\vs(\vw)}$ in the inner integral.
\end{proof}

\begin{proposition}\label{prop:gibbs_mixture}
In the setting of \eqref{eq:component}, \eqref{eq:joint}, suppose that $Z_{\vt}(\vv) < \infty$ for all $\vv \in \R^d$, and 
\begin{equation}\label{eq:gammadef}\normop{\mj\vs(\vw)} \le \gamma \text{ for all } \vw \in \supp(\nu)\end{equation}
for some $\gamma > 0$, where $\mj$ denotes the Jacobian. Let $\sfP$ be the Gibbs kernel \eqref{eq:gibbs_kernel}, and $\pi \defeq \E_{\vw \sim \nu}[\pi_{\vs(\vw)}]$.
\begin{enumerate}
    \item If \eqref{eq:var_assumptions} holds (with $d \gets m$), then for every $\rho \in \calP(\Omega)$ with $\chi^2(\rho \| \pi) < \infty$,
    \[\chi^2\Par{\rho\sfP \| \pi} \le \Par{1 - \frac{\lam}{\lam + \beta\gamma^2}} \chi^2\Par{\rho \| \pi}.\]\label{item:chis_contract}
    \item \label{item:kl_contract} If \eqref{eq:ent_assumptions} holds (with $d \gets m$), then for every $\rho \in \calP(\Omega)$ with $\KL(\rho \| \pi) < \infty$,
    \[\KL\Par{\rho\sfP \| \pi} \le \Par{1 - \frac{\lam}{\lam + \beta\gamma^2}}\KL\Par{\rho\|\pi}.\]
\end{enumerate}
\end{proposition}
\begin{proof}
For any smooth $g: \R^d \to \R$, the chain rule and our assumption imply
\[\norm{\nabla\Par{g \circ \vs}(\vw)}_2 = \norm{\Par{\mj\vs(\vw)}^\top\nabla g(\vs(\vw))}_2 \le \gamma \norm{\nabla g(\vs(\vw))}_2.\]
Therefore, letting $\hnu \defeq \vs_\sharp \nu$ be the pushforward of $\nu$ under $\vs$, the assumptions \eqref{eq:var_assumptions} and \eqref{eq:ent_assumptions} respectively imply their counterparts with $\hnu$ in place of $\nu$, with a constant of $\frac{\lam}{\gamma^2}$.

We next prove Item~\ref{item:chis_contract}, the $\chi^2$ contraction bound. Combining Lemmas~\ref{lem:mixture} and~\ref{lem:gibbs} shows
\begin{equation}\label{eq:gibbs_pi}
\Var_\pi[f] \le \Par{1 + \frac{\beta \gamma^2}{\lam}}\E_{\vw \sim \nu}\Brack{\Var_{\pi_{\vs(\vw)}}[f]} = \Par{1 + \frac{\beta \gamma^2}{\lam}}\calE_{\sfP}(f, f).\end{equation}
Now let $f \defeq \frac \rho \pi$ so that $\Var_\pi[f] = \chi^2(\rho \| \pi)$, and let $m_f(\vw) \defeq \E_{\pi_{\vs(\vw)}}[f]$ analogously to the proof of Lemma~\ref{lem:mixture}. Then the density of $\vw$ from the first half of the Gibbs step \eqref{eq:gibbs_kernel} is
\[\int f(\omega)\pi(\omega)\tpi(\vw \mid \omega) \dd \omega = \int f(\omega)\tpi(\vw, \omega)\dd\omega = m_f(\vw)\nu(\vw),\]
and therefore by the data processing inequality,
\begin{equation}\label{eq:dpi_chis}\chi^2\Par{\rho\sfP \| \pi} \le \chi^2\Par{m_f\nu \| \nu} = \Var_\nu[m_f].\end{equation}
On the other hand, the law of total variance gives
\begin{align*}\Var_\pi[f] = \E_{\vw \sim \nu}\Brack{\Var_{\pi_{\vs(\vw)}}[f]} + \Var_\nu[m_f] \ge \frac 1 {1 + \frac{\beta\gamma^2}{\lam}}\Var_\pi[f] + \chi^2\Par{\rho\sfP \| \pi},\end{align*}
where the inequality applied \eqref{eq:gibbs_pi} and \eqref{eq:dpi_chis}. Rearranging the above display and using $\Var_\pi[f] = \chi^2(\rho\|\pi)$ proves Item~\ref{item:chis_contract}. Our proof of Item~\ref{item:kl_contract}, the KL contraction bound, is completely analogous. We require one helper fact: for every probability measure $\rho$ and compatible positive function $f$,
\[\Ent_\rho[f] \le \Cov_\rho[f, \log f].\]
This can be shown by directly expanding definitions and applying Jensen's inequality.
Combining the above display with Lemmas~\ref{lem:mixture} and~\ref{lem:gibbs} then implies
\begin{equation}\label{eq:gibbs_mlsi}\Ent_\pi[f] \le \Par{1 + \frac{\beta\gamma^2}{\lam}}\E_{\vw \sim \nu}\Brack{\Ent_{\pi_{\vs(\vw)}}[f] } \le \Par{1 + \frac{\beta\gamma^2}{\lam}} \calE_{\sfP}(f, \log f).\end{equation}
The rest of the proof of Item~\ref{item:kl_contract} proceeds exactly as in our proof of Item~\ref{item:chis_contract}, because the KL divergence also satisfies the data processing inequality; we omit it for brevity.
\end{proof}

The intermediate steps \eqref{eq:gibbs_pi}, \eqref{eq:gibbs_mlsi} in the proof of Proposition~\ref{prop:gibbs_mixture} actually directly showed that $\sfP$ satisfies a PI \eqref{eq:markov-pi} or MLSI \eqref{eq:markov-mlsi} under the stated assumptions. These functional inequalities can generically be converted into convergence rates for modifications of $\sfP$ using Proposition~\ref{prop:fi_to_mix}. However, for our Gibbs sampling applications, we can bypass these modifications and directly prove convergence, using data processing and variance or entropy decomposition.
\section{Gaussian Mixture Models}\label{sec:gmm}

In this section, we apply Section~\ref{sec:framework} to posterior sampling in Gaussian mixture models. We begin by defining the problem and our algorithm in Section~\ref{subsec:gmm-model}. We then analyze convergence of our sampler in Section~\ref{subsec:gmm-analysis}, used to handle the challenging intermediate signal-to-noise regime. We finally combine this result with a simple algorithm in the high SNR setting in Section~\ref{subsec:gmm-noise} to give our main result. Our analysis in Section~\ref{subsec:gmm-analysis} relies on several helper results, e.g., a localization guarantee and local curvature bounds for posterior marginals, that we defer to Appendix~\ref{app:curvature}.

\subsection{Setup}\label{subsec:gmm-model}

\textbf{Problem statement.} We begin by defining the statistical model studied in this section.
\begin{model}[Dirichlet-Gaussian mixture model]\label{model:gmm}
Let $(k, d, n) \in \N^3$, $\sigma>0$, and $\valpha\in [a, A]^k$. Draw
\[
    \vws \sim\Dir(\valpha),
    \quad
    \vmus_i\overset{\iid}{\sim}\Normal\Par{\0_d,\frac 1 d \Id_d} \text{ for all } i\in[k],
\]
all independently. 
Conditional on $(\vws,\vmus_{[k]})$, generate independent pairs $(\iotas_j,\vx_j)$ for all $j \in [n]$
\[
    \iotas_j\sim\Cat(\vw),
    \quad
    \vx_j\mid\iotas_j\sim\Normal(\vmu_{\iotas_j},\sig^2\Id_d).
\]

We observe $\vx_{[n]}\defeq(\vx_1,\ldots,\vx_n)$, but not $\vws$, $\vmus_{[k]} \defeq (\vmus_1, \ldots, \vmus_k)$, or $\iotas_{[n]} \defeq (\iotas_1, \ldots, \iotas_n)$. We assume knowledge of $k$, $d$, $n$, $\sigma$, and $\valpha$.
\end{model}

The normalization in Model~\ref{model:gmm} places the means $\vmus_{[k]}$ at pairwise constant distances (i.e., $\norms{\vmus_i - \vmus_j}_2 = \Theta(1)$ for $i \neq j$), whereas typical samples $\vx \sim \calN(\vmus_i, \sigma^2 \id_d)$ and $\vx' \sim \calN(\vmus_j, \sigma^2 \id_d)$ are at distance roughly $\sigma$ from their component means, when projected onto the line between $\vmus_i$ and $\vmus_j$. Thus, $\sigma^{-1}$ has a natural interpretation as a signal-to-noise ratio.

Model~\ref{model:gmm} directly extends
the symmetric Dirichlet model in Section 1.2, \cite{TD14} to general parameters $\valpha$. It also is closely related to several prior Bayesian models in the literature, e.g., \cite{DieboltR94, Chib95} state versions of Model~\ref{model:gmm} that allow for nonuniform variances $\sigma$ in each component, and the version in \cite{Neal00} allows for an infinite number of components (i.e., assignments arise from a Dirichlet process mixture). We focus on Model~\ref{model:gmm} as a clean abstraction that retains the documented challenges of sampling from Bayesian mixture models \cite{CeleuxHR00, Stephens00, JHS05, TD14}.

We next define our main posterior sampling problem. Our aim is to draw labels $\iota_{[n]} \in [k]^n$ for the observed samples $\vx_{[n]}$ from the true posterior law under Model~\ref{model:gmm}, denoted
\begin{equation}\label{eq:posterior_def}
    \pi(\iotas_{[n]})\defeq\Law(\iotas_{[n]}\mid\vx_{[n]}).
\end{equation}

\begin{problem}\label{problem:gmm}
Given $\vx_{[n]}$ from Model~\ref{model:gmm} and $\delta \in (0, \half)$, output $\iotan \in [k]^n$ such that, following \eqref{eq:posterior_def},
\[\Pr\Brack{\TV\Par{\Law(\iotan), \pi} \le  \delta} \ge 1 - \delta.\]
Here the outer probability is over the randomness of Model~\ref{model:gmm}.
\end{problem}

As is typical in posterior sampling, there are two sources of failure in Problem~\ref{problem:gmm}: the underlying model may not produce meaningful observations, and the posterior sampler has inexact convergence. In particular, we allow for a $\delta$-probability ``bad event'' over Model~\ref{model:gmm}, which captures impediments to efficient clustering, such as samples lying far from their component mean.

Model~\ref{model:gmm} gives a joint distribution over the observed samples $\vxn$, and the latent assignments $\iotan^\star$ and parameters $\vws, \vmuk^\star$. Throughout the rest of the section, we treat the observed $\vxn$ as fixed. 

We next consider the marginal law of $\vths \defeq (\vws, \vmuks) \in \Theta$, where the parameter domain is
\[\Theta \defeq \Delta_k \times (\R^d)^k.\]
Let $\phi_\sigma(\vx) \propto \exp(-\frac 1 {2\sigma^2}\norm{\vx}_2^2)$ denote the density of $\calN(\0_d, \sig^2 \id_d)$. For fixed $\vth = (\vw, \vmuk) \in \Theta$, we compute the mixture density and overall observation likelihood:
\begin{equation}
    \label{eq:gmm-likelihood}
    p_{\vth}(\vx)\defeq\sum_{i\in[k]} \vw_i\varphi_\sig(\vx-\vmu_i),
    \quad
    L_{\vth}(\vx_{[n]})\defeq\prod_{j\in[n]} p_{\vth}(\vx_j).
\end{equation}
Analogously to \eqref{eq:posterior_def}, we denote the posterior law of the parameters under Model~\ref{model:gmm} by the shorthand
\begin{equation}\label{eq:parameter_posterior_def}
\Pi(\vth) \defeq \Law\Par{\vth \mid \vxn} \propto L_{\vth}(\vxn) \exp\Par{-\frac d 2 \sum_{i \in [k]}\norm{\vmu_i}_2^2}
    \prod_{i\in[k]} \vw_i^{\valpha_i-1},
\end{equation}
where the form of the posterior density follows from Bayes' rule. Henceforth, we use $\vths$ to denote the true latent random variable from Model~\ref{model:gmm}, whose conditional law on $\vxn$ follows $\Pi$.

We next observe that, for fixed parameters $\vth \in \Theta$, it is straightforward to sample from the conditional law of the assignments $\iotan$ given both $(\vxn, \vth)$ (under Model~\ref{model:gmm}).
\begin{lemma}\label{lem:sample_assignments}
Following \eqref{eq:posterior_def}, \eqref{eq:parameter_posterior_def}, let $\vth$ satisfy $\TV(\Law(\vth), \Pi) \le \delta$. Then we can compute $\iotan \in [k]^n$ such that $\TV(\Law(\iotan), \pi) \le \delta$ in time $O(ndk)$.
\end{lemma}
\begin{proof}
By the data processing inequality (convexity of $\TV$), it is enough to sample $\iotan^\star$ from the conditional law (under Model~\ref{model:gmm}) of the assignments given $(\vxn, \vths = \vth)$. In particular, the law of $\vth \sim \Pi$ after applying this conditional sampler is exactly $\pi$ by taking total expectations.

We now work out the conditional law of $\iotan^\star \mid \vxn, \vths = \vth$ in closed form:
\begin{equation}
    \Pr\Brack{\iotas_j=i\mid \vths = \vth,\vxn}
    =\frac{\vw_i\varphi_\sig(\vx_j-\vmu_i)}
    {p_{\vth}(\vx_j)},
    \text{ for all } j\in[n],\; i\in[k].
    \label{eq:responsibilities}
\end{equation}
The runtime claim now follows because for a fixed $j \in [n]$, evaluating \eqref{eq:responsibilities} for all $i \in [k]$ takes time $O(dk)$, which is dominated by the cost of computing $p_{\vth}(\vx_j)$.
\end{proof}

In light of Lemma~\ref{lem:sample_assignments}, up to a final conditional draw, it is enough to solve Problem~\ref{problem:gmm} for the parameter posterior distribution $\Pi$ rather than the assignment posterior distribution $\pi$. The rest of the section applies the toolkit of Section~\ref{sec:framework} to design a posterior sampler for $\Pi$. 

\textbf{Lifting and localization.} We next modify \eqref{eq:parameter_posterior_def} based on the tools from Section~\ref{sec:framework}. 

Our first step is to apply a parameter estimation algorithm (adapted from \cite{HK13}) for use with our estimation as preconditioning framework. One hurdle is that this estimation only makes sense up to permutation, as any consistent relabeling of the components $[k]$ induces the same observation law on the $\vxn$. 
For $\vth = (\vw, \vmuk) \in \Theta$ and a permutation $c \in \calS_k$, we let
\[\Phi_c\Par{\vth} \defeq \Par{\Brace{\vw_{c^{-1}(i)}}_{i \in [k]}, \Brace{\vmu_{c^{-1}(i)}}_{i \in [k]}}.\]
In other words, the $c(i)^{\text{th}}$ component weight and mean in $\Phi_c(\vth)$ are the $i^{\text{th}}$ component weight and mean in $\vth$. 
We also define the \emph{orbit} of a particular set of parameters $\vth \in \Theta$ by
\[\Orb(\vth) \defeq \bigcup_{c \in \calS_k} \Phi_c(\vth),\]
i.e., $\Orb(\vth)$ is all parameter sets that are equivalent to $\vth$ up to consistent relabelings.
Finally, for a set $\calK \subseteq \Theta$, we similarly define $\Phi_c(\calK) \defeq \bigcup_{\vth \in \calK} \Phi_c(\vth)$, and $\Orb(\calK) \defeq \bigcup_{c \in \calS_k} \Phi_c(\calK)$.

We now state a parameter recovery guarantee, adapted from \cite{HK13}, for use with Section~\ref{ssec:precondition}.

\begin{restatable}[Theorem 3, \cite{HK13}]{proposition}{restateparameterest}\label{prop:parameter_est}
Let $\delta, r \in (0, \frac 1 6)^2$. If $d = \Omega(k + \log \frac 1 \delta)$ and
\[n = \Omega\Par{d^3 \cdot \frac{k^{11}(1 + \sigma^8)}{\tau^6 r^2}},\quad \tau \defeq \frac 1 {Ak}\Par{\frac \delta {8k}}^{\frac 1 a},\]
for appropriate constants, letting $\vths \defeq (\vws, \vmuks)$ under Model~\ref{model:gmm}, there is an algorithm $\LearnGMM$ (Algorithm~\ref{alg:learnGMM}) that takes inputs $\vxn$, and returns $\bvth \in \Theta$. Moreover, there is an event $\calE$ that occurs with probability $\ge 1 - \delta$ over the randomness of Model~\ref{model:gmm} and Algorithm~\ref{alg:learnGMM}. Under $\calE$,
\[\min_{\vth' \in \Orb(\bvth)} \norm{\vth' - \vths}_2 \le r, \]
and for all distinct $(c, c') \in \calS_k \times \calS_k$, we have $\Phi_c(\calB) \cap \Phi_{c'}(\calB) = \emptyset$ where
\begin{equation}\label{eq:bdef}\calB \defeq \Brace{\vth \in \Theta: \norm{\vth - \bvth}_2 \le 3r}.\end{equation}
The runtime of $\LearnGMM$ is $O(nd^2 + nk^3)$.
\end{restatable}

The proof of Proposition~\ref{prop:parameter_est} is deferred to Appendix~\ref{app:curvature}. In the rest of this discussion, fix $\bvth$ to be an estimator obtained from Proposition~\ref{prop:parameter_est}, and define $\calB$ as in \eqref{eq:bdef}. Proposition~\ref{prop:precondition} then localizes the mass of $\Pi$ to $\Orb(\calB)$, where each component of the orbit, $\Phi_c(\calB)$ indexed by $c \in \calS_k$, is disjoint. 

We formalize that the posterior mass is captured by $\calB$ in Lemma~\ref{lem:lifted_suffices}. Given this claim, it suffices to sample from the restricted density $\Pi_{\calB} \defeq \Pi(\cdot \mid \cdot \in \Orb(\calB))$,
\[\Pi_{\calB}(\vth) = \frac{\Pi(\vth)}{Z_{\calB}} \cdot \ind_{\vth \in \Orb(\calB)},\quad Z_{\calB} \defeq \int_{\vth \in \Orb(\calB)} \Pi(\vth) \dd \vth.\]
One difficulty in sampling from $\Pi_{\calB}$ is that $\Orb(\calB)$ is generally non-convex. We therefore instead consider Gibbs sampling on the expanded space $(\vth, c) \in \calB \times \calS_k$, i.e., we represent every $\vth' \in \Orb(\calB)$ explicitly as $\Phi_c(\vth)$ for some $\vth \in \calB$. This lifting is motivated by the permutation-based samplers of \cite{FruhwirthS01, Geweke07}. 
In these coordinates, the \emph{lifted posterior} is the joint law
\begin{equation}\label{eq:lifted}
\begin{aligned}
\tPi_{\calB}(\vth, c) &\defeq \frac{\Pi(\Phi_c(\vth))}{Z_{\calB}} \cdot \ind_{\vth \in \calB} \\
&\propto L_{\vth}\Par{\vx_{[n]}}\exp\Par{-\frac d 2 \sum_{i \in [k]} \norm{\vmu_i}_2^2}\prod_{i \in [k]}\vw_i^{\valpha_{c(i)} -1}\cdot \ind_{\vth \in \calB}.
\end{aligned}
\end{equation}
We combine our development thus far to reduce our remaining task to sampling from \eqref{eq:lifted}. 

\begin{lemma}\label{lem:lifted_suffices}
Let $(\bvth, \calB)$ be defined as in Proposition~\ref{prop:parameter_est}, invoked with $\delta \gets \frac{\delta^2}{6}$, and let $\calA$ be an algorithm that, whenever $\calE$ in Proposition~\ref{prop:parameter_est} holds, takes inputs $(\vxn, \bvth, \calB)$, and outputs $(\hvth, \hc) \in \calB \times \calS_k$ with
\[\TV\Par{\Law((\hvth, \hc)), \tPi_{\calB}} \le \frac{\delta} 2,\]
following \eqref{eq:lifted}. Then there is an algorithm that solves Problem~\ref{problem:gmm} by calling Proposition~\ref{prop:parameter_est} and $\calA$ once each, and using $O(ndk)$ additional time.
\end{lemma}
\begin{proof}
The algorithm applies Lemma~\ref{lem:sample_assignments} to $\Phi_{\hc}(\hvth)$, so the runtime claim is immediate. 

We now prove correctness. Let $U$ denote the randomness used by $\LearnGMM$, independently of the random $X \defeq (\vx_{[n]},\vths)$ from Model~\ref{model:gmm}, and write $\bvth(X, U)$ and $\calB(X, U)$ to denote the output $\bvth$ and set $\calB$ in \eqref{eq:bdef} as functions of $(X, U)$. The estimator and sampler use only the observations, $\vx_{[n]}$, and $\Pi_X$ denotes the posterior given these observations. Also, define the metric
\[\met(\vth, \bvth) \defeq \min_{\vth' \in \Orb(\bvth) } \norm{\vth - \vth'}_2.\]
Proposition~\ref{prop:parameter_est} then gives
\[\Pr_{\vths, X, U}\Brack{\met(\vths, \bvth(X, U)) > r} \le \frac{\delta^2}{6}.\]
Further, Proposition~\ref{prop:precondition} shows that a fresh draw $\vth' \sim \Pi_X$, where $\Pi_X$ is the posterior density \eqref{eq:parameter_posterior_def} induced by observations $\vx_{[n]}$, satisfies
\[\Pr_{X, U, \vth'}\Brack{\met(\vths, \vth') > 2r} \le \frac{\delta^2}{3}.\]
Hence, the triangle inequality and a union bound give
\[\Pr_{X, U, \vth'}\Brack{\met(\bvth(X, U), \vth') > 3r} \le \frac{\delta^2}{2}.\]
Now let $\calG$ denote the intersection of $\calE$ and the event $\{\met(\bvth(X, U), \vth') \le 3r\}$, so that $\Pr[\calG] \ge 1 - \frac{\delta^2}{2}$. This event is defined over the random variables $(X, U, \vth')$, so applying Lemma 2 of \cite{KSTZ25} with $\alpha \gets X$, $\beta \gets (X, U, \vth')$, and $(\delta_1, \delta_2) \gets (\frac \delta 2, \delta)$ yields
\begin{equation}\label{eq:good_large}\Pr\Brack{X \in \calF} \ge 1- \delta,\quad \calF \defeq \Brace{X: \Pr_{U, \vth'}[\calG \mid X] \ge 1 - \frac \delta 2}.\end{equation}
Fix some $X \in \calF$. If $(X, U) \in \calE$, the disjoint orbit guarantee of Proposition~\ref{prop:parameter_est} ensures that the map $(\vth, c) \to \Phi_c(\vth)$ pushes $\tPi_{\calB}$ forward to $\Pi_{\calB}$. Thus, by the data processing inequality,
\begin{align*}\TV\Par{\Law(\Phi_{\hc}(\hvth) \mid X, U), \Pi_X} &\le \TV\Par{\Law((\hvth, \hc) \mid X, U), \tPi_{\calB}} + \Par{1 - \Pi_{X}\Par{\Orb(\calB(X, U))}} \\
&\le \frac \delta 2 + \Pi_X\Par{\Theta \setminus \Orb(\calB(X, U))}.
\end{align*}
Now averaging over the randomness of $U$, and accounting for $(X, U) \not\in \calE$, we have
\begin{align*}
\TV\Par{\Law(\Phi_{\hc}(\hvth) \mid X), \Pi_X} &\le \frac \delta 2 + \Pr_U\Brack{(X, U) \not\in \calE \mid X} + \E_{U}\Brack{\ind_{\calE} \cdot\Pi_X\Par{\Theta \setminus \Orb(\calB(X, U))}} \\
&= \frac \delta 2 + \Par{1 - \Pr_{U, \vth'}\Brack{\calG \mid X}} \le \frac \delta 2 + \frac \delta 2 = \delta.
\end{align*}
The second line uses the definition of $\calG$, whose failure captures both the event $(X, U) \not\in \calE$, and the chance that $\vth' \sim \Pi_X$ does not lie in $\Orb(\calB(X, U))$. The correctness claim for Problem~\ref{problem:gmm} follows, where outside $\calF$ we give no guarantees, and for $X \in \calF$ we apply the above display with Lemma~\ref{lem:sample_assignments}.
\end{proof}
\textbf{Gibbs sampling from $\tPi_{\calB}$.} We conclude the subsection by describing our Gibbs sampler for sampling from the joint density $\tPi_{\calB}$ in \eqref{eq:lifted}, under the event $\calE$ from Proposition~\ref{prop:parameter_est}.

Our Gibbs sampler alternates drawing from the conditional marginal laws, denoted $\tPi_{\calB}(\vth \mid c)$ and $\tPi_{\calB}(c \mid \vth)$. We first describe these densities in closed form. For a fixed $c \in \calS_k$, we have
\begin{equation}\label{eq:gmm-conditional-theta}
\tPi_{\calB}\Par{\vth \mid c} \propto L_{\vth}(\vx_{[n]})
    \exp\Par{-\frac d 2 \sum_{i \in [k]} \norm{\vmu_i}_2^2} \prod_{i \in [k]} \vw_i^{\valpha_{c(i)} - 1} \cdot \ind_{\vth \in \calB},
\end{equation}
simply by applying \eqref{eq:parameter_posterior_def} to $\vth \gets \Phi_c(\vth)$
Similarly, for fixed parameters $\vth \in \calB$, we have
\begin{equation}
\begin{aligned}
\tPi_{\calB}(c \mid \vth) = \frac{\prod_{i \in [k]} \vw_i^{\valpha_{c(i)} - 1}}{Z_{\valpha}(\vw)},\quad 
    Z_{\valpha}(\vw) \defeq \sum_{c' \in \calS_k} \prod_{i \in [k]} \vw_i^{\valpha_{c'(i)} - 1}.
\end{aligned}
\label{eq:gmm-conditional-c}
\end{equation}

Our ideal Gibbs sampler, which alternates the updates \eqref{eq:gmm-conditional-theta}, \eqref{eq:gmm-conditional-c}, is stated in Algorithm~\ref{alg:gmm-localized}. Our final implementation replaces the exact draws in Lines~\ref{line:theta_draw} and~\ref{line:c_draw} with approximate conditional samplers. We specify their accuracy below and discuss their implementations in Section~\ref{subsec:gmm-analysis}.

\begin{algorithm}[H]
\DontPrintSemicolon
\caption{$\LGS(\vx_{[n]}, \bvth, r, T)$}
\label{alg:gmm-localized}
\KwIn{Dataset $\vx_{[n]} \in (\R^d)^n$, estimated parameters $\bvth \in \Theta$, radius $r>0$, step count $T \in \N$}
$\calB\gets \{\vth \in \Theta: \norm{\vth - \bvth}_2 \le 3r\}$\;
$c_0\sim\Unif(\calS_k)$\;
\For{$t=0,\ldots,T-1$}{
$\vth_{t + 1}\sim \tPi_{\calB}(\cdot\mid c_t)$ as in \eqref{eq:gmm-conditional-theta}\;\label{line:theta_draw}
$c_{t+1}\sim \tPi_{\calB}(\cdot \mid \vth_{t + 1})$ as in \eqref{eq:gmm-conditional-c}\;\label{line:c_draw}
}
\textbf{Return: }$(\vth_T, c_T)$
\end{algorithm}

Our analysis requires handling the tolerance of Algorithm~\ref{alg:gmm-localized} to inexact implementation of Lines~\ref{line:theta_draw} and~\ref{line:c_draw}. We measure inexactness in terms of TV distance, captured formally via Definition~\ref{def:gmm-conditional-oracles}.

\begin{definition}[Conditional sampling oracles]\label{def:gmm-conditional-oracles}
Let $\tPi$ be a joint distribution over $(\vth, c) \in \calB \times \calC$, and let $\xi \in (0, 1)$. We say that $(\{\calO_{\vth}\}_{\vth \in \calB}, \{\calO_{c}\}_{c \in \calC})$ are \emph{$\xi$-conditional sampling oracles} for $\tPi$, if 
\begin{align*}
\TV\Par{\Law(\calO_{\vth}), \tPi(\cdot \mid \vth)} \le \xi \text{ for all } \vth \in \calB, \\
\TV\Par{\Law(\calO_{c}),\tPi(\cdot\mid c)} \le \xi \text{ for all } c \in \calC.
\end{align*}
\end{definition}
\begin{lemma}\label{lem:gmm-oracle-error}
Let $\xi \in (0, \half)$, and fix inputs $(\vx_{[n]}, \bvth, r, T)$ to Algorithm~\ref{alg:gmm-localized}. Let $(\vth, c)$ be random variables corresponding to the output of Algorithm~\ref{alg:gmm-localized} with the stated inputs, and let $(\tvth, \tc)$ be random variables corresponding to the output if Lines~\ref{line:theta_draw} and~\ref{line:c_draw} in Algorithm~\ref{alg:learnGMM} are instead implemented with $\xi$-conditional sampling oracles for $\tPi_{\calB}$. Then $\TV(\Law((\vth, c)), \Law((\tvth, \tc))) \le 2T\xi$. 
\end{lemma}
\begin{proof}
This follows from the triangle inequality on total variation distance, and induction on $T$.
\end{proof}

Finally, we conclude our setup by mentioning a simplification to the joint density \eqref{eq:lifted} in the case of uniform Dirichlet parameters $\valpha = \alpha \1_k$ in Model~\ref{model:gmm}, observed e.g., in \cite{CeleuxHR00, FruhwirthS01, Geweke07}, leading to a more straightforward analysis of our posterior sampler.

\begin{remark}\label{rem:specialization}
When $\valpha = \alpha \1_k$ is uniform in Model~\ref{model:gmm}, the marginal \eqref{eq:gmm-conditional-theta} is independent of $c \in \calS_k$, so to sample from $\tPi_{\calB}$ in \eqref{eq:joint}, it suffices to simply sample from $\Pi$ restricted to $\calB$ directly, and then randomly permute its coordinates by a uniform draw $c \in \calS_k$. This lets us bypass the Gibbs sampler analysis and application of Proposition~\ref{prop:gibbs_mixture}, and directly combine our curvature bounds in Lemma~\ref{lem:gmm-regularity} after parameter localization with our well-conditioned sampler in Proposition~\ref{prop:ball_wc}.
\end{remark}

\subsection{Mixing of the lifted Gibbs sampler}\label{subsec:gmm-analysis}

We now analyze Algorithm~\ref{alg:gmm-localized} and obtain the lifted sample, $(\hvth_T,\hc_T)$, required by Lemma~\ref{lem:lifted_suffices}. 

\textbf{Convergence analysis.} Our strategy for arguing convergence of Algorithm~\ref{alg:gmm-localized} goes through
Proposition~\ref{prop:gibbs_mixture} with $(\vw, \omega) \equiv (\vth, c)$. Consistently with the notation in Proposition~\ref{prop:gibbs_mixture}, we let $\nu_{\calB}$ denote the marginal of $\tPi_{\calB}$ on $\vth \in \calB$, the ball centered at $\bvth$ in \eqref{eq:bdef}.

Proposition~\ref{prop:gibbs_mixture} requires a log-Sobolev inequality for the marginal $\nu_{\calB}$, which we will obtain from curvature of its negative log-density. To identify this density, we marginalize the permutation, $c$, out of the joint law in \eqref{eq:lifted}. This gives $\nu_{\calB}(\vth)\defeq\sum_{c\in\calS_k}\tPi_{\calB}(\vth,c)\propto \exp(-V(\vth))$ on $\calB$, where
\begin{equation}\label{eq:gmm-marginal-potential}
V(\vth) \defeq -\log L_{\vth}(\vxn)+\frac d2\sum_{i \in [k]}\normtwo{\vmu_i}^2-\log Z_{\valpha}(\vw).
\end{equation}
This follows directly from \eqref{eq:parameter_posterior_def} where we recall the definition of $Z_{\valpha}(\vw)$ in \eqref{eq:gmm-conditional-c}. We also define the conditional potential
\begin{equation}\label{eq:gmm-conditional-potential}
V_{c}(\vth) \defeq -\log L_{\vth}(\vxn) + \frac d 2 \sum_{i \in [k]}\norm{\vmu_i}_2^2 - \sum_{i \in [k]} (\valpha_{c(i)} - 1)\log \vw_i,
\end{equation}
so that following \eqref{eq:gmm-conditional-theta}, we have $\tPi_{\calB}(\vth \mid \vc) \propto \exp(-V_c(\vth))$.

The next lemma, proven in Appendix~\ref{app:curvature}, supplies the required curvature of $\nu_{\calB}$, by strengthening the event $\calE$ from Proposition~\ref{prop:parameter_est}. In particular, it also proves that the conditional potential $V_{c}$ in \eqref{eq:gmm-conditional-potential} is well-conditioned, later used to implement the oracle $\calO_{\vth}$ required by Lemma~\ref{lem:gmm-oracle-error}. All derivatives in Lemma~\ref{lem:gmm-regularity} use orthonormal affine coordinates on $\Theta = \Delta^k \times(\R^d)^k$ to deal with the $\1_k^\top \vw = 1$ condition in the simplex constraint, agreeing with the tangent-space norm in Appendix~\ref{app:curvature}.

\begin{restatable}{lemma}{restategmmregularity}\label{lem:gmm-regularity}
Let $\delta \in (0, \frac 1 6)$. There is a universal constant $C > 0$ such that, if 
\[\tau \defeq \frac 1 {Ak}\Par{\frac \delta {8k}}^{\frac 1 a},\quad K \defeq C\Par{\frac 1 {\tau^3} + \frac 1 {\sigma^6}},\quad 0 < r \le \frac{\tau^2}{CK(1 + \sigma^6)},\]
and 
\begin{align*}d \ge C\Par{k + \log \frac 1 \delta},\quad n \ge \frac{C(1 + \sigma^{12})}{\tau^4}\Par{\frac 1 {\tau^2} + \frac d {\sigma^2}}^2\log\Par{\frac{d} \delta} + Cd^{\frac 3 2},\end{align*}
then under the same event $\calE$ as in Proposition~\ref{prop:parameter_est} (which occurs with probability $\ge 1 - \delta$ over Model~\ref{model:gmm} and Algorithm~\ref{alg:learnGMM}), the following also hold for all $ (\vth, c) \in \calB \times \calS_k$:
\[\min_{i \in [k]} \vw_i \ge \frac \tau 2,\quad \lam \id_d \preceq \nabla^2 V(\vth),\quad \lam \id_d \preceq \nabla^2 V_c(\vth) \preceq L \id_d,\]
where $V$, $V_c$ are defined in \eqref{eq:gmm-marginal-potential}, \eqref{eq:gmm-conditional-potential}, and
\[\lam \defeq \frac{n\tau^2}{3200(1 + \sigma^2)^3},\quad L \defeq 8n\Par{\frac 1 {\tau^2} + \frac 1 {\sigma^2}}.\]
Moreover, each pair of distinct means $(i, j) \in [k] \times [k]$ satisfies $\norms{\vmus_i - \vmus_j}_2 \ge 1$.
\end{restatable}

With the geometry of the marginal $\nu_{\calB}$ established, we turn to the conditional law of $c \mid \vth$. We express this law as an exponential tilt, in order to apply Proposition~\ref{prop:gibbs_mixture}. Let
\begin{equation}\label{eq:gmm_expfam}\vt(c) \defeq \Brace{\valpha_{c(i)}}_{i \in [k]},\quad \vs(\vth) \defeq \Brace{\log \vw_i}_{i \in [k]},\quad \pi_{\vv} \defeq \calT_{\vv,\vt}\Unif(\calS_k).\end{equation}
Comparing the setup \eqref{eq:gmm_expfam} with the form of the conditional law $\tPi_{\calB}(c \mid \vth)$ in \eqref{eq:gmm-conditional-c} shows that
\[\pi_{\vs(\vth)}(c) = \tPi_{\calB}(c \mid \vth) \propto \exp\Par{\ip{\vs(\vth)}{\vt(c)}} = \prod_{i \in [k]} \vw_i^{\alpha_{c(i)}} \propto \prod_{i \in [k]} \vw_i^{\alpha_{c(i)} - 1}. \]
This places the joint density $\tPi_{\calB}$ exactly in the form required by Proposition~\ref{prop:gibbs_mixture}, i.e., $\tPi_{\calB}(\vth, c) = \nu_{\calB}(\vth) \pi_{\vs(\vth)}(c)$.
We next apply Proposition~\ref{prop:gibbs_mixture} to give a convergence bound for Algorithm~\ref{alg:gmm-localized}.

\begin{corollary}\label{cor:gmm-intermediate-oracle}
Let $\delta \in (0, \frac 1 6)$, and following the notation of Lemma~\ref{lem:gmm-regularity} (with $\delta \gets \frac{\delta^2} {24}$), let
\[T \defeq \left\lceil 2\log\Par{\frac{8D}{\delta^2}}\right\rceil,\quad D \defeq Ak\log\Par{\frac 2 \tau},\]
and assume that
\[n \ge \frac{12800(1 + \sigma^2)^3A^2 k}{\tau^4}.\]
Then under the event $\calE$ from Proposition~\ref{prop:parameter_est} (with $\delta \gets \frac{\delta^2} {24}$), Algorithm~\ref{alg:gmm-localized} run for $T$ iterations, using $\frac \delta {8T}$-conditional sampling oracles in Lines~\ref{line:theta_draw} and~\ref{line:c_draw}, outputs $(\vth, c)$ with $\TV(\Law((\vth, c)), \tPi_{\calB}) \le \frac \delta 2$.
\end{corollary}
\begin{proof}
By Lemma~\ref{lem:gmm-oracle-error} and Pinsker's inequality, it is enough to argue that the KL divergence between the output of the ideal Algorithm~\ref{alg:gmm-localized} to its target distribution is $\le \frac{\delta^2} 8$ after $T$ iterations.

We first bound the initial KL divergence, from $\Unif(\calS_k)$ to the marginal of $c$ under $\tPi$. Note that for $\valpha \in [a, A]^k$, $\vw \in [\frac \tau 2, 1]^k$, and any two $(c, c') \in \calS_k \times \calS_k$, we have
\begin{align*}
\log\Par{\frac{\prod_{i \in [k]} \vw_i^{\valpha_{c(i)} - 1}}{\prod_{i \in [k]} \vw_i^{\valpha_{c'(i)} - 1}}} \le \abs{\sum_{i \in [k]}\Par{\valpha_{c(i)} - \valpha_{c'(i)}} \log(\vw_i) } \le Ak\log\Par{\frac 2 \tau}.
\end{align*}
Integrating out the common $\vth$-dependent factors in \eqref{eq:lifted} shows that the $c$-marginal of $\tPi$ has its density ratio at any two points bounded by $\exp(D)$. Hence, the density at any particular $c \in \calS_k$ is $\ge \exp(-D) \cdot \frac 1 {k!}$, proving that the initial KL divergence from $c_0 \sim \Unif(\calS_k)$ is $\le D$.

To conclude, we show that the KL contraction in each iteration is at least $\half$. We apply Proposition~\ref{prop:gibbs_mixture}, which needs bounds on three parameters: $\beta, \gamma, \lambda$. To bound $\beta$ as defined in \eqref{eq:ent_assumptions}, recall from Lemma~\ref{lem:mgf_cov} that we may equivalently bound $\Cov_{c \sim \pi_{\vv}}[\vt(c)]$ for all tilts $\vv \in \R^k$. This follows from
\[\vu^\top \Cov_{c \sim \pi_{\vv}}[\vt(c)] \vu = \Var_{c \sim \pi_{\vv}}\Brack{\Par{\ip{\vu}{\Brace{\valpha_{c(i)}}_{i \in [k]}}}^2} \le A^2k\norm{\vu}_2^2,\] 
where the last bound used the Cauchy-Schwarz inequality and that $\norm{\valpha}_2^2 \le A^2k$ is invariant to permutation of its coordinates. Next, to bound $\gamma$ as defined in \eqref{eq:gammadef}, 
\[\normop{\mj \vs(\vw)} = \normop{\diag\Par{\Brace{\frac 1 {\vw_i}}_{i \in [k]}}} \le \frac 2 \tau.\]
Finally, we take $\lambda$ as defined in Lemma~\ref{lem:gmm-regularity}. This is valid for the curvature required in \eqref{eq:ent_assumptions} by the Bakry-\'Emery criterion \cite{BakryE85} (see \cite{Qian97} for the bounded case). Now,
\[\lam = \frac{n\tau^2}{3200(1 + \sigma^2)^3} \ge \frac{4A^2 k}{\tau^2} = \beta\gamma^2. \]
Proposition~\ref{prop:gibbs_mixture} now yields a KL contraction of $\ge \half$ in each iteration, so that after $T$ iterations, the ideal variant of Algorithm~\ref{alg:gmm-localized} obtains KL divergence $\frac{\delta^2}{8}$ to the target as desired.
\end{proof}
\textbf{Conditional sampling oracles.} Corollary~\ref{cor:gmm-intermediate-oracle} reduces posterior sampling to implementing the two conditional oracles, $\calO_{\vth}$ and $\calO_c$, in Definition~\ref{def:gmm-conditional-oracles}, which we now describe.

We first observe that the permutation conditional distribution, $\tPi_{\calB}(c\mid\vth)$, is a weighted perfect matching law, and thus can be sampled using a recent algorithm from \cite{ChenGVY26}.

\begin{lemma}\label{lem:gmm-permutation-oracle}
Let $\xi \in (0, \half)$. On the event $\calE$ of Lemma~\ref{lem:gmm-regularity}, there is an algorithm that implements a $\xi$-conditional sampling oracle $\calO_{\vth}$ (Definition~\ref{def:gmm-conditional-oracles} with $\tPi \gets \tPi_{\calB}$) for any $\vth \in \calB$ in time
\[O\Par{k^4\log^7\Par{\frac k \xi}}.\]
\end{lemma}
\begin{proof}
Define $\mw \in \R^{k \times k}_{> 0}$ entrywise by
\[\mw_{ij} = \vw_i^{\valpha_j}.\]
From the form of $\tPi_{\calB}(c \mid \vth)$ in \eqref{eq:gmm-conditional-c}, this distribution is exactly the law of weighted perfect matchings induced by $\mw$. The claimed runtime now follows from results in \cite{ChenGVY26}. 

More concretely, Lemma 49, \cite{ChenGVY26}, samples from a weighted perfect matching distribution up to TV error $\frac \xi 2$ in time $O(k^2 \log^4(\frac k \xi))$ if it is given $2$-approximations to each of $k$ ``hole weights,'' each of which is a ratio of two permanents of matrices induced by $\mw$ (see Eq.\ (5), \cite{ChenGVY26}). These permanents can be approximated to the required accuracy using Corollary 2, \cite{ChenGVY26}, $O(k)$ times at constant accuracy and failure probability $\frac \xi {4k}$. This latter cost dominates our claimed runtime.
\end{proof}

The parameter conditional distribution, $\tPi_{\calB}(\vth \mid c)$, has a potential $V_c$ defined in \eqref{eq:gmm-conditional-potential}. Furthermore, Lemma~\ref{lem:gmm-regularity} shows that over the support $\calB$, the potential $V_c$ enjoys uniform lower and upper bounds on its Hessian. In a black-box setting, sampling from a well-conditioned density over a compact, convex set is at least as hard as sampling uniformly over a convex body. However, in our particular case, $\calB$ is a Euclidean ball. We give a specialized implementation of a well-conditioned sampler over a Euclidean ball, to implement our oracles $\calO_c$ required by Corollary~\ref{cor:gmm-intermediate-oracle}.

\begin{restatable}{proposition}{restateballwc}\label{prop:ball_wc}
Let $\xi \in (0, \half)$, $\bvx \in \R^d$, and $r > 0$, and let $\calX \defeq \{\vx \in \R^d: \norm{\vx - \bvx}_2 \le r\}$. Let $V: \calX \to \R$ be twice-differentiable and satisfy, for $0 < \mu \le L = \kappa\mu$,
\[\mu \id_d \preceq \nabla^2 V(\vx) \preceq L \id_d \text{ for all } \vx \in \calX.\]
Let $\pi \in \calP(\calX)$ satisfy $\pi \propto \exp(-V)$. There is an algorithm that uses
\[O\Par{\kappa d \log \Par{\frac{\kappa d}{\xi} } \log\Par{\kappa(1 + Lr^2)}}\]
queries to $\nabla V$, and $O(\kappa d^2 \log (\frac{\kappa d}{\xi})\log(\kappa(1 + Lr^2)))$ time, and outputs $\hvx \in \calX$ with $\TV(\Law(\hvx), \pi) \le \xi$.
\end{restatable}

We defer a proof of Proposition~\ref{prop:ball_wc} to Appendix~\ref{app:ball-rgo}.

\subsection{Handling small noise}\label{subsec:gmm-noise}

We conclude by giving a simple subroutine for handling high signal-to-noise regimes of Model~\ref{model:gmm}. Our analysis directly applies Proposition~\ref{prop:precondition} by showing that for sufficiently small $\sigma$, we can learn the true clusters under Model~\ref{model:gmm} by using parameter estimation (Proposition~\ref{prop:parameter_est}). Our strategy is to simply use Proposition~\ref{prop:parameter_est} twice and label each holdout set using learned parameters.

\begin{proposition}
\label{prop:small-noise-sampling}
Let $\delta \in (0, \frac 1 6)$, and suppose that for a universal constant $C > 0$,
\[d \ge C\Par{k + \log\frac 1 \delta},\quad \sigma^2 \le \frac 1 {C\log\Par{\frac n \delta}},\]
and
\[n \ge C\Par{d^3 \cdot \frac{k^{11}(1 + \sigma^8)}{\tau^6 r^2}},\]
where $\tau$ is defined as in Proposition~\ref{prop:parameter_est} with $\delta \gets \frac{\delta^2}{24}$.
There is an algorithm that solves Problem~\ref{problem:gmm} using two calls to $\LearnGMM$ in Proposition~\ref{prop:parameter_est}, and $O(ndk + k^4 \log^7(\frac k \delta))$ additional time.
\end{proposition}
\begin{proof}
We first describe the algorithm. We run $\LearnGMM$ as in Proposition~\ref{prop:parameter_est}, with $r \gets \frac 1 {16}$ and $\delta \gets \frac{\delta^2}{24}$, on both halves of the input dataset $\vxn$, obtaining estimates $\hvth^{(1)} \in \Theta$ and $\hvth^{(2)} \in \Theta$. We align the means between the two learned parameter sets using a minimum-cost perfect matching (with pairwise costs set to Euclidean distances). We then assign each observation $\vx_i$ to a cluster index based on the nearest mean estimated from the opposite half. Combined with our learned alignment, this gives an overall labeling $\iotan \in [k]^n$ on $\vxn$. 

Let $S_1, \ldots, S_k$ be the partition of $[n]$ induced by the clusters in $\iotan$, and let $n_i \defeq |S_i|$ for all $i \in [k]$.
We finally output $\iotan$ with component labels permuted using a random permutation $c \in \calS_k$. Here, $c$ is the output of the weighted perfect matching sampler of \cite{ChenGVY26}, as described in Lemma~\ref{lem:gmm-permutation-oracle}, with TV error $\xi \gets \frac \delta 2$, using the weight matrix $\mw_{ij} \in \R^{k \times k}$, with
\begin{equation}\label{eq:weights_permutation}\mw_{ij} \defeq \frac{\Gamma(\valpha_j + n_i)}{\Gamma(\valpha_j)}\end{equation}
where $\Gamma$ is the gamma function.
The runtime of this algorithm is bounded as claimed, because the assignments take $nk$ distance comparisons, and the minimum-cost perfect matching takes $O(k^3)$ time, dominated by the call to Lemma~\ref{lem:gmm-permutation-oracle}, which takes $O(k^4 \log^7(\frac k \delta))$ time.

We now prove correctness. Our argument centers on being able to recover the true partition exactly up to permutation. By Proposition~\ref{prop:parameter_est} and a union bound, with probability $\ge 1 - \frac{\delta^2} {12}$, both learned estimates $\hvth^{(1)}$ and $\hvth^{(2)}$ are within $\frac 1 {16}$ in Euclidean norm to $\vths$. Moreover, using the additional guarantees of $\calE$ in Lemma~\ref{lem:gmm-regularity}, every pair of distinct true means satisfies $\norms{\vmus_i - \vmus_j}_2 \ge 1$. Thus, every pair of misaligned means in $\hvth^{(1)}$ and $\hvth^{(2)}$ is separated by at least $\frac 7 8$, and every aligned pair is separated by at most $\frac 1 8$. A simple exchange argument now shows that the minimum-cost perfect matching returns the correct alignment between the two halves.

We next claim that the following event happens for every observation $\vx$, with probability $\ge 1 - \frac{\delta^2}{12}$. Let $\hvmu_i$ be the learned mean from the other half of the dataset, that corresponds to $\vx$'s true cluster, and let $\hvmu_j$ be any other learned mean from the other half. Then
\begin{equation}\label{eq:mean_closer}\norm{\vx - \hvmu_i}_2 < \norm{\vx - \hvmu_j}_2 \text{ for all } j \in [k],\; j \neq i.\end{equation}
By a union bound over $nk$ such events, over the $\vxn$ and differing means in the other half, it is enough to show that \eqref{eq:mean_closer} happens for each $(\vx, \hvmu_i, \hvmu_j)$ with probability $\ge 1 - \frac{\delta^2}{12nk}$. 

Let $\vmus_i$ be the true mean generating $\vx$, and write $\vx = \vmus_i + \vxi$ where $\vxi \sim \calN(\0_d, \sigma^2 \id_d)$ is independent of $(\hvmu_i, \hvmu_j)$ given $\vths$. Let $\Delta \defeq \norms{\vmus_i - \vmus_j}_2 \ge 1$, under the event in Lemma~\ref{lem:gmm-regularity}. Then,
\[\norm{\vx - \hvmu_j}_2^2 - \norm{\vx - \hvmu_i}_2^2 = \norm{\vmus_i - \hvmu_j}_2^2 - \norm{\vmus_i - \hvmu_i}_2^2 + 2\ip{\vxi}{\hvmu_i - \hvmu_j}\]
is Gaussian with mean $\ge (\Delta - \frac 1 {16})^2 - (\frac 1 {16})^2 \ge \frac{7\Delta}{8}$ and standard deviation at most $2\sigma(\Delta + \frac 1 8) \le \frac{9\sigma \Delta}{4}$. Hence by taking $\sigma$ small enough, the probability \eqref{eq:mean_closer} does not occur is $\le \frac{\delta^2}{12nk}$.

Finally, let $\calG$ be the intersection of the events $\calE$ on both halves, and \eqref{eq:mean_closer} for every observed sample $\vx$, which holds with probability $\ge 1 - \frac{\delta^2}{6}$ in total. Under $\calG$, the learned clustering $\iotan$ aligns with the true $\iotan^\star$ up to a permutation. Write $[\iotan]$ for the \emph{unordered partition} corresponding to a labeling $\iotan$, and define the permutation-invariant Hamming metric on unordered partitions,
\[\met\Par{[\iotan], [\iotan']} \defeq \min_{c \in \calS_k} \sum_{i \in [n]} \ind_{c(\iota_i) \neq \iota'_i}. \]
Thus, under $\calG$ we have $[\iotan] = [\iotan^\star]$, and the condition $\met([\iotan], [\iotan']) < 1$ just means $[\iotan] = [\iotan']$.

This now satisfies the assumptions of Proposition~\ref{prop:precondition} with $\delta \gets \frac{\delta^2}{6}$ and $\eps \gets \frac 1 4$. 
Repeating the proof of Lemma~\ref{lem:lifted_suffices} shows that sampling from the conditional distribution $\pi(\cdot \mid \vxn, [\cdot] = [\iotan])$, up to TV error $\frac \delta 2$, is enough to solve Problem~\ref{problem:gmm}. Note that 
the observations $\vxn$ only depend on the labels $\iotas_n$ through the equivalence class $[\iotas_n]$. Thus, sampling from $\pi(\cdot \mid \vxn, [\cdot] = [\iotan])$ amounts to sampling an appropriate $c \in \calS_k$ and outputting the pushforward of $\iotan$ under $c$.

Based on the way labels are generated in Model~\ref{model:gmm}, each permutation $c \in \calS_k$ has posterior mass
\[\E_{\vw \sim \Dir(\valpha)}\Brack{\prod_{i \in [k]} \vw^{n_i}_{c(i)}} = \frac{\Gamma\Par{\norm{\valpha}_1}}{\Gamma\Par{n + \norm{\valpha}_1}} \prod_{i \in [k]} \frac{\Gamma(n_i + \valpha_{c(i)})}{\Gamma(\valpha_{c(i)})} = \frac{\Gamma(\norm{\valpha}_1)}{\Gamma(n + \norm{\valpha}_1)}\prod_{i \in [k]} \mw_{i, c(i)},\]
where the first equality is a standard identity, and the last used our definition \eqref{eq:weights_permutation}. Correctness now follows from the guarantees of our weighted perfect matching sampler in Lemma~\ref{lem:gmm-permutation-oracle}.
\end{proof}

Combining Proposition~\ref{prop:small-noise-sampling} with our earlier development now yields our solution to Problem~\ref{problem:gmm}.

\begin{theorem}\label{thm:main_gmm_formal}
In the setting of Model~\ref{model:gmm}, there is an algorithm that solves Problem~\ref{problem:gmm} given
\[n = \Omega\Par{\frac{d^3 k^{11}(1 + \sigma^{20})}{\tau^{10}} \cdot \Par{\frac 1 {\tau^6} + \log^6d}},\quad \tau \defeq \frac 1 {Ak}\Par{\frac {\delta^2} {192k}}^{\frac 1 a},\]
samples, assuming $d = \Omega(k + \log \frac 1 \delta)$, for appropriate constants.
The algorithm runs in time
\[O\Par{\frac{nd^2k^2(1 + \sigma^6)}{\tau^4}\log^4\Par{\frac n \delta}}.\]
\end{theorem}
\begin{proof}
First, to justify the form of $\tau$, recall that Proposition~\ref{prop:small-noise-sampling} calls Proposition~\ref{prop:parameter_est} with $\delta \gets \frac{\delta^2}{24}$. As this is the smallest failure probability setting used in our proof, we adjusted $\tau$ accordingly.

We split into two cases. For small $\sigma$ satisfying the condition in Proposition~\ref{prop:small-noise-sampling}, we apply Proposition~\ref{prop:small-noise-sampling} and the runtime follows from combining with Proposition~\ref{prop:parameter_est}. 

Otherwise, we apply Corollary~\ref{cor:gmm-intermediate-oracle} with the conditional sampling oracles in Lemma~\ref{lem:gmm-permutation-oracle} and Proposition~\ref{prop:ball_wc}, to sample the parameters $(\vth, c)$ within $\frac \delta 2$ in TV error of $\tPi_{\calB}$ as learned by Proposition~\ref{prop:parameter_est}. This can then be plugged into Lemma~\ref{lem:lifted_suffices} as $\calA$ to solve Problem~\ref{problem:gmm}. Note that $n$ is taken large enough so that the conditions in Proposition~\ref{prop:parameter_est} and Lemma~\ref{lem:gmm-regularity} hold with failure probability $\frac{\delta^2} 6$, as needed by our application of Lemma~\ref{lem:lifted_suffices}. In particular, in the regime $\sigma^{-2} = O(\log \frac n \delta)$, the dominant sample complexity terms in Proposition~\ref{prop:parameter_est} and Lemma~\ref{lem:gmm-regularity} are respectively
\begin{align*}
n = \Omega\Par{\frac{d^3 k^{11}(1 + \sigma^{20})K^2}{\tau^{10}}}, \quad
n = \Omega\Par{\frac{1 + \sigma^{12}}{\tau^4}\Par{\frac 1 {\tau^2} + \frac d {\sigma^2}}\log\Par{\frac d \delta} + d^{\frac 3 2}},
\end{align*}
using our choices of $r = \Theta(\frac{\tau^2}{K( 1 + \sigma^6)})$ and $K = \Theta(\tau^{-3} + \sigma^{-6})$ required by Lemma~\ref{lem:gmm-regularity}. The first expression dominates, 
and we simplified the terms using $\sigma^{-2} = O(\log \frac n \delta)$, and the fact that $\log \frac n \delta = O(\log d + \frac 1 \tau)$ for a minimal choice of $n$, because $d = \Omega(k)$ and $\frac 1 \tau \ge \log \frac 1 \delta$ for any $0 < a < A$.

For the runtime, the number of iterations used by Corollary~\ref{cor:gmm-intermediate-oracle} is $T = O(\log \frac 1 {\tau\delta})$, where we 
simplified using $\frac 1 \tau \ge Ak$. Also, each call to Proposition~\ref{prop:ball_wc} applies to a $\kappa$-well-conditioned potential, where
\[\kappa = O\Par{\frac{\frac 1 {\tau^2} + \frac 1 {\sigma^2}}{\tau^2(1 + \sigma^2)^{-3}}} = O\Par{\frac{1 + \sigma^6}{\tau^4}\log \Par{\frac n \delta}},\]
using Lemma~\ref{lem:gmm-regularity} and our lower bound on $\sigma$. Also, the dimensionality of these calls is $p = O(dk)$. We can check that because $n$ contains enough logarithmic factors, the cost of Lemma~\ref{lem:gmm-permutation-oracle} does not dominate the cost of Proposition~\ref{prop:ball_wc}.
Consequently, the total cost of Corollary~\ref{cor:gmm-intermediate-oracle} is
\[O\Par{\frac{nd^2k^2(1 + \sigma^6)}{\tau^4}\log^4\Par{\frac n \delta}}.\]
The claim follows because the remaining costs of Proposition~\ref{prop:parameter_est} and Lemma~\ref{lem:lifted_suffices} do not dominate.
\end{proof}
\section{Mixtures of Linear Regressions}\label{sec:mlr}

In this section, we show how to adapt the strategy from Section~\ref{sec:gmm} to design an algorithm for posterior sampling from mixtures of linear regressions (Model~\ref{model:molr}).

\subsection{Setup}\label{ssec:mlr_setup}

\textbf{Problem statement.} We first define the model we study, analogously to Model~\ref{model:gmm}.

\begin{model}[Dirichlet-Gaussian mixture of linear regressions]
\label{model:molr}
Let $(k,d,n)\in\N^3$, $\sigma>0$, and $\valpha\in[a,A]^k$.
Draw
\[
    \vws\sim\Dir(\valpha),
    \quad
    \vbetas_i\overset{\iid}{\sim}
    \Normal\Par{\0_d,\frac1d\Id_d}
    \text{ for all }i\in[k],
\]
all independently. Conditional on $(\vws,\vbetas_{[k]})$,
generate independent triples $(\iotas_j,\vx_j,y_j)$ for $j\in[n]$ by
\[
    \vx_j\sim\Normal(\0_d,\Id_d),
    \qquad \iotas_j\sim\Cat(\vws),
    \qquad
    y_j\mid\vx_j,\iotas_j
    \sim\Normal(\ips{\vbetas_{\iotas_j}}{\vx_j},\sigma^2).
\]
We observe $\vD\defeq (\vxn, \yn)$, but not $\vws$,
$\vbetas_{[k]}$, or $\iotas_{[n]}$. We assume knowledge of
$k,d,n,\sigma,\valpha$.
\end{model}

To provide some context, mixtures of linear regressions (MLRs) have a rich history, originating in switching regression models in econometrics \cite{Qua72, QuandtR78, DeVeaux89}. Bayesian formulations of MLR originated in \cite{VieleT02, HurnJR03} (building on earlier related works \cite{QuandtR78, PengJT96}), who studied models close in spirit to Model~\ref{model:molr}. In particular, both \cite{VieleT02, HurnJR03} state generalizations of our Model~\ref{model:molr}, with potentially heterogeneous $\vbetas_{[n]}$, and random (unequal) component variances.

As in Section~\ref{sec:gmm}, our aim is to draw labels $\iotan \in [k]^n$ for the observations $\md = (\vxn, \yn)$, from the true posterior law under Model~\ref{model:molr}, where we overload notation for this section and denote
\begin{equation}\label{eq:mlr_post}\pi(\iotan^\star) \defeq \Law(\iotan^\star \mid \md).\end{equation}
\begin{problem}\label{problem:molr}
Given $\md$ from Model~\ref{model:molr} and $\delta \in (0, \half)$, output $\iotan \in [k]^n$ such that, following \eqref{eq:mlr_post},
\[\Pr\Brack{\TV\Par{\Law\Par{\iotan}, \pi} \le \delta} \ge 1 - \delta.\]
Here the outer probability is over the randomness of Model~\ref{model:molr}.
\end{problem}

We next repeat some steps from Section~\ref{subsec:gmm-model} as they pertain to Model~\ref{model:molr}. Let $\vths \defeq (\vws, \vbetask) \in \Theta$ be the true parameters, where the domain $\Theta$ is as in Section~\ref{sec:gmm}, and denote blocks of $\vth \in \Theta$ by $\vth = (\vw, \vbeta_{[k]})$. Also, let $\phi_\sigma$ be the density of $\calN(0, \sigma^2)$. Then the observation likelihood is
\begin{equation}\label{eq:mlr_likelihood}
p_{\vth}\Par{y \mid \vx} = \sum_{i \in [k]} \vw_i \phi_\sig\Par{y - \vbeta_i^\top \vx},\quad 
L_{\vth}\Par{\md} = \prod_{j \in [n]} p_{\vth}\Par{y_j \mid \vx_j}.
\end{equation}
By Bayes' rule, the parameter posterior $\Pi(\vths) \defeq \Law(\vths \mid \md)$ satisfies
\begin{equation}\label{eq:mlr_param_posterior}\Pi(\vth) \propto L_{\vth}\Par{\md} \exp\Par{-\frac d 2 \sum_{i \in [k]}\norm{\vbeta_i}_2^2} \prod_{i \in [k]} \vw_i^{\valpha_i - 1}.\end{equation}
Our strategy is once again to approximately sample $\vth \sim \Pi$, and then sample once from the conditional label distribution $\iotas \mid \vths = \vth$. We work out the closed form of the latter conditional distribution, which again simplifies using conditional independence:
\begin{equation}\label{eq:mlr_conditional_label}
\Pr\Brack{\iota^\star_j = i \mid \vths = \vth, \md} = \frac{\vw_i \phi_\sigma(y_j - \vbeta_i^\top \vx_j)}{p_{\vth}(y_j \mid \vx_j)}.
\end{equation}
It is clear that this last step takes $O(ndk)$ time, giving an analog to Lemma~\ref{lem:sample_assignments} that we omit for brevity. The rest of the section considers sampling from \eqref{eq:mlr_param_posterior}.

\textbf{Lifting and localization.} The next stage of our algorithm again uses parameter estimation as a preconditioner to localize the mass of $\Pi$ (via Proposition~\ref{prop:precondition}) to $\Orb(\calB)$, a union of disjoint $\Phi_c(\calB)$ indexed by permutations $c \in \calS_k$. We state our parameter recovery guarantee. 

\begin{restatable}{proposition}{restatemolrparameterest}
\label{prop:molr-parameter-est}
Let $\delta,r\in(0,\frac16)^2$. If $d=\Omega(k+\log\frac1\delta)$ and
\begin{equation}
\label{eq:molr-model-estimation-samples}
n=\Omega\Par{ \frac{dk(1+\sigma^{10})}{\tau^6} \max\Brace{\frac1{r^2},k}
\log\Par{k}\log^3\Par{\frac{d(1 + \sigma)}{\tau r}}\log\Par{\frac 1 \delta}}, \quad \tau\defeq\frac1{Ak}\Par{\frac{\delta}{8k}}^{\frac 1 a},
\end{equation}
for appropriate constants, letting $\vths\defeq(\vws,\vbetas_{[k]})$ under Model~\ref{model:molr}, there is an algorithm $\LearnMLR$ that takes input $\vD$ and returns $\bar{\vth}\in\Theta$. Moreover, there is an event $\calE$ that occurs with probability $\ge1-\delta$ over the randomness of Model~\ref{model:molr} and $\LearnMLR$. Under $\calE$,
\[
\min_{\vth'\in\Orb(\bar{\vth})}\normtwo{\vth'-\vths}\le r,
\]
and for all distinct $(c,c')\in\calS_k\times\calS_k$,
we have $\Phi_c(\calB)\cap\Phi_{c'}(\calB)=\emptyset$, where
\begin{equation}
\label{eq:molr-bdef}
\calB\defeq\Brace{\vth\in\Theta:
\normtwo{\vth-\bar{\vth}}\le3r}.
\end{equation}
The runtime of $\LearnMLR$ is $O\Par{n(d^2+k^3)}$.
\end{restatable}

Following the notation \eqref{eq:molr-bdef}, we define a lifted posterior density over $(\vth, c) \in \calB \times \calS_k$:
\begin{equation}\label{eq:molr-lifted-posterior}
\begin{aligned}
\tPi_{\calB}(\vth, c) &\defeq \frac{\Pi(\Phi_c(\vth))}{\int_{\vth' \in \Orb(\calB)} \Pi(\vth') \dd \vth'} \cdot \ind_{\vth \in \calB} \\
&\propto L_{\vth}\Par{\md} \exp\Par{-\frac d 2\sum_{i \in [k]} \norm{\vbeta_i}_2^2}\prod_{i \in [k]} \vw_i^{\valpha_{c(i)} - 1} \cdot \id_{\vth \in \calB}.
\end{aligned}
\end{equation}

\textbf{Gibbs sampling from $\tPi_{\calB}$.} We use Gibbs sampling (Algorithm~\ref{alg:mlr-localized}) to sample from \eqref{eq:molr-lifted-posterior}. The conditional marginal law $\tPi_{\calB}(\vth \mid c)$ admits the closed form
\begin{equation}\label{eq:mlr-conditional-theta}
\tPi_{\calB}(\vth \mid c) \propto L_{\vth}\Par{\md} \exp\Par{-\frac d 2 \sum_{i \in [k]} \norm{\vbeta_i}_2^2}\prod_{i \in [k]} \vw_i^{\valpha_{c(i)} - 1} \cdot \ind_{\vth \in \calB},
\end{equation}
and $\tPi_{\calB}(c\mid\vth)$ is the exact same distribution defined in \eqref{eq:gmm-conditional-c}.

\begin{algorithm}[H]
\DontPrintSemicolon
\caption{$\LMS(\md, \bvth, r, T)$}
\label{alg:mlr-localized}
\KwIn{Dataset $\md = (\vxn, \yn) \in (\R^d)^n \times \R^n$, estimated parameters $\bvth \in \Theta$, radius $r>0$, step count $T \in \N$}
$\calB\gets \{\vth \in \Theta: \norm{\vth - \bvth}_2 \le 3r\}$\;
$c_0\sim\Unif(\calS_k)$\;
\For{$t=0,\ldots,T-1$}{
$\vth_{t + 1}\sim \tPi_{\calB}(\cdot\mid c_t)$ as in \eqref{eq:mlr-conditional-theta}\;\label{line:theta_draw_mlr}
$c_{t+1}\sim \tPi_{\calB}(\cdot \mid \vth_{t + 1})$ as in \eqref{eq:gmm-conditional-c}\;\label{line:c_draw_mlr}
}
\textbf{Return: }$(\vth_T, c_T)$
\end{algorithm}

We give a simple guarantee on solving Problem~\ref{problem:molr} using Algorithm~\ref{alg:mlr-localized}, by combining analogs of Lemmas~\ref{lem:sample_assignments},~\ref{lem:lifted_suffices}, and~\ref{lem:gmm-oracle-error}, and elements of Corollary~\ref{cor:gmm-intermediate-oracle}. As our setup is identical to Section~\ref{sec:gmm} up to renamed variables and the sample complexity of Proposition~\ref{prop:molr-parameter-est}, we omit the proof.

\begin{corollary}\label{cor:solve_mlr_gibbs}
Let $(\bvth, \calB)$ be defined as in Proposition~\ref{prop:molr-parameter-est}, invoked with $\delta \gets \frac{\delta^2}{6}$, and suppose that there is a $T \in \N$ such that, whenever $\calE$ in Proposition~\ref{prop:molr-parameter-est} holds, Algorithm~\ref{alg:mlr-localized} run for $T$ iterations, using $\frac \delta {4T}$-conditional sampling oracles in Lines~\ref{line:theta_draw_mlr} and~\ref{line:c_draw_mlr}, outputs $(\hvth, \hc) \in \calB \times \calS_k$ with
\[\TV\Par{\Law((\hvth, \hc)), \tPi_{\calB}} \le \frac \delta 2,\]
following \eqref{eq:molr-lifted-posterior}.
Then there is an algorithm that solves Problem~\ref{problem:molr} by calling Proposition~\ref{prop:molr-parameter-est} once and the conditional sampling oracles for $\tPi_{\calB}$ $T$ times each, and using $O(ndk)$ additional time.
\end{corollary}

\subsection{Mixing of the lifted Gibbs sampler}\label{ssec:mlr_mixing}

We now analyze the convergence of Algorithm~\ref{alg:mlr-localized} and obtain the sample required by Corollary~\ref{cor:solve_mlr_gibbs}. To begin, we define the marginal potential (recalling $Z_\alpha(\vw)$ from \eqref{eq:gmm-conditional-c})
\begin{equation}\label{eq:mlr-marginal-potential}V(\vth) \defeq -\log L_{\vth}\Par{\md} + \frac d 2 \sum_{i \in [k]} \norm{\vbeta_i}_2^2 - \log Z_{\valpha}(\vw),\end{equation}
and conditional potential
\begin{equation}\label{eq:mlr-conditional-potential}V_c(\vth) = -\log L_{\vth}(\md) + \frac d 2\sum_{i \in [k]} \norm{\vbeta_i}_2^2 - \sum_{i \in [k]} (\valpha_{c(i)} - 1)\log\vw_i, \end{equation}
corresponding to $\vth \in \calB$. As in Section~\ref{subsec:gmm-analysis}, we have $\tPi_{\calB}(\vth \mid \vc) \propto \exp(-V_c(\vth))$. We defer the proof of the following additional regularity properties granted by Proposition~\ref{prop:molr-parameter-est} to Appendix~\ref{app:curvature_molr}.

\begin{restatable}{lemma}{restatemolrregularity}
\label{lem:molr-regularity}
Let $\delta\in(0,\frac16)$. There is a universal constant
$C>0$ such that, if
\[
\tau\defeq\frac1{Ak}\Par{\frac{\delta}{8k}}^{\frac 1 a},
\quad
K\defeq C\Par{\frac1{\tau^3}+\frac1{\sigma^6}},
\quad
0<r\le\frac{\tau^2}{CK(1+\sigma^6)},
\]
and
\begin{align*}
d\ge C\Par{k+\log\frac1\delta}, \quad n\ge
C\Par{\frac{(1+\sigma^{12})}{\tau^4}
\Par{\frac1{\tau^2}+\frac{d}{\sigma^2}+\frac d{\sigma^4}}^2
\log^5\Par{\frac{Cd(1+\sigma^2)}{\delta\tau\sigma}}  + d^3},
\end{align*}
then under the same event $\calE$ as in Proposition~\ref{prop:molr-parameter-est} (which occurs with probability $\ge1-\delta$ over Model~\ref{model:molr} and $\LearnMLR$ from Proposition~\ref{prop:molr-parameter-est}), the following also hold for all $(\vth,c)\in\calB\times\calS_k$:
\[
\min_{i\in[k]}\vw_i\ge\frac\tau2,\qquad\lam\Id\preceq\nabla^2V(\vth),\qquad\lam\Id\preceq\nabla^2V_c(\vth)\preceq L\Id,
\]
where $V$, $V_c$ are defined in \eqref{eq:mlr-marginal-potential}, \eqref{eq:mlr-conditional-potential}, and
\[\lam\defeq\frac{n\tau^2}{C(1+\sigma^2)^3},\qquad L\defeq Cn\Par{\frac1{\tau^2}+\frac1{\sigma^2}}.\]
Moreover, $\norms{\vbetas_i-\vbetas_j}_2\ge1$ for all distinct $i,j\in[k]$.
\end{restatable}

Next, we write the joint density $\tPi_{\calB}$ in \eqref{eq:molr-lifted-posterior} in the form required by Proposition~\ref{prop:gibbs_mixture}, i.e., $\tPi_{\calB}(\vth, c) = \nu_{\calB}(\vth) \pi_{\vs(\vth)}(c)$. Indeed, let $\nu_{\calB} \propto \exp(-V)$ be the marginal law of $\vth$ under $\tPi_{\calB}$, and let
\[\vt(c) \defeq \Brace{\valpha_{c(i)}}_{i \in [k]},\quad \vs(\vth) \defeq \Brace{\log \vw_i}_{i \in [k]},\quad \pi_{\vv} \defeq \calT_{\vv, \vt}\Unif(\calS_k).\]
Then for the same reason as in Section~\ref{subsec:gmm-analysis}, $\tPi_{\calB}(c \mid \vth)$ is exactly our $\pi_{\vs(\vth)}$. This lets us use Proposition~\ref{prop:gibbs_mixture} to choose a $T$ for Algorithm~\ref{alg:mlr-localized} to make it compatible with Corollary~\ref{cor:solve_mlr_gibbs}.

\begin{corollary}\label{cor:mlr-intermediate-oracle}
Let $\delta \in (0, \frac 1 6)$, and following the notation of Lemma~\ref{lem:molr-regularity} (with $\delta \gets \frac{\delta^2} {24}$), let
\[T \defeq \left\lceil 2\log\Par{\frac{8D}{\delta^2}}\right\rceil,\quad D \defeq Ak\log\Par{\frac 2 \tau},\]
and assume that
\[n \ge \frac{4C A^2 k(1 + \sigma^2)^3}{\tau^4}.\]
Then under the event $\calE$ from Proposition~\ref{prop:molr-parameter-est} (with $\delta \gets \frac{\delta^2} {24}$), Algorithm~\ref{alg:mlr-localized} run for $T$ iterations, using $\frac \delta {8T}$-conditional sampling oracles in Lines~\ref{line:theta_draw_mlr} and~\ref{line:c_draw_mlr}, outputs $(\vth, c)$ with $\TV(\Law((\vth, c)), \tPi_{\calB}) \le \frac \delta 2$.
\end{corollary}
\begin{proof}
The proof is identical to that of Corollary~\ref{cor:gmm-intermediate-oracle}, except that we require, for $\beta \defeq A^2 k$ and $\gamma \defeq \frac 2 \tau$,
\[\lam = \frac{n\tau^2}{C(1 + \sigma^2)^3} \ge \frac{4A^2 k}{\tau^2} = \beta\gamma^2.\]
to be consistent with  Lemma~\ref{lem:molr-regularity}. This change is reflected in our requirement on $n$.
\end{proof}

Our implementation of Corollary~\ref{cor:mlr-intermediate-oracle} in Theorem~\ref{thm:main_mlr_formal} uses the same conditional sampling oracles as Theorem~\ref{thm:main_gmm_formal} (i.e., Lemma~\ref{lem:gmm-permutation-oracle} and Proposition~\ref{prop:ball_wc}), so we omit further discussion.

\subsection{Handling small noise}\label{ssec:mlr_noise}

As in Section~\ref{subsec:gmm-noise}, we require a separate argument to handle the case of small $\sigma$, to prevent a blowup in the sample complexity of Lemma~\ref{lem:molr-regularity}. We defer the proof of the following result in the small noise regime to Appendix~\ref{ssec:molr-low-noise}. Unlike in the proof of Proposition~\ref{prop:small-noise-sampling}, we cannot hope to recover all labels exactly, because certain pairwise separations $\vx^\top (\vbetas_i - \vbetas_j)$ may be small due to the randomness in $\vx$. Our proof instead uses $\LearnMLR$ on a subset of the data to obtain rough parameter estimates and pin a large fraction of labels unambiguously. We then show that these pinned labels provide sufficient curvature to replace Lemma~\ref{lem:molr-regularity} with a sample complexity independent of $\sigma$.

\begin{restatable}{proposition}{restatemolrlownoise}
\label{prop:molr-low-noise}
Let $\delta\in(0,\frac16)$, and suppose that for a universal constant $C > 0$,
\[d \ge C\Par{k + \log \frac 1 \delta},\quad \sigma^2 \le \frac {\tau^6}{Ck^4\log^7\Par{\frac{n}{\delta}}},\quad \tau \defeq \frac 1 {8Ak}\Par{\frac{\delta^2}{Ck}}^{\frac 1 a},\]
and
\[n \ge C\Par{\frac{dk^5}{\tau^{15}}+ \frac{d^2 k^3}{\tau^{12}}}\log^{15}\Par{\frac{n}{\delta}}.\]
There is an algorithm that solves Problem~\ref{problem:molr} using one call to $\LearnMLR$ and 
\[O\Par{\frac{nd^2 k^2 \log^3\Par{\frac n {\delta}}}{\tau^3}}\]
additional time.
\end{restatable}

Combining Proposition~\ref{prop:molr-low-noise} with our earlier developments gives our main result for Problem~\ref{problem:molr}.

\begin{theorem}\label{thm:main_mlr_formal}
In the setting of Model~\ref{model:molr}, there is an algorithm that solves Problem~\ref{problem:molr} given
\[n = \Omega\Par{\frac{d^2 k^{25}(1 + \sigma^{24})}{\tau^{46}}\log^{50}\Par{\frac{dk(1 + \sigma)}{\tau\delta}} + d^3}\]
samples, assuming $d = \Omega(k + \log \frac 1 \delta)$ and $\tau$ is as in Proposition~\ref{prop:molr-low-noise}, for appropriate constants. The algorithm runs in time
\[O\Par{\frac{nd^2k^6(1 + \sigma^6)}{\tau^8}\log^{10}\Par{\frac n \delta}}.\]
\end{theorem}
\begin{proof}
The proof is analogous to Theorem~\ref{thm:main_gmm_formal}, so we only explain differences here.
As in Theorem~\ref{thm:main_gmm_formal}, the choice of $\tau$ accounts for the smallest failure tolerance of $\Theta(\delta^2)$ used in Corollary~\ref{cor:mlr-intermediate-oracle} and Proposition~\ref{prop:molr-low-noise}. We again split the proof based on whether the noise condition in Proposition~\ref{prop:molr-low-noise} is met. If so, the sample complexity and runtime of Proposition~\ref{prop:molr-low-noise} do not dominate the stated bounds.

Otherwise, $\sigma^{-2} = O(k^4\tau^{-6}\log^7(\frac n \delta))$. We then apply Corollary~\ref{cor:mlr-intermediate-oracle} with the conditional sampling oracles of Lemma~\ref{lem:gmm-permutation-oracle} and Proposition~\ref{prop:ball_wc}, and then invoke Corollary~\ref{cor:solve_mlr_gibbs}. Compared to the proof of Theorem~\ref{thm:main_gmm_formal}, we instead use the good event in Proposition~\ref{prop:molr-parameter-est} and Lemma~\ref{lem:molr-regularity}, as opposed to Proposition~\ref{prop:parameter_est} and Lemma~\ref{lem:gmm-regularity}. Our regularity parameters $\lambda, L, K$ in Lemma~\ref{lem:molr-regularity} are all identical to our earlier application, and the only change is the sample complexity requirement, reflected in our new bound.
\end{proof}

\section*{Acknowledgments}
We thank Bobby Shi, Anming Gu, and Vishwak Srinivasan for several helpful discussions on \cite{Srinivasan26}. We thank Manolis Zampetakis for insightful questions on posterior sampling latent variable models in econometrics, which led us to derive Appendix~\ref{app:probit} and was a major impetus for the approach we took. SK acknowledges
funding support from the Amazon AI PhD Fellowship. KT, PS and YZ thank the NSF AI Institute for
Foundations of Machine Learning (IFML) for supporting this project. PS also gratefully acknowledges NSF 2217069.

\section*{AI Disclosure}

The approach and framework used in this paper (Section~\ref{sec:framework}) was designed by the authors. We used GPT 5.6 Sol and GPT 6 Astra to explore strategies for proving posterior curvature bounds for use with our framework; this materially affected Appendices~\ref{ssec:FI_bound} and~\ref{ssec:param-perturb}, which followed strategies suggested by LLMs.
We also acknowledge the use of LLMs in developing our small-noise MLR sampler in Appendix~\ref{ssec:molr-low-noise}, and for learning about the related literature on Bayesian mixture models.
The manuscript was written solely by the authors, who take full responsibility for the organization and presentation of all results.

\phantomsection
\addcontentsline{toc}{section}{AI Disclosure}

\newpage
\bibliographystyle{alpha}
\bibliography{refs}

\newpage
\appendix
\section{Helper Results for Section~\ref{sec:gmm}}
\label{app:curvature}

Here, we provide helper results used in Section~\ref{sec:gmm}. Appendices~\ref{ssec:gmm-posterior-concentration} to~\ref{ssec:param-perturb} establish the estimation and regularity properties required by Proposition~\ref{prop:parameter_est} and Lemma~\ref{lem:gmm-regularity}, and Appendix~\ref{app:ball-rgo} gives a self-contained proof of Proposition~\ref{prop:ball_wc}, our well-conditioned sampler over a ball.

We first set up some notation used by Appendices~\ref{ssec:gmm-posterior-concentration} to~\ref{ssec:param-perturb}. Recall the definition of $p_\vth, L_\vth$ in~\eqref{eq:gmm-likelihood}: 
\begin{equation*}
    p_{\vth}(\vx)\defeq\sum_{i\in[k]} \vw_i\varphi_\sig(\vx-\vmu_i),
    \quad
    L_{\vth}(\vx_{[n]})\defeq\prod_{j\in[n]} p_{\vth}(\vx_j).
\end{equation*}
For simplicity, we introduce the following useful notations: let
\begin{equation}\label{eq:fisher_def}
    \ell(\vth;\vx)= -\log p_\vth(\vx), \quad \ell_n(\vth;\vxn) = \frac{1}{n}\sum_{i\in [n]}\ell(\vth;\vx_i), \quad \calI(\vth)
\defeq
\bbE_{\vx \sim p_{\vth}}\Brack{
    \nabla \ell(\vth;\vx)
    \nabla \ell(\vth;\vx)^\top
}.
\end{equation}
Then the marginal and conditional potentials $V, V_c$ in~\eqref{eq:gmm-marginal-potential} and~\eqref{eq:gmm-conditional-potential} can be rewritten as 
\begin{align*}
V(\vth) &= n\ell_n(\vth; \vxn)+\frac d2\sum_{i \in [k]}\normtwo{\vmu_i}^2-\log Z_{\valpha}(\vw).
    \\
    V_{c}(\vth)
    &=
    n\ell_n(\vth; \vxn)
    +\frac{d}{2}\sum_{i\in[k]}\normtwo{\vmu_i}^2
    -\sum_{i\in[k]}(\valpha_{c(i)}-1)\log\vw_i.
\end{align*}
The matrix $\calI(\vth)$ in \eqref{eq:fisher_def} is the \emph{Fisher information} of $p_{\vth}$, and satisfies the standard identity
\begin{equation}\label{eq:fisher_identity}
\begin{aligned}
\calI(\vth) &= \int \frac{\nabla p_{\vth}(\vx)\nabla p_{\vth}(\vx)^\top}{p_{\vth}(\vx)} \dd \vx \\
&= \int \Par{\frac{\nabla p_{\vth}(\vx)\nabla p_{\vth}(\vx)^\top}{p_{\vth}(\vx)} - \nabla^2 p_{\vth}(\vx)} \dd \vx = \E_{\vx \sim p_{\vth}}\Brack{\nabla^2 \ell(\vth; \vx)}.
\end{aligned}
\end{equation}

The main goal of Appendices~\ref{ssec:gmm-posterior-concentration} to~\ref{ssec:param-perturb} is to lower bound the empirical Hessian $\nabla^2\ell_n(\vth; \vxn)$ with high probability over a posterior draw $\vth$. Notably,  at the true parameters $\vths$, the population Hessian equals $\calI(\vths)$ due to \eqref{eq:fisher_identity}. We therefore separate the analysis into three terms: the population curvature at $\vths$, the finite-sample error at $\vths$, and the effect of moving away from $\vths$ to $\vth$:
\begin{equation}
\label{eq:gmm-hessian-decomposition}
\begin{aligned}
\nabla^2\ell_n(\vth; \vxn)
={}&
    \calI(\vths)
+
\underbrace{
    \left(\nabla^2\ell_n(\vths; \vxn)-\calI(\vths)\right)
}_{\text{sampling error}}+
\underbrace{
    \left(\nabla^2\ell_n(\vth; \vxn)-\nabla^2\ell_n(\vths; \vxn)\right)
}_{\text{parameter perturbation}}.
\end{aligned}
\end{equation}
In particular, to control the third term in \eqref{eq:gmm-hessian-decomposition}, we need $\vth$ to be sufficiently close to $\vths$. In Appendix~\ref{ssec:gmm-posterior-concentration}, we first establish the estimation guarantees in Proposition~\ref{prop:parameter_est}. In Appendix~\ref{ssec:FI_bound}, we next lower bound $\calI(\vths)$ by carefully designing a test statistic inspired by~\cite{HK13}. In Appendix~\ref{ssec:param-perturb}, we use matrix concentration inequalities to control the sampling error at $\vths$ and show that, after aligning the component labels, the parameter perturbation is controllable.

\subsection{Posterior concentration and parameter recovery}\label{ssec:gmm-posterior-concentration}
We first specify the parameter space and the corresponding tangent space that we study:
\begin{equation}\label{eq:param_space_def}
\begin{aligned}
    \Theta = \Brace{\vth = (\vw, \vmu_{[k]}) : \vw \in \Delta_k,\; \vw_i > 0,\; \vmu_i \in \R^d \text{ for all } i \in [k]},\\ \calT \defeq \Brace{\vv=(\dvw,\vh_{[k]}) : \1_k^\top \dvw = 0, \;  \vh_i \in \R^d \text{ for all } i \in [k]}.
\end{aligned}
\end{equation}
In particular, movement directions in $\calT$ respect the affine constraint on $\vw \in \Delta_k$.

Our posterior concentration argument is based on the moment-based estimation approach of~\cite{HK13}. To obtain quantitative sensitivity bounds, we require the true parameters $\vths$ from Model~\ref{model:gmm} to satisfy two regularity conditions: the weights are bounded away from zero and the mean vectors are well-conditioned. More concretely, we define the event: 
\begin{equation}
\label{eq:prior_good_event}
\calR(\tau) = \Brace{
\vth\in\Theta : \min_{i \in [k]} \vw_i \ge\tau,\;\ma \defeq [\vmu_1 \mid \cdots \mid \vmu_k] \in \R^{d \times k}, \; \frac{3}{4}\Id_k \preceq \ma^\top\ma \preceq \frac{5}{4}\Id_k
}.
\end{equation}
We first show that $\calR(\tau)$ occurs with high probability for an appropriate choice of $\tau$.

\begin{lemma}
\label{lem:prior-concentration}
Let $\delta\in(0,\half)$ and suppose that $d\ge C(k+\log \frac 1 \delta)$ for a universal constant $C > 0$. Define
\[
    \tau=\frac{1}{Ak}\left(\frac{\delta}{8k}\right)^{\frac 1 a}.
\]
Then $\Pr[\vths \in \calR(\tau)] \ge 1 - \frac \delta 2$, where probabilities are under Model~\ref{model:gmm}.
\end{lemma}
\begin{proof}
The conditions $\frac 3 4 \id_k \preceq \ma^\top \ma \preceq \frac 5 4 \id_k$ hold with probability $\ge 1 - \frac \delta 4$ by a direct application of Theorem 4.6.1 of \cite{vershynin2018high}, using our lower bound on $d$. 

Next, we can verify that our choice of $\tau$ satisfies $\tau < \frac 1 4$ across all $A \ge a > 0$ and $\delta \in (0, \half)$. Further, the standard marginalization identity for Dirichlet distributions gives that each $\vw_i^\star \sim \mathrm{Beta}(\valpha_i, \norm{\valpha}_1 - \valpha_i)$, see e.g., Chapter 49, \cite{KotzBJ19}. Integrating the Beta density gives
\begin{align*}
\Pr\Brack{\vws_i < \tau} &= \frac{\Gamma\Par{\norm{\valpha}_1}}{\Gamma(\valpha_i)\Gamma\Par{\norm{\valpha}_1 - \valpha_i}} \int_0^\tau t^{\valpha_i - 1}(1 - t)^{\norm{\valpha}_1 - \valpha_i - 1} \dd t \\
&\le \frac{\Gamma\Par{\norm{\valpha}_1}}{\Gamma(\valpha_i)\Gamma\Par{\norm{\valpha}_1 - \valpha_i}} \cdot \frac{1}{1-\tau} \int_0^\tau t^{\valpha_i - 1} \dd t \\
&= \frac{\Gamma\Par{\norm{\valpha}_1}}{\Gamma(\valpha_i + 1)\Gamma\Par{\norm{\valpha}_1 - \valpha_i}} \cdot \frac{\tau^{\valpha_i}}{1 - \tau} \\
&\le 2(\norm{\valpha}_1\tau)^{\valpha_i} \le 2\Par{Ak\tau}^{a} = \frac \delta {4k}.
\end{align*}
Above, the second line used $(1 - t)^{\norm{\valpha}_1 - \valpha_i - 1} \le \frac 1 {1 - \tau}$ in the range $t \in [0, \tau]$, the third line used $\Gamma(\valpha_i + 1) = \valpha_i \Gamma(\valpha_i)$, and the last line simplified the bound using $\frac{\Gamma(x+y)}{\Gamma(x)} \le (x + y)^{y}$, $\Gamma(\valpha_i + 1) \ge \frac 3 4$ for all $\valpha_i \ge 0$, and $\frac 1 {1 - \tau} \le \frac 4 3$. Taking a union bound over all $i \in [k]$ gives the claim.
\end{proof}

Under the regularity conditions of Lemma~\ref{lem:prior-concentration}, we now prove our parameter estimation guarantee in Proposition~\ref{prop:parameter_est} by appealing to learning results from \cite{HK13}. Our proof of Proposition~\ref{prop:parameter_est} only requires $\calE$ to be a subset of the event $\vths \in \calR(\tau)$ in Lemma~\ref{lem:prior-concentration}, intersected with the success of the \cite{HK13} learner. Our proof shows that these events succeed with probability $\ge 1 - \frac{3\delta}{4}$, leaving a $\frac \delta 4$-probability event from Appendices~\ref{ssec:FI_bound} and~\ref{ssec:param-perturb} that can be included in $\calE$ for Lemma~\ref{lem:gmm-regularity}.

\restateparameterest*

\SetKw{KwReturn}{return}

\begin{algorithm}[t!]
\DontPrintSemicolon
\caption{$\LearnGMM(\vxn, k, \delta)$ (adapted from Figure 1 of~\cite{HK13})}
\label{alg:learnGMM}

\KwIn{
Dataset $\vxn \in (\R^d)^n$,
number of components \(k \in \N\),
failure probability \(\delta\in(0,\half)\).
}
\KwOut{Estimated parameters $\hvth$.}
$(I_1, I_2) \gets$ partition of $n$ into index subsets of size $m \defeq \frac n 2$\;\label{line:start}
\((\bvmu_1, \hms_1, \bvmu_2) \gets  (\frac 1 m \sum_{i \in I_1} \vx_i, \frac 1 m \sum_{i \in I_1}\vx_i\vx_i^\top, \frac1m\sum_{i\in I_2}\vx_i)\)\;\label{line:first_half_mean}
$\hsig^2 \gets \lam_k(\hms_1 - \bvmu_1\bvmu_1^\top)$\;
$\hmm_2 \gets $ rank-$k$ truncation of $\hms_1 - \hsig^2 \id_d$ via SVD\label{line:svd}\;
\If{$\lam_k(\hmm_2) \le 0$}{
\KwReturn\textbf{Fail}\;
}
$(\widehat\mlam, \hmu) \gets $ eigendecomposition of $\hmm_2$\;
$\hmw \gets \hmu \widehat\mlam^{-\half}$\;\label{line:simple_end}
$\widehat \mt = \frac1m\sum_{i\in I_2}
(\hmw^\top \vx_i)^{\otimes3} -
\hsig^2
\operatorname{Sym}\left(
(\hmw^\top \bvmu_2)
\otimes(\hmw^\top\hmw)
\right)
$\label{line:form_tensor}
\tcp*{See \eqref{eq:sym_def}.}
\( L\gets \left\lceil\log_2\frac{24}{\delta}\right\rceil\)\label{line:simple_start}

\For{\(\ell \in [L]\)}{
    $\widehat{\mm}^{(\ell)} \gets \widehat{\mt}[\vth^{(\ell)}]$ for $\vth^{(\ell)}\sim \Unif(\bbS^{k-1})$ \tcp*{Contract $\widehat{\mt}$ into a $k \times k$ matrix using $\vth^{(\ell)}$}
    $\{(\hvlam^{(\ell)}_i, \hvv_i^{(\ell)})\}_{i \in [k]} \gets $ eigendecomposition of $\widehat{\mm}^{(\ell)}$\;
    \( g_\ell \gets \min\left\{\min_{i \in [k]}|\hvlam^{(\ell)}_i|,\;\min_{\substack{(i, j) \in [k] \times [k] \\ i \neq j}}|\hvlam^{(\ell)}_i-\hvlam^{(\ell)}_j|\right\}.\)
}
$\ell^\star \gets \argmax_{\ell \in [L]} g_\ell$\;
$(\vth, \{(\hvlam_i, \hvv_i)\}_{i \in [k]}) \gets (\vth^{(\ell^\star)}, \{(\hvlam_i^{(\ell^\star)}, \hvv_i^{(\ell^\star)})\}_{i \in [k]})$\;
\If{\(\vth^\top\hvv_i=0 \textup{ for some } i \in [k]\)}{
    \KwReturn \textbf{Fail}\;
}
$\hvmu_i \gets \frac{\widehat{\vlam}_i}{\vth^\top \hvv_i} \hmu\widehat{\mlam}^{\half}\hvv_i$ for all $i \in [k]$\;
$\hvw \gets \arg\min_{\vw \in \Delta^k} \norms{\vw - \hma^\dagger \bvmu_1}_2$ where $\hma = [\hvmu_1 \mid \cdots \mid \hvmu_k] \in \R^{d \times k}$\;
\KwReturn\(\vhth  \defeq (\hvw, \hvmu_{[k]})\)\;\label{line:end}
\end{algorithm}

\begin{proof}
Condition on the event from Lemma~\ref{lem:prior-concentration}, which succeeds with probability $\ge 1 - \frac \delta 2$. Thus, using $\tau\id_k \preceq \diag(\vw) \preceq \id_k$ under this event, defining $\mm \defeq \ma\diag(\vw)\ma^\top$, we obtain the bounds
\begin{equation}\label{eq:mean_bound}
\lambda_k(\mm)\ge\frac{3\tau}{4},
\quad
\lambda_1(\mm)\le\frac54,
\quad
\max_{i \in [k]}\|\vmu_i\|_2\le\frac{\sqrt5}{2},
\end{equation}
where the last bound follows by applying a quadratic form in any $\ve_i \in \R^k$ to $\ma^\top \ma$ and using \eqref{eq:prior_good_event}. Thus, the conditions of Theorem 3, \cite{HK13} (see its formal statement in Appendix C.8) hold, with $b_{\max} \gets \frac{\sqrt 5}{2}$, $M_2 \gets \mm$, and $\gamma \gets \Omega(k^{-\frac 5 2})$. Applying Theorem~3, \cite{HK13} with  \( \epsilon \gets \frac{r}{8\sqrt{5k}}\), and $\delta \gets \frac \delta {24}$, now shows that Algorithm~\ref{alg:learnGMM} outputs $\{\hvw, \hvmu_1, \ldots, \hvmu_k\}$ such that, for some $c \in \calS_k$, letting
\[\hma \defeq \Brack{\hvmu_{c(1)} | \cdots | \hvmu_{c(k)}} \in \R^{d \times k},\quad \ma \defeq \Brack{\vmus_1 | \cdots | \vmus_k} \in \R^{d \times k},\]
we have with probability $\ge 1 - \frac \delta {8}$ over the randomness of Model~\ref{model:gmm} and Algorithm~\ref{alg:learnGMM},
\begin{equation}\label{eq:means_close}\normF{\hma - \ma} \le \sqrt{k} \max_{i \in [k]} \norm{\hvmu_{c(i)} - \vmu^\star_i}_2 \le \sqrt{5k} \cdot \eps = \frac r 8. \end{equation}
Here we used our lower bound on $n$, and simplified the sample complexity terms in Theorem 3, \cite{HK13}.
We also have with probability $\ge 1 - \frac \delta 8$ over the randomness of Model~\ref{model:gmm},
\begin{equation}\label{eq:good_emp_mean}\norm{\bvmu_1 - \ma \vws}_2 \le \frac r 8,\end{equation}
where $\bvmu_1$ is defined as in Line~\ref{line:first_half_mean} of Algorithm~\ref{alg:learnGMM},
simply because $\E[\vx \mid \ma, \vws] = \sum_{i \in [k]} \vws_i \vmus_i = \ma\vws$, and $\vx - \E[\vx \mid \ma, \vws]$ is $O(1 + \sigma)$-sub-Gaussian under the mean bound in \eqref{eq:mean_bound}, so
\[\norm{\bvmu_1 - \ma \vws}_2 = O\Par{(1 + \sigma)\sqrt{\frac{d + \log(\frac 1 \delta)}{n}}},\]
with probability $\ge 1 - \frac \delta 8$. Taking $n$ large enough as stated now guarantees \eqref{eq:good_emp_mean} holds.

In conclusion, we have shown that the event $\calR(\tau)$ in Lemma~\ref{lem:prior-concentration}, and the bounds \eqref{eq:means_close} and \eqref{eq:good_emp_mean}, all hold with probability $\ge 1 - \frac {3\delta} 4$. We take $\calE$ to be any subset of these events with probability $\ge 1 - \delta$. 
Since \(r\le1\), every singular value $s$ of $\hma$ satisfies
\begin{equation}
\label{eq:tmp-eigen-Ahat}
s \ge \frac{\sqrt 3}{2}-\normop{\hma-\ma} > \frac{\sqrt{3}}{2} - \frac{1}{8} > \frac{1}{2},
\end{equation}
where we used \eqref{eq:prior_good_event} and our earlier bound \eqref{eq:means_close}. 
Thus \(\hma\) has full column rank and \(\normsop{\hma^{\dagger}}\le2\). Now, because $\hvw$ is the Euclidean projection of $\hma^\dagger \bvmu_1$ onto the convex set $\Delta_k$, and $\vw \in \Delta_k$, 
\[
\begin{aligned}
\normtwo{\hvw-\vw} &\le \normtwo{{\hma}^{\dagger}\bvmu_1-\vw} =
\normtwo{{\hma}^{\dagger} \Par{\bvmu_1-\ma\vw +(\ma-\hma)\vw}}\\
&\le \normop{\hma^{\dagger}} \cdot \left(\normtwo{\bvmu_1-\ma\vw}+\normop{\hma-\ma}\normtwo{\vw}\right) \le 2\Par{\frac r 8 + \frac r 8} = \frac r2,
\end{aligned}
\]
which proves the first claim when combined with \eqref{eq:means_close}.

For the second claim, by~\eqref{eq:tmp-eigen-Ahat} we know that $\hma^\top\hma \succeq \half \id_k$, so taking the quadratic form against any test vector $\ve_i - \ve_j$ for $i \neq j$ shows the pairwise separation bound
\[\norm{\hvmu_i - \hvmu_j}_2^2 \ge \half \norm{\ve_i - \ve_j}_2^2 = 1.\]
Each component $\Phi_c(\calB)$ of $\Orb(\calB)$ has radius $\le 3r < \half$, so these components cannot intersect.

Finally, we account for the runtime. It is straightforward to check that the dominant cost in Lines~\ref{line:start} to~\ref{line:simple_end} is the $O(nd^2)$ time to form $\hms_1$. Forming the tensor $\widehat{\mt}$ involves an $O(ndk + nk^3)$-time computation, due to forming all of the $\hmw^\top \vx_i$ vectors and computing their third-order products, and an $O(dk^2 + k^3)$-time computation of the correction term, which does not dominate.
We can also check that no cost in Lines~\ref{line:simple_start} to~\ref{line:end} dominates $O(nd^2 + nk^3)$, giving the claim. 
\end{proof}

Our proof of Proposition~\ref{prop:parameter_est} leaves a $\frac \delta 4$-probability event that we can exclude, to define the event $\calE$ in Lemma~\ref{lem:gmm-regularity}. Notably, small modifications of our existing proof establish the lower bound on mixing weights and pairwise mean separation conditions
in Lemma~\ref{lem:gmm-regularity}. The bulk of Appendices~\ref{ssec:FI_bound} and~\ref{ssec:param-perturb} focuses on showing the required curvature properties of $V$ and $V_c$.

\subsection{Curvature of Fisher information}
\label{ssec:FI_bound}

In this section, we prove a curvature lower bound on the Fisher information matrix $\calI(\vths)$ defined in \eqref{eq:fisher_def}. This is combined with empirical concentration and parameter perturbation arguments in Appendix~\ref{ssec:param-perturb}, via the decomposition of \eqref{eq:gmm-hessian-decomposition}, to complete our proof of Lemma~\ref{lem:gmm-regularity}.

Our curvature bound proceeds by applying the classical \emph{Cram\'er-Rao inequality}. The inequality holds in fairly broad generality, but to simplify the statement we specialize it to our setting.

\begin{lemma}[Theorem 5.10,~\cite{LC98}]
\label{lem:test-function-information}
Following the notation in \eqref{eq:gmm-likelihood}, \eqref{eq:fisher_def}, \eqref{eq:param_space_def}, fix \(\vths\in\Theta, \vv\in\calT.\)
For any \(f: \R^d \to \R\) satisfying \( \bbE_{\vx \sim p_{\vths}}[f(\vx)^2]<\infty, \)
\[
\left(
\left.\frac{\dd}{\dd t}
\bbE_{\vx \sim p_{\vths + t\vv}}[f(\vx)]
\right|_{t=0}
\right)^2
\le
\Var_{\vx \sim p_{\vths}}[f(\vx)]
\,\vv^\top\calI(\vths)\vv.
\]
\end{lemma}
Lemma~\ref{lem:test-function-information} yields lower bounds on the Fisher information of the form:
\begin{equation}
\label{eq:fi_lb_test_func}
\vv^\top\calI(\vths)\vv
\ge
\frac{
\left(
\left.\frac{d}{dt}
\bbE_{\vx \sim p_{\vths + t\vv}}[f(\vx)]
\right|_{t=0}
\right)^2
}{\Var_{\vx \sim p_{\vths}}[f(\vx)]},
\end{equation}
whenever the variance is positive. The numerator measures the local sensitivity of the expectation of a test statistic $f$ to a parameter perturbation, while the denominator measures the variability of $f$ under the true distribution. Thus, an ideal test function should change substantially in expectation relative to its standard deviation for each parameter direction.

For Gaussian mixtures, the corrected second and third moments used by \cite{HK13} provide a natural starting point: define the denoised moment statistics
\begin{equation}\label{eq:denoised_moment}
\mh_2(\vx)=\vx^{\otimes2}-\sigma^2\Id_d, \quad \mh_3(\vx)=\vx^{\otimes3}
-\sigma^2\operatorname{Sym}(\vx\otimes\Id_d),
\end{equation}
where we define, for any $\vv \in \R^d$ and $\mm \in \R^{d \times d}$, the symmetric tensor
\begin{equation}\label{eq:sym_def}
\Brack{\operatorname{Sym}(\vv\otimes\mm)}_{ijk} = \vv_i \mm_{jk} + \vv_j \mm_{ik} + \vv_k \mm_{ij}.
\end{equation}
Under the likelihood $p_{\vth}$ in \eqref{eq:gmm-likelihood}, Theorem 1 of \cite{HK13} shows that these statistics satisfy
\begin{equation}\label{eq:moment-identity}
\bbE_{\vx \sim p_\vth} \mh_r(\vx) = \mm_r(\vth) := \sum_{i\in[k]}\vw_i\vmu_i^{\otimes r}, \quad r\in \{2,3\}.
\end{equation}

As shown in Appendix~\ref{ssec:gmm-posterior-concentration} and \cite{HK13}, if $\vths \in \calR(\tau)$, then the expectations of $(\mh_2, \mh_3)$ accurately recover $\vths$. A dual view is that a change in $\vths$ is revealed in $(\mh_2, \mh_3)$. We thus consider linear tests
\[
f(\vx)
=
\ip{\muu_2}{\mh_2(\vx)}
+
\langle \muu_3,\mh_3(\vx)\rangle,
\]
where $\muu_2$ and $\muu_3$ remain to be chosen. For any $\vv \in \calT$, a direct calculation gives 
\begin{equation}
\label{eq:gmm-derivative-linear-test}
\left.\frac{\diff}{\diff t} \bbE_{p_{\vths+t\vv}}[f(\vx)] \right|_{t=0} = \ip{\muu_2}{\mt_2(\vv)} + \ip{\muu_3}{\mt_3(\vv)},
\end{equation}
where 
\begin{equation}\label{eq:mtr_def}
\mt_r(\vv) = \left.\frac{\diff}{\diff t} \mm_r(\vths+t\vv)\right|_{t=0},\quad  r\in \{2,3\}.
\end{equation}
Up to a normalizing constant, the Cauchy-Schwarz inequality shows that this derivative is maximized when \( (\muu_2,\muu_3)\propto(\mt_2(\vv),\mt_3(\vv))\). Since rescaling does not change the ratio discussed in~\eqref{eq:fi_lb_test_func}, we choose the unnormalized version
\begin{equation}\label{eq:fv} f_\vv(\vx) \defeq \ip{\mt_2(\vv)}{\mh_2(\vx)} + \ip{\mt_3(\vv)}{\mh_3(\vx)}.\end{equation}
Our test function $f_{\vv}$ depends on the perturbation direction $\vv$, which is allowed because~\eqref{eq:fi_lb_test_func} holds for every pair of $(f, \vv)$. We therefore fix an arbitrary $\vv$ first and then apply \eqref{eq:fi_lb_test_func} with the corresponding statistic $f_\vv$. Our curvature lower bound will be uniform over all $\vv \in \calT$. To establish it, we bound the numerator and denominator of \eqref{eq:fi_lb_test_func} in Lemma~\ref{lem:gmm-test-derivative} and Lemma~\ref{lem:gmm-test-variance}, separately.

\begin{lemma}
\label{lem:gmm-test-derivative}
Let $\vths = (\vw^\star, \vmu^\star_{[k]})\in \calR(\tau)$, and let $\vv \in \calT$. Then following the definitions \eqref{eq:mtr_def}, \eqref{eq:fv},
\[
\left.
\frac{\diff}{\diff t}
\bbE_{\vx \sim p_{\vths+t\vv}}[f_\vv(\vx)]
\right|_{t=0}
=
\normF{\mt_2(\vv)}^2+\normF{\mt_3(\vv)}^2
\ge
\frac{\tau^2}{40}\normtwo{\vv}^2.
\]
\end{lemma}
\begin{proof}
The equality follows from \eqref{eq:gmm-derivative-linear-test} and our definition of $f_{\vv}$ in \eqref{eq:fv}. Next, define \[ \mq=\ma(\ma^\top\ma)^{-1}=[\vq_1|\cdots|\vq_k], \]
where $\ma \in \R^{d \times k}$ concatenates the means $\vmus_{[k]}$.
As direct consequences of
$\vths \in \calR(\tau)$, we have
\[\normop{\mq}^2\le\frac43, \quad \max_{i \in [k]}\normtwo{\vmus_i}^2\le\frac54.\]
The key observation is $\vq_i^\top \vmus_j = \ve_i^\top \ve_j$ for all $(i, j) \in [k] \times [k]$, which lets us isolate components of
\begin{align*}
\mt_2(\vv) &= \sum_{i \in [k]} \Par{\dvw_i(\vmus_i)^{\otimes 2} + \vws_i(\vh_i \otimes \vmus_i + \vmus_i \otimes \vh_i) },\\
\mt_3(\vv) &= \sum_{i \in [k]} \Par{\dvw_i(\vmus_i)^{\otimes 3} + \vws_i\Par{\vh_i \otimes \vmus_i \otimes \vmus_i + \vmus_i \otimes \vh_i \otimes \vmus_i + \vmus_i \otimes \vmus_i \otimes \vh_i}},
\end{align*}
where we denote $\vv = (\dvw, \vh_{[k]})$.
Indeed, contracting against columns of $\mq$ now gives
\[
\begin{aligned}
&\mt_2(\vv)[\vq_i,\vq_i] =\dot{\vw}_i+2\vws_i \vq_i^\top \vh_i, \quad  \mt_3(\vv)[\vq_i,\vq_i,\vq_i] =\dot{\vw}_i+3\vws_i \vq_i^\top \vh_i\\
&\mt_3(\vv)[\cdot,\vq_i,\vq_i] =\vws_i \vh_i+\vmus_i\mt_2(\vv)[\vq_i,\vq_i].
\end{aligned}
\]
Therefore, we can represent each coordinate of $\vv$ in the form of tensor evaluation: 
\begin{equation}
\label{eq:reconstruct-direct}
\dot{\vw}_i = 3\mt_2(\vv)[\vq_i,\vq_i] - 2\mt_3(\vv)[\vq_i,\vq_i,\vq_i],\quad \vws_i \vh_i = \mt_3(\vv)[\cdot,\vq_i,\vq_i] - \vmus_i\mt_2(\vv)[\vq_i,\vq_i].
\end{equation}
Each collection of contractions selects a subset of the
entries obtained by applying \(\mq^\top\) to the corresponding
tensor indices. Hence
\[
\begin{aligned}
\sum_{i \in [k]}
\left|\mt_2(\vv)[\vq_i,\vq_i]\right|^2
&\le
\normop{\mq}^4\normF{\mt_2(\vv)}^2
\le
\frac{16}{9}\normF{\mt_2(\vv)}^2,\\
\sum_{i \in [k]}
\left|\mt_3(\vv)[\vq_i,\vq_i,\vq_i]\right|^2
&\le
\normop{\mq}^6\normF{\mt_3(\vv)}^2
\le
\frac{64}{27}\normF{\mt_3(\vv)}^2,\\
\sum_{i \in [k]}
\normtwo{\mt_3(\vv)[\cdot,\vq_i,\vq_i]}^2
&\le
\normop{\mq}^4\normF{\mt_3(\vv)}^2
\le
\frac{16}{9}\normF{\mt_3(\vv)}^2.
\end{aligned}
\]
Then by~\eqref{eq:reconstruct-direct}, \(\normtwo{\vx-\vy}^2\le2\normtwo{\vx}^2+2\normtwo{\vy}^2\), and $\vws \in [\tau, 1]^k$, the claim follows:
\[
\begin{aligned}
\tau^2\normtwo{\vv}^2 &= \tau^2\normtwo{\dvw}^2 + \tau^2\sum_{i \in [k]}\normtwo{\vh_i}^2\le \normtwo{\dot{\vw}}^2 + \sum_{i \in [k]}(\vws_i)^2\normtwo{\vh_i}^2\\
&\le \Par{18 + \frac 5 2}\sum_{i \in [k]}\left|\mt_2(\vv)[\vq_i,\vq_i]\right|^2 + 8\sum_{i \in [k]}\left|\mt_3(\vv)[\vq_i,\vq_i,\vq_i]\right|^2 + 2\sum_{i \in [k]}\normtwo{\mt_3(\vv)[\cdot,\vq_i,\vq_i]}^2 \\
&\le 40\Par{\normF{\mt_2(\vv)}^2+ \normF{\mt_3(\vv)}^2}.
\end{aligned}
\]
\end{proof}
We next bound the variance of our test function under $p_\vths$. A direct calculation under the mixture is difficult,
but we can pass to the second moment and reduce to componentwise bounds:
\begin{equation}
\label{eq:gmm-variance-gaussian-reduction}
\operatorname{Var}_{\vx \sim p_{\vths}}[f_\vv(\vx)]
\le \bbE_{\vx \sim p_{\vths}}[f_\vv(\vx)^2]=
\sum_{i \in [k]} \vws_i
\bbE_{\vx\sim\mathcal N(\vmus_i,\sigma^2 \Id_d)}
\left[f_\vv(\vx)^2\right].
\end{equation}
We next state a second-moment identity for Gaussian tensor contractions.
\begin{lemma}[Section 3.9.1 and 5.4.2,~\cite{McCullagh18}]
\label{lem:hermite-second-moment}
Let \( \vx\sim\calN(\vmu,\sigma^2\Id_d)\). 
For every symmetric tensor $\muu$ of dimension $d$ and order $r$,
\[
\bbE\left[\ip{\muu}{\mh_r(\vx)}^2\right] = \sum_{j=0}^r \binom{r}{j}^{\!2}j!\,\sigma^{2j} \normF{ \muu[\vmu^{\otimes(r-j)},\cdot^{\otimes j}] }^2.
\]
\end{lemma}

\begin{lemma}
\label{lem:gmm-test-variance}
Let $\vths = (\vw^\star, \vmu^\star_{[k]})\in \calR(\tau)$, and let $\vv \in \calT$. Then following the definitions \eqref{eq:mtr_def}, \eqref{eq:fv},
\[
\Var_{\vx \sim p_{\vths}}\Brack{f_\vv(\vx)}
\le
10(1+\sigma^2)^3
\bigl(\normF{\mt_2(\vv)}^2+\normF{\mt_3(\vv)}^2\bigr).
\]
\end{lemma}

\begin{proof}
Since $\vths \in \calR(\tau)$, $\max_{i \in [k]} \normtwo{\vmus_i}^2\le\frac54$. Applying Lemma~\ref{lem:hermite-second-moment} to each component and using
\[
\normF{
\muu[(\vmus_i)^{\otimes(r-j)},\cdot^{\otimes j}]
}
\le
\normtwo{\vmus_i}^{r-j}\normF{\muu},
\]
we obtain that 
\[
\begin{aligned}
\bbE_{\vx\sim\calN(\vmus_i,\sigma^2 \Id_d)}
\left[
\ip{\mt_2(\vv)}{\mh_2(\vx)}^2
\right]
&\le
\left(
\normtwo{\vmus_i}^4
+4\sigma^2\normtwo{\vmus_i}^2
+2\sigma^4
\right)
\normF{\mt_2(\vv)}^2\\
&\le
\left(\frac{25}{16}+5\sigma^2+2\sigma^4\right)
\normF{\mt_2(\vv)}^2\\
&\le
2(1+\sigma^2)^3\normF{\mt_2(\vv)}^2.
\end{aligned}
\]
Similarly,
\[
\begin{aligned}
\bbE_{\vx\sim\mathcal N(\vmus_i,\sigma^2 \Id_d)}
\left[
\ip{\mt_3(\vv)}{\mh_3(\vx)}^2
\right]
&\le
\left(
\normtwo{\vmus_i}^6
+9\sigma^2\normtwo{\vmus_i}^4
+18\sigma^4\normtwo{\vmus_i}^2
+6\sigma^6
\right)
\normF{\mt_3(\vv)}^2\\
&\le
\left(
\frac{125}{64}
+\frac{225}{16}\sigma^2
+\frac{45}{2}\sigma^4
+6\sigma^6
\right)
\normF{\mt_3(\vv)}^2\\
&\le
8(1+\sigma^2)^3\normF{\mt_3(\vv)}^2.
\end{aligned}
\]
We then conclude the proof by combining the above two inequalities with~\eqref{eq:gmm-variance-gaussian-reduction}.
\end{proof}

As a consequence of Lemmas~\ref{lem:gmm-test-derivative} and~\ref{lem:gmm-test-variance}, and the inequality \eqref{eq:fi_lb_test_func}, our curvature bound follows.

\begin{corollary}
    \label{cor:fi-lb-population}
    For $\tau \in [0, 1]$, $\sigma \ge 0$, let $\lam_\star \defeq \frac{\tau^2}{400(1 + \sigma^2)^3}$. Then for every $\vths \in \calR(\tau)$,  
    \begin{equation*}
    \bbE_{\vx \sim p_{\vths}}[\nabla^2 \ell(\vths; \vx)] = \calI(\vths) \succeq \lam_\star \Id_d.
    \end{equation*}

\end{corollary}
\subsection{Finite-sample curvature}
\label{ssec:param-perturb}

We now complete the proof of Lemma~\ref{lem:gmm-regularity} by combining our population curvature bound in Corollary~\ref{cor:fi-lb-population} with bounds on the finite-sample error and perturbation error in the decomposition \eqref{eq:gmm-hessian-decomposition}. 

We first control the finite-sample error. Due to the identity \(\calI(\vths)= \bbE_{\vx \sim p_{\vths}}[\nabla^2 \ell(\vths; \vX)] \) from \eqref{eq:fisher_identity}, the sampling error is as an average of independent centered random matrices:
\[
\nabla^2\ell_n(\vths; \vxn)-\mathcal I(\vths)
=
\frac1n\sum_{j \in [n]}
\Par{
\nabla^2\ell(\vths; \vx_j)
-
\bbE_{\vx \sim p_{\vths}}[\nabla^2 \ell(\vths; \vx)]}.
\]
We approach this error control via the subexponential matrix Bernstein inequality.

\begin{lemma}[Theorem 6.2 of~\cite{Tropp12}]
\label{lem:matrix-bernstein}
Let \(\my_1,\ldots,\my_n \in \bbS^{p \times p}\) be independent mean-zero random matrices. Suppose
that for some $R > 0$, 
\[ \bbE\Brack{\normop{\my_j}^q} \le q! R^q,\] 
for all $j \in [n]$ and all integers $q \ge 2$.
Then for all $t > 0$,
\[ \bbP\Brack{\normop{\frac1n\sum_{j\in[n]}\my_j} \ge t} \le 2p\exp\!\Par{ -\frac{nt^2}{4R^2 + 2Rt}}.
\]
\end{lemma}
It then suffices to verify the moment condition in Lemma~\ref{lem:matrix-bernstein} for the random samples $\nabla^2 \ell(\vths; \vx)$ after centering. 
To do so, we first recall a result of~\cite{Louis82} that derives a concrete formula for $\nabla^2 \ell$, and then obtain our empirical concentration result in Lemma~\ref{lem:gmm-sampling-error}.

\begin{lemma}[Eq.\ (3.2), {\cite{Louis82}}]
\label{lem:gmm-score-hessian}
Let $\varphi_{\ma}$ be the density of $\calN(\0_d, \ma)$, and define
\[\vrho_i(\vth; \vx) \defeq \frac{ \vw_i\varphi_{\sigma^2\Id_d}(\vx-\vmu_i) }{ p_{\vth}(\vx) }, \]
so that $\vrho(\vth; \vx)  \in \Delta_k$.
Then for any $\vv \in \calT$, the negative log-likelihood satisfies
\begin{equation}
\label{eq:neg_log_likelihood_hessian}
\begin{aligned}
\nabla \ell(\vth; \vx)[\vv] &= -\E_{i \sim \Cat(\vrho(\vth; \vx))}\Brack{\frac{\dvw_i}{\vw_i} + \frac{\vh_i^\top(\vx - \vmu_i)}{\sigma^2}} ,\\
\nabla^2 \ell(\vth; \vx)[\vv, \vv] &= 
\E_{i \sim \Cat(\vrho(\vth; \vx))}\Brack{
\frac{\dot{\vw}_i^2}{\vw_i^2}
+
\frac{\|\vh_i\|_2^2}{\sigma^2}
}-
\Var_{i\sim\Cat(\vrho(\vth;\vx))}
\left[
\frac{\dot{\vw}_i}{\vw_i}
+
\frac{\vh_i^\top(\vx-\vmu_i)}{\sigma^2}
\right].
\end{aligned}
\end{equation}
\end{lemma}

\begin{lemma}
\label{lem:gmm-sampling-error}
Let $\delta \in (0, \half)$.
If $\vths \in \calR(\tau)$, and, defining $\lam_\star$ as in Corollary~\ref{cor:fi-lb-population},
\[n\ge
\frac{C}{\lam_\star^2}
\left(\frac 1 {\tau^2} + \frac d {\sigma^2}
\right)^2
\log\Par{\frac{dk}{\delta}}\]
for a universal constant $C > 0$,
then 
\[
\bbP_{\vx_{[n]} \sim p_{\vths}^{\otimes n}}\!\left[
\normop{
\nabla^2\ell_n(\vths; \vxn)-\calI(\vths)}
\le\frac{\lam_\star}{4}
\right]
\ge1-\delta.
\]
\end{lemma}

\begin{proof}
We first derive a uniform upper bound for~\eqref{eq:neg_log_likelihood_hessian}. Fix a $\vv \in \calT$ with $\norm{\vv}_2 = 1$, and write $\vv = (\dvw, \vh_{[k]})$ as in \eqref{eq:param_space_def}.
 Because $\vrho(\vths; \vx) \in \Delta_k$ and 
$\vws \in [\tau, 1]^k$,
\begin{equation*}
\sum_{i \in [k]}\vrho_i(\vths;\vx)
\left(
\frac{\dot{\vw}_i^2}{(\vws_i)^2}
+
\frac{\|\vh_i\|_2^2}{\sigma^2}
\right) \le \sum_{i \in [k]}\vrho_i(\vths,\vx)\normtwo{\vv}^2\Par{\frac{1}{\tau^2}+\frac{1}{\sigma^2}} = \frac 1 {\tau^2} + \frac 1 {\sigma^2}.
\end{equation*}
For the variance term, we obtain that 
\begin{align*}
\Var_{i\sim\Cat(\vrho(\vths;\vx))} \Brack{ \frac{\dot{\vw}_i}{\vws_i} + \frac{\vh_i^\top(\vx-\vmus_i)}{\sigma^2}} &\le \bbE_{i\sim\Cat(\vrho(\vths;\vx))}\Brack{\Par{\frac{\dot{\vw}_i}{\vws_i} + \frac{\vh_i^\top(\vx-\vmus_i)}{\sigma^2}}^2} \\
&\le \frac 2 {\tau^2} + 2W(\vx) ,
\end{align*}
where we define $W(\vx) \defeq \frac 1 {\sigma^4} \sum_{i \in [k]} \vrho_i(\vths; \vx) \norm{\vx - \vmus_i}_2^2$. Combining these displays in \eqref{eq:neg_log_likelihood_hessian} shows
\[\normop{\nabla^2 \ell(\vths; \vx)} \le \frac 3 {\tau^2} + \frac 1 {\sigma^2} + 2W(\vx). \]
Next, represent a draw $\vx \sim p_{\vths}$ as $\vx = \vmu_i + \sigma\vg$ for $\vg \sim \calN(\0_d, \id_d)$. Then
\begin{align*}
\E\Brack{W(\vx)^q} &= \frac 1 {\sigma^{4q}} \E_{\vx \sim p_{\vths}}\Brack{\Par{\E_{i \sim \Cat(\vrho(\vths; \vx))}\Brack{ \norm{\vx - \vmus_i}_2^2 \mid \vx}}^q} \\
&\le \frac 1 {\sigma^{4q}} \mathop{\bbE}\limits_{\substack{\vx \sim p_{\vths} \\ i \sim \Cat(\vrho(\vths; \vx))}}\Brack{\norm{\vx - \vmus_i}_2^{2q}} = \frac 1 {\sigma^{2q}} \E_{\vg \sim \calN(\0_d, \id_d)}\Brack{\norm{\vg}_2^{2q}}.
\end{align*}
The first line expanded the definition of $W$, and the second line applied Jensen's inequality. We also observed in the second line that the following are equivalent joint distributions for $(i, \vx)$: first draw $\vx \sim p_{\vths}$ and then $i \sim \Cat(\vrho(\vths; \vx))$, or first draw $i \sim \Cat(\vws_i)$ and then $\vx \sim \calN(\vmus_i, \sigma^2 \id_d)$. Therefore, replacing $\vx - \vmus_i$ by a draw $\vg$ is equivalent according to this joint distribution.

Next, the Gaussian moment formula (Section 2,~\cite{vershynin2018high}) shows that for any integer $q \ge 2$,
\[
\begin{aligned}
\bbE_{\vg \sim \calN(\0_d, \id_d)}\normtwo{\vg}^{2q} =
\bbE\Brack{\Par{\sum_{i \in [d]} \vg_i^2}^q}\le
d^{q-1}\sum_{i\in[d]}\bbE_{\vg \sim \calN(\0_d, \id_d)}[\vg_i^{2q}]=
d^q\prod_{s\in[q]}(2s-1)
\le
(2d)^q q!.
\end{aligned}
\]
Combining the three above displays shows that
\begin{equation}\label{eq:uncentered_moment}
\begin{aligned}
\E\Brack{\normop{\nabla^2 \ell(\vths; \vx)}^q}^{\frac 1 q} &\le \frac 3 {\tau^2} + \frac 1 {\sigma^2} + 2\Par{\E\Brack{W(\vx)^q}}^{\frac 1 q}  \\
&\le \frac 3 {\tau^2} + \frac 1 {\sigma^2} + \frac{4d}{\sigma^2} \cdot (q!)^{\frac 1 q} \le 5(q!)^{\frac 1 q}\Par{\frac 1 {\tau^2} + \frac{d}{\sigma^2}}.
\end{aligned}
\end{equation}
Next, 
for the centered variant $\my = \nabla^2 \ell(\vths; \vx) - \calI(\vths)$, we have
\[
\E\Brack{\normop{\my}^q}^{\frac 1 q} \le \E\Brack{\normop{\nabla^2 \ell(\vths; \vx)}^q}^{\frac 1 q} + \normop{\calI(\vths)} \le 2\E\Brack{\normop{\nabla^2 \ell(\vths; \vx)}^q}^{\frac 1 q},
\]
where we used the triangle inequality and Jensen's inequality. Combining with \eqref{eq:uncentered_moment} shows
\[
\E\Brack{\normop{\my}^q} \le q!\Par{\frac {10} {\tau^2} + \frac{10d}{\sigma^2}}^q.
\]
The conclusion follows from Lemma~\ref{lem:matrix-bernstein} with $p \gets k(d+1)$, $t \gets \frac{\lam_\star}{4} \le 1$, and $R \gets \frac{10}{\tau^2}+\frac{10d}{\sig^2}$.
\end{proof}
We next control the effect of perturbing $\vths$ to $\vth$ in \eqref{eq:gmm-hessian-decomposition}. By integration along the line segment,
\begin{equation}\label{eq:hess_integral}
\nabla^2 \ell_n(\vth; \vxn)-\nabla^2 \ell_n(\vths; \vxn) =
\int_0^1
\nabla^3 \ell_n(\vths+t(\vth-\vths); \vxn)
[\vth-\vths,\cdot,\cdot]\,\diff t.
\end{equation}
Since we care about the local behavior on $\calB(\vths, r)$, a uniform bound 
\(
\sup_{\vth\in\calB(\vths, r)}
\|\nabla^3\ell_n(\vth; \vxn)\|_{\mathrm{op}}
\le K\) implies our desired error control
\begin{equation}\label{eq:hess_control}
\sup_{\vth \in \calB(\vths, r)}\normop{\nabla^2\ell_n(\vth; \vxn)-\nabla^2\ell_n(\vths; \vxn)} \le K\normtwo{\vth-\vths} \le Kr.
\end{equation}
A na\"ive strategy using Gaussian norm bounds yields a Hessian Lipschitz constant $K \propto d^{\frac 3 2}$.
In Lemma~\ref{lem:gmm-third-order-curvature}, we give a refined upper bound that scales independently of $d$, for large enough $n$.

\begin{lemma}
    \label{lem:gmm-third-order-curvature}
Let $\delta, \tau \in (0, \half)^2$ and $\vths \in \calR(\tau)$. If 
$n \ge C(d + \log \frac{1}{\delta})^{\frac 3 2}$ for a universal constant $C > 0$, then with probability $1 - \delta$ over $\vxn \sim p_{\vths}^{\otimes n}$,
\[
\sup_{\vth: \norm{\vth - \vths}_2 \le \frac \tau 2}\normop{\nabla^3\ell_n(\vth; \vxn)} \le 
C\Par{
\frac 1 {\tau^3}+ \frac 1 {\sigma^6}
} =: K
\]
\end{lemma}
\begin{proof}
We begin by computing $\nabla^3 \ell(\vth; \vx)$.
Fix a choice of $\vv = (\dvw, \vh_{[k]}) \in \calT$ with $\norm{\vv}_2 = 1$, and for $\vth = (\vw, \vmu_{[k]}) \in \Theta$ with $\norm{\vth - \vths}_2 \le \frac \tau 2$, denote $\vth_t \defeq \vth + t\vv$, and for all $i \in [k]$, let
    \begin{equation}\label{eq:abdef}
        \va_i(t) \defeq \frac{\dvw_i}{\vw_i + t\dvw_i} + \frac{\vh_i^\top (\vx - \vmu_i - t\vh_i)}{\sigma^2}, \quad \vb_i(t) \defeq \frac{\dvw_i^2}{(\vw_i + t\dvw_i)^2} + \frac{\normtwo{\vh_i}^2}{\sigma^2},
    \end{equation}
    and overload $\vrho_i(t) \defeq \vrho_i(\vth_t; \vx)$.
Then direct calculations show
    \begin{align*}
    \va'_i(t) &= -\vb_i(t),\quad \vb'_i(t) = -\frac{2\dvw_i^3}{(\vw_i + t\dvw_i)^3},
    \\
    \vrho_i'(t) &= \vrho_i(t)\Par{\va_i(t) - \bara(t)},\quad \bara(t) \defeq \E_{j \sim \Cat(\vrho(t))}[\va_j(t)].
    \end{align*}
Consequently, for any differentiable functions $\{f_i\}_{i \in [k]}$,
\[\frac{\dd}{\dd t}\E_{i \sim \Cat(\vrho(t))}\Brack{f_i(t)} = \E_{i \sim \Cat(\vrho(t))}\Brack{f_i'(t)} + \Cov_{i \sim \Cat(\vrho(t))}\Brack{\va_i(t), f_i(t)}. \]
Applying this identity to $f_i \in \{\vb_i, \va_i, \va_i^2\}$, and abbreviating $\vrho(\vth; \vx) = \vrho$, $\va(0) = \va$, and $\vb(0) = \vb$,
\begin{align*}
\left. \frac{\dd}{\dd t}\E_{i \sim \Cat(\vrho(t))}\Brack{\vb_i(t)}\right|_{t = 0} &= -2\E_{i \sim \Cat(\vrho)}\Brack{\frac{\dvw_i^3}{\vw_i^3}} + \Cov_{i \sim \Cat(\vrho)}\Brack{\va_i, \vb_i}, \\
\left. \frac{\dd}{\dd t}\Var_{i \sim \Cat(\vrho(t))}\Brack{\va_i(t)}\right|_{t = 0} &= 2\Cov_{i \sim \Cat(\vrho)}\Brack{\va_i, \va'_i} + \Cov_{i \sim \Cat(\vrho)}\Brack{\va_i^2, \va_i} \\
&- 2\bara\Var_{i \sim \Cat(\vrho)}[\va_i] \\
&= -2\Cov_{i \sim \Cat(\vrho)}\Brack{\va_i, \vb_i} + \E_{i \sim \Cat(\vrho)}\Brack{(\va_i - \bara)^3}.
\end{align*}
Now applying Lemma~\ref{lem:gmm-score-hessian} at $\vth_t$, and differentiating in $t$, gives
\begin{equation}
    \label{eq:neg-log-likelihood-tensor3}
\nabla^3\ell (\vth; \vx)[\vv,\vv,\vv] = -2\E_{i \sim \Cat(\vrho)}\Brack{\frac{\dvw_i^3}{\vw_i^3}} + 3\Cov_{i\sim \Cat(\vrho)}[\va_i, \vb_i] - \bbE_{i \sim \Cat(\vrho)}[(\va_i - \bara)^3].
\end{equation}
To bound the right-hand side of \eqref{eq:neg-log-likelihood-tensor3}, note that
\begin{align*}\abs{\Cov_{i\sim \Cat(\vrho)}[\va_i, \vb_i]} &\le \Par{\E_{i \sim \Cat(\vrho)}\Brack{|\va_i - \bara|^3}}^{\frac 1 3}\Par{\E_{i \sim \Cat(\vrho)}\Brack{\vb_i^{\frac 3 2}}}^{\frac 2 3} \\
&\le 2\Par{\E_{i \sim \Cat(\vrho)}\Brack{|\va_i|^3 + \vb_i^{\frac 3 2}}},
\end{align*}
where the first inequality was H\"older's and the second line used $\E_{i \sim \Cat(\vrho)}[|\va_i - \bara|^3] \le 8\E_{i \sim \Cat(\vrho)}[|\va_i|^3] $ by Jensen's inequality, and $(x^{\frac 2 3}y^{\frac 1 3}) \le x + y$ for positive $x, y$. 
After substituting these bounds and the definitions of $\va$ and $\vb$, \eqref{eq:neg-log-likelihood-tensor3} now reads, for a universal constant $C'$,
\begin{equation}\label{eq:third_order_simplify}
\begin{aligned}
\abs{\nabla^3\ell(\vth; \vx)[\vv, \vv, \vv]} &\le C' \sum_{i \in [k]} \vrho_i(\vth; \vx) \Par{\abs{\frac{\dvw_i^3}{\vw_i^3}} + \frac{|\vh_i^\top(\vx - \vmu_i)|^3}{\sigma^6} + \frac{\norm{\vh_i}_2^3}{\sigma^3}} \\
&\le C' \Par{\frac 1 {\tau^3} + \frac 1 {\sigma^3}} + \frac{C'}{\sigma^6}\sum_{i \in [k]} \vrho_i(\vth; \vx) |\vh_i^\top(\vx - \vmu_i) |^3,
\end{aligned}
\end{equation}
using that $\vw \in [\frac \tau 2, 1]^k$ and $\norm{\dvw}_3^3 \le 1$, $\sum_{i \in [k]} \norm{\vh_i}_2^3 \le 1$. Also, the upper bound on $\ma$ in the definition of $\calR(\tau)$ implies every pair of means in $\vths$ have squared distance $\le \frac 5 2$, and the bound on $\norm{\vth - \vths}_2$ implies every $\vmu_i$ is within $\frac 1 4$ of a $\vmus_j$. Thus, if $\vx = \vmus_j + \sigma \vg$ for an independent $\vg \sim \calN(\0_d, \id_d)$,
\[|\vh_i^\top (\vx - \vmu_i)| \le |\vh_i^\top(\vmu_i - \vmus_j)| + \sigma|\vh_i^\top \vg| \le \norm{\vh_i}_2\Par{\sqrt{\frac 5 2} + \frac 1 4} + \sigma|\vh_i^\top \vg|.  \]
Plugging this back into \eqref{eq:third_order_simplify}, and averaging over empirical observations $\vxn$ induced by i.i.d.\ Gaussian draws $\vg_{[n]}$, we have for a universal constant $C''$ that
\begin{equation}\label{eq:reduce_to_gaussian_cube}\abs{\nabla^3 \ell_n(\vth; \vxn)[\vv, \vv, \vv]} \le C''\Par{\frac 1 {\tau^3} + \frac 1 {\sigma^3} + \frac 1 {\sigma^6}} + \frac{C''}{\sigma^3}\sum_{i \in [k]} \Par{\frac 1 n \sum_{j \in [n]} \abs{\vh_i^\top \vg_j}^3}. \end{equation}
To conclude, we claim that for i.i.d.\ draws $\vg_{[n]}$ from $\calN(\0_d, \id_d)$,
\begin{equation}\label{eq:gaussian_cubic_claim}\frac 1 n \sum_{j \in [n]} \abs{\vu^\top \vg_j}^3 \le C'''\end{equation}
for all unit vectors $\vu \in \R^d$ and a universal constant $C'''$,
with probability $\ge 1 - \delta$. Plugging in $\vu \gets \vh_i$ for each $i \in [k]$, using $\sum_{i \in [k]} \norm{\vh_i}_2^3 \le 1$, and combining with \eqref{eq:reduce_to_gaussian_cube}, completes the proof, where we notice that the $\sigma^{-3}$ term is dominated by $\max\{\sigma^{-6}, \tau^{-3}\}$ because $\tau < 1$.

Finally, to show \eqref{eq:gaussian_cubic_claim}, if $\mg$ is a random $n \times d$ matrix with i.i.d.\ entries $\sim \calN(0, 1)$, then \eqref{eq:gaussian_cubic_claim} states that the $2$-to-$3$ operator norm of $\mg$, denoted $\norm{\mg}_{2 \to 3}$, is $O(n^{\frac 1 3})$ with probability $\ge 1 - \delta$. By Chevet's inequality (Theorem 8.6.1, \cite{vershynin2018high}, with $T$, $S$ set to the unit $2$-norm and $\frac 3 2$-norm balls, $\mathrm{rad}(S) = \mathrm{rad}(T) = 1$, $w(T) = O(\sqrt{d})$, and $w(S) = O(n^{1/3})$) and because $\norm{\cdot}_{2 \to 3}$ is $1$-Lipschitz,
\[\norm{\mg}_{2 \to 3} = O\Par{n^{\frac 1 3} + \sqrt{d} + \sqrt{\log \frac 1 \delta}} = O\Par{n^{\frac 1 3}},\]
with probability $\ge 1 - \delta$,
where the last inequality used our assumed lower bound on $n$.
\end{proof}
We are now ready to prove Lemma~\ref{lem:gmm-regularity}.

\restategmmregularity*
\begin{proof}
Under the given bound on $r$ and a sufficiently large $C$, we have $r \le \frac \tau 8$, and hence under some permutation, the coordinates of $\vw$ are within $\frac \tau 2$ of the coordinates of $\vws$ for any $\vth = (\vw, \vmu_{[k]}) \in \calB$, because $\norm{\vth - \vths}_2 \le 4r$ by the triangle inequality and Proposition~\ref{prop:parameter_est}. Thus, $\min_{i \in [k]} \vw_i \ge \frac \tau 2$ follows because the good event in Proposition~\ref{prop:parameter_est} includes $\vws \in \calR(\tau)$. Also, under $\calR(\tau)$, applying a quadratic form in $\ve_i - \ve_j$ to $\ma^\top \ma \succeq \frac 3 4 \id_k$ implies the pairwise mean separation bound. Finally, the proof of Proposition~\ref{prop:parameter_est} left a free $\frac \delta 4$-failure event to exclude in  $\calE$. It therefore remains to establish that the stated curvature bounds on $V$ and $V_c$ hold, except with probability $\frac \delta 4$. 

In the rest of the proof, $\calE$ is the intersection of the good event in the proof of Proposition~\ref{prop:parameter_est}, with the good events in Lemmas~\ref{lem:gmm-sampling-error} and~\ref{lem:gmm-third-order-curvature}, each with failure probability $\delta \gets \frac \delta 8$.

We next establish strong convexity.
    By combining Corollary~\ref{cor:fi-lb-population} with Lemmas~\ref{lem:gmm-sampling-error} and~\ref{lem:gmm-third-order-curvature}, 
    \begin{equation*}
        \inf_{\vth \in \calB} \nabla^2\ell_n(\vth; \vxn) \succeq \Par{\lam_\star - \frac{\lam_\star}{4} - 4Kr}\Id_p \succeq \frac{\lam_\star}{2} \Id_p.
    \end{equation*}
where $p \defeq k(d+ 1)$, and the $\1_k$ direction in the $\vw$ coordinates is excluded. Recalling the form of $V_c$ \eqref{eq:gmm-conditional-potential},
it remains to account for the prior and conditioning on $c \in \calS_k$. Direct differentiation gives
\[
\begin{aligned}
\nabla^2V_{c}(\vth)[\vv,\vv]
&=
n\nabla^2\ell_n(\vth; \vxn)[\vv,\vv]
+d\sum_{i \in [k]}\|\vh_i\|_2^2
+\sum_{i \in [k]}\frac{\valpha_{c(i)}-1}{\vw_i^2}\dvw_i^2\\
&\ge
\frac{n\lam_\star}{2}\normtwo{\vv}^2
-\frac{4}{\tau^2}\|\dvw\|_2^2 \ge \frac{n\lam_\star}{4}\normtwo{\vv}^2,
\end{aligned}
\]
for $\vv = (\dvw, \vh_{[k]})\in \calT$.
For the marginal potential $V$ in \eqref{eq:gmm-marginal-potential}, let \(q_{\vth}(c) \defeq \frac{\exp(-V_c(\vth))}{\sum_{c' \in \calS_k} \exp(-V_{c'}(\vth))}.\) Then,
\[
\nabla^2V(\vth)
=
\mathbb E_{c \sim q_{\vth}}[\nabla^2V_{c}(\vth)]
-\operatorname{Cov}_{c \sim q_{\vth}}[\nabla V_{c}(\vth)],
\]
by a direct calculation.
Hence, it suffices to bound the second term. Observe that
\[\ip{\nabla V_c(\vth)}{\vv} = n\ip{\nabla \ell_n(\vth)}{\vv} + d\sum_{i \in [k]} \ip{\vmu_i}{\vh_i} - \sum_{i \in [k]} (\valpha_{c(i)} - 1)\frac{\dvw_i}{\vw_i},\]
where the first two terms are independent of $c$. Therefore, 
\begin{equation}
\label{eq:gmm-weight-prior-variance}
\vv^\top\Cov_{c \sim q_{\vth}}[\nabla V_{c}(\vth)]\vv
=
\Var_{c \sim q_{\vth}}
\left[\sum_{i \in [k]} 
\frac{\valpha_{c(i)}\dvw_i}{\vw_i}\right]\le
\frac{4kA^2}{\tau^2}\norm{\dvw}_2^2,
\end{equation}
where the last inequality used $\valpha \in [a, A]^k$ and $\vw \in [\frac \tau 2, 1]^k$.
Consequently, we have 
\[
\nabla^2V(\vth) \succeq \Par{\frac{n\lam_\star}{4}
-\frac{4kA^2}{\tau^2}
}\Id_p \succeq \frac{n\lam_\star}{8} \id_p.
\]
The last inequality used that $kA^2 \le \frac 1 {\tau^2}$ by definition, and hence our bounds imply $n \ge \frac{16kA^2}{\tau^2\lam_\star}$.
Comparing to our definition of $\lam = \frac{n\lam_\star}{8}$ concludes the strong convexity claims on $V$ and $V_c$.

We conclude by proving smoothness of $V_c$. Dropping the nonnegative variance term from \eqref{eq:neg_log_likelihood_hessian} gives, for every $\vx\in\R^d$,
\[
\nabla^2\ell(\vth; \vx)[\vv,\vv]
\le
\sum_{i\in[k]}\vrho_i(\vth;\vx)
\Par{
    \frac{\dvw_i^2}{\vw_i^2}
    +\frac{\normtwo{\vh_i}^2}{\sig^2}
}.
\]
Since $0\le\vrho_i(\vth,\vx)\le1$ and
$\vw_i\ge \frac \tau 2$, averaging over the observations yields
\[
n\nabla^2\ell_n(\vth; \vxn)[\vv,\vv]
\le
\frac{4n}{\tau^2}\normtwo{\dvw}^2
+
\frac{n}{\sig^2}\sum_{i\in[k]}\normtwo{\vh_i}^2.
\]
Differentiating the prior terms, we obtain
\begin{equation}
    \label{eq:gmm-weight-prior-ub}
\nabla^2V_{c}(\vth)[\vv,\vv]
=
n\nabla^2\ell_n(\vth; \vxn)[\vv,\vv]
+d\sum_{i\in[k]}\normtwo{\vh_i}^2
+\sum_{i\in[k]}(\valpha_{c(i)}-1)
\frac{\dvw_i^2}{\vw_i^2}.
\end{equation}
Finally, applying the ranges of $\valpha$ and $\vw$ again gives
\begin{equation}
\label{eq:prior-hessian-weight}
\sum_{i\in[k]}(\valpha_{c(i)}-1)
\frac{\dvw_i^2}{\vw_i^2}
\le 
\frac{4A\normtwo{\dvw}^2}{\tau^2} \le \frac{4n\norm{\dvw}_2^2}{\tau^2}. 
\end{equation}
Combining these bounds with $\norm{\dvw}_2^2 + \sum_{i \in [k]} \norm{\vh_i}_2^2 = 1$ shows that our choice of $L$ is valid.
\end{proof}

\subsection{Well-conditioned sampling from a Euclidean ball}\label{app:ball-rgo}

In this section, we prove the following helper result on sampling well-conditioned densities from a Euclidean ball, used to approximately implement Line~\ref{line:theta_draw} of Algorithm~\ref{alg:gmm-localized}.

\restateballwc*

Our algorithm is an
implementation of the Euclidean \emph{proximal sampler} of \cite{LeeST21}, and leverages its analysis in \cite{ChenCSW22}.\footnote{Proposition~\ref{prop:ball_wc} could plausibly be proven by using Lemma~\ref{lem:ball_rgo} and modifications of \cite{LeeST21} and its recent improvement in \cite{LiuC26}. However, those works do not formally handle well-conditioned functions defined only on a convex set, instead requiring it to be defined over $\R^d$. To keep our exposition self-contained, we give a direct proof.} Before stating our algorithm, we require the following implementation of a \emph{restricted Gaussian oracle} (cf.\ Definition 1, \cite{LeeST21}) for Euclidean balls.

\begin{lemma}\label{lem:ball_rgo}
Let $(\bvx, \vm) \in (\R^d)^2$ and $(r, h) \in \R^2_{> 0}$, and let $\calX \defeq \{\vx \in \R^d: \norm{\vx - \bvx}_2 \le r\}$. There is an algorithm $\BG(\bvx, r, \vm, h)$ that samples from the density of $\calN(\vm, h \id_d)$ restricted to $\calX$, in $N$ iterations each requiring $O(d)$ time, where $N$ is a geometric random variable with mean $\le 2$.
\end{lemma}
\begin{proof}
Every point in $\calX$ can be written uniquely as $\bvx + \rho\vv$ for some unit vector $\vv \in \R^d$ and $\rho \in [0, r]$. Our strategy is to first sample the distance $\rho$ and then sample $\vv \mid \rho$.

To sample $\rho$, let $\chi^2_d(\lam)$ denote the noncentral $\chi^2$ distribution corresponding to the law of $\norm{\vu + \vxi}_2^2$ for $\vxi \sim \calN(\0_d, \id_d)$ and $\lam \defeq \norm{\vu}_2^2$, which depends on $\vu$ only through $\lam$, by rotational invariance of $\vxi$. We next claim that an unrestricted sample $\vg \sim \calN(\vm, \vh \id_d)$ satisfies
\[S \sim \chi^2_d\Par{\lam},\text{ where }  S \defeq \frac{\norm{\vg - \bvx}_2^2}{h},\; \lam \defeq \frac{\norm{\vm - \bvx}_2^2}{h}.\]
To see why, we can equivalently write 
\[\frac{\vg - \bvx}{\sqrt h} = \frac{\vg - \vm}{\sqrt h} + \frac{\vm - \bvx}{\sqrt{h}},\]
which matches our definition of $\chi^2_d(\lam)$ with $\vu \gets \frac{\vm - \bvx}{\sqrt{h}}$. Note that
\[S = \frac{\rho^2}{h},\text{ where } \rho = \norm{\vg - \bvx}_2.\]
Thus, we wish to sample $S \sim \chi^2_d(\lam)$, conditioned on $S \le \frac{r^2}{h}$, which maps to $\rho \le r$. This is a one-dimensional sampling problem, which takes $O(1)$ time in our computational model.

Next, to sample $\vv \mid \rho$, observe that any $\vx = \bvx + \rho\vv$ with $\norm{\vv}_2 = 1$ has
\[\norm{\vx - \vm}_2^2 = \norm{\rho\vv - (\vm - \bvx)}_2^2 = \rho^2 + \norm{\vm - \bvx}_2^2 - 2\rho\ip{\vv}{\vm - \bvx}.\]
Therefore, the density of $\calN(\vm, h\id_d)$ restricted to $\vx$ in the shell of radius $\rho$ around $\bvx$ is
\[\propto \exp\Par{-\frac{\norm{\vx - \vm}_2^2}{2h}} \propto \exp\Par{\frac \rho h\ip{\vm - \bvx}{\vv}}.\]
In other words, it is a exponential distribution on the unit sphere. This is the von Mises-Fisher distribution, and runtime claim follows from \cite{Wood94, Power26}.
\end{proof}

To prove Proposition~\ref{prop:ball_wc}, we analyze the following algorithm.

\begin{algorithm}[H]
\DontPrintSemicolon
\caption{$\BPS(\bvx, r, V, T)$}
\label{alg:ball-prox}
\KwIn{Ball center $\bvx \in \R^d$, radius $r>0$, step count $T \in \N$}
$\calX\gets \{\vx \in \R^d: \norm{\vx - \bvx}_2 \le r\}$\;
$\hvx \gets $ point in $\calX$ with $V(\hvx) \le \min_{\vx \in \calX} V(\vx) + \frac 1 {\kappa}$\tcp*{See Lemma~\ref{lem:approx_wc_mode}.}\label{line:approx_mode}
$h \gets \frac 1 {Ld}$\;
$\vx_0 \gets \BG(\bvx, r, \hvx - \frac 1 {L} \nabla V(\hvx), \frac 1 L)$\;\label{line:init_rgo}
\For{$t=0,\ldots,T-1$}{
$\vy \sim \calN(\vx_t, h\id_d)$\;\label{line:forwards}
$\hvx \gets $ point in $\calX$ with $V(\hvx) + \frac{1}{2h}\norm{\hvx - \vy}_2^2 \le \min_{\vx \in \calX} V(\vx) + \frac 1 {2h} \norm{\vx - \vy}_2^2 + \frac 1 {200}$\;\tcp*{See Lemma~\ref{lem:approx_wc_mode}.}\label{line:approx_prox_mode}
$\vm \gets \vy - h\nabla V(\hvx)$\;
$\vw \gets \BG(\bvx, r, \vm, h)$, $U \sim \Unif([0, 1])$\;
\While{$U > \exp\Par{-V(\vw) + V(\hvx) + \ip{\nabla V(\hvx)}{\vw - \hvx}}$}{\label{line:check_rejections}
$\vw \sim \BG(\bvx, r, \vm, h)$, $U \sim \Unif([0, 1])$\;
}\label{line:reject_end}
$\vx_{t + 1} \gets \vw$\;\label{line:backwards_end}
}
\textbf{Return: }$\vx_T$
\end{algorithm}

Algorithm~\ref{alg:ball-prox} implements Algorithm 1 in \cite{LeeST21} (with $g \gets V$), which requires a \emph{forwards step} and a \emph{backwards step} corresponding to conditional draws from the joint measure on $(\vx, \vy)$ that is
\begin{equation}\label{eq:joint_rgo}\propto \exp\Par{-V(\vx) - \frac 1 {2h}\norm{\vx - \vy}_2^2}.\end{equation}
The forwards draw in Line~\ref{line:forwards}, from $\Law(\vy \mid \vx) = \calN(\vx, h \id_d)$, is exact. The remaining work is to show that the rejection sampling scheme in Lines~\ref{line:approx_prox_mode} to~\ref{line:backwards_end} correctly implement the backwards step, and to bound the cost. 
We next show that Lines~\ref{line:approx_mode} and~\ref{line:approx_prox_mode} can be efficiently implemented.

\begin{lemma}\label{lem:approx_wc_mode}
In the setting of Proposition~\ref{prop:ball_wc},
Line~\ref{line:approx_mode} requires $T_1$ queries to $\nabla V$ and $O(dT_1)$ additional time, and any execution of Line~\ref{line:approx_prox_mode} requires $T_2$ queries to $\nabla V$ and $O(dT_2)$ additional time, for
\[T_1 = O(\kappa \log(\kappa(1 + Lr^2))),\quad T_2 = O\Par{\log(1 + Lr^2)}.\]
\end{lemma}
\begin{proof}
Both results follow from Theorem 10.29, \cite{Beck17}, which shows that optimizing a $\kappa$-well-conditioned, $L$-smooth function over a ball of radius $r$ to additive error $\eps$ takes $O(\kappa (1 + \log \frac{Lr^2}{\eps}))$ gradient queries, via projected gradient descent. Each step of Theorem 10.29, \cite{Beck17} uses one gradient query, and one projection to the ball in $O(d)$ time. This gives the complexity for Line~\ref{line:approx_mode}.

The complexity of Line~\ref{line:approx_prox_mode} follows because $L + \frac 1 h = (1 + O(\frac 1 d)) \cdot (\mu + \frac 1 h)$. Thus, the contraction of the first step offsets the initial $L + \frac 1 h = L(d + 1)$ smoothness, and no $d$ factor appears.
\end{proof}

We also provide a warmness guarantee on our initial iterate $\vx_0$.

\begin{lemma}\label{lem:warmness_rgo}
In the setting of Proposition~\ref{prop:ball_wc}, Line~\ref{line:init_rgo} satisfies $\KL(\Law(\vx_0) \| \pi) \le 1 + \frac d 2 \log \kappa$.
\end{lemma}
\begin{proof}
Throughout the proof, let $\vx^\star \defeq \arg\min_{\vx \in \calX} V(\vx)$, and let $q_{\vx}$ denote the law of $\calN(\vx - \frac 1 L \nabla V(\vx), \frac 1 L)$ restricted to $\calX$, so that $\vx_0 \sim q_{\hvx}$. We first claim that
\begin{equation}\label{eq:qbound}q_{\vx^\star}(\vx) \le \kappa^{\frac d 2}\pi(\vx), \text{ for all } \vx \in \calX.\end{equation}
To see this, let for all $t \ge 0$ define 
\[V_t(\vx) \defeq V(\vx^\star) + \ip{\nabla V(\vx^\star)}{\vx - \vx^\star} + \frac t 2 \norm{\vx - \vx^\star}_2^2. \]
Then strong convexity and smoothness imply $V_\mu \le V \le V_L$ pointwise on $\calX$. Further, 
\[V_L\Par{\vx^\star + \sqrt{\frac 1 \kappa} (\vx - \vx^\star)} \le V_\mu\Par{\vx},\]
because all terms are equal except the linear term with $\ip{\nabla V(\vx^\star)}{\vx - \vx^\star} \ge 0$ by first-order optimality. We therefore conclude that \eqref{eq:qbound} follows from a change of variables:
\[q_{\vx^\star}(\vx) = \frac{\exp\Par{-V_L(\vx)}}{\int_{\calX} \exp\Par{-V_L(\vx')} \dd \vx'} \le \kappa^{\frac d 2} \cdot \frac{\exp\Par{-V(\vx)}}{\int_{\calX} \exp\Par{-V_\mu(\vx')}\dd \vx'} \le \kappa^{\frac d 2} \pi(\vx).\]
A direct expansion of the definition of KL divergence then implies
\[\KL\Par{q_{\hvx} \| \pi} \le \KL\Par{q_{\hvx} \| q_{\vx^\star}} + \frac d 2 \log \kappa.\]
To bound $\KL(q_{\hvx} \| q_{\vx^\star})$, define
\[\psi(\vv) \defeq \log\Par{\int_{\calX} \exp\Par{\ip{\vv}{\vx} - \frac L 2 \norm{\vx}_2^2} \dd \vx}.\]
Also, by definition, $\psi(\vm_{\hvx})$ for $L\hvx - \nabla V(\hvx)$ is the log-normalizing constant to $q_{\hvx}$ and $\psi(\vm_{\vx^\star})$ for $\vm_{\vx^\star} \defeq L\vx^\star - \nabla V(\vx^\star)$ is the log-normalizing constant to $q_{\vx^\star}$. Also, Lemma 6 of \cite{GopiLLST23} shows that $\psi$ is $\frac 1 L$-smooth. Direct applications of the exponential family calculus of Fact~\ref{fact:cgf} now give
\begin{align*}\KL\Par{q_{\hvx} \| q_{\vx^\star}} &= \psi\Par{\vm_{\vx^\star}} - \psi\Par{\vm_{\hvx}} - \ip{\nabla \psi\Par{\vm_{\hvx}}}{\vm_{\vx^\star} - \vm_{\hvx}} \\
&\le \frac L 2 \norm{\Par{\hvx - \frac 1 L\nabla V(\hvx)} - \Par{\vx^\star - \frac 1 L \nabla V(\vx^\star)}}_2^2
\end{align*}
see e.g., \eqref{eq:kl-breg} for the first equality.
The conclusion now follows from
\begin{align*}
\KL\Par{q_{\hvx} \| q_{\vx^\star}} &\le \frac L 2 \norm{\Par{\hvx - \frac 1 L\nabla V(\hvx)} - \Par{\vx^\star - \frac 1 L \nabla V(\vx^\star)}}_2^2 \\
&\le \frac L 2 \norm{\hvx - \vx^\star}_2^2 \le \kappa \cdot \frac 1 {\kappa} \le 1.
\end{align*}
The second inequality used the co-coercivity of the gradient (see e.g., Theorem 5.8, \cite{Beck17}), and the third used our error criterion on $\hvx$ and strong convexity of $V$.
\end{proof}

Finally, we analyze correctness and efficiency of our backwards step.

\begin{lemma}\label{lem:backwards}
Lines~\ref{line:approx_prox_mode} to~\ref{line:backwards_end} of Algorithm~\ref{alg:ball-prox} return $\vw$ whose law is
\[\propto \exp\Par{-V(\vw) - \frac 1 {2h}\norm{\vw - \vy}_2^2} \ind_{\vw \in \calX}.\]
Moreover, each loop of Lines~\ref{line:check_rejections} to~\ref{line:reject_end} terminates with probability $\ge \frac 1 3$.
\end{lemma}
\begin{proof}
Throughout the proof, denote for simplicity $F(\vw) \defeq V(\vw) + \frac 1 {2h}\norm{\vw - \vy}_2^2$.
Also, note that the rejection sampling probability on Line~\ref{line:check_rejections} is valid, because $-V(\vw)+V(\hvx) + \ip{\nabla V(\hvx)}{\vw - \hvx} \le 0$ by convexity. We therefore have that the law of $\vw$ is
\begin{align*}\propto \exp\Par{-\frac{1}{2h}\norm{\vw - \vm}_2^2}\ind_{\vw \in \calX} \cdot \exp\Par{-V(\vw) + V(\hvx) + \ip{\nabla V(\hvx)}{\vw - \hvx}} \\
\propto \exp\Par{-V(\vw) - \frac 1 {2h}\norm{\vw - \vy + h\nabla V(\hvx)}_2^2 + \ip{\nabla V(\hvx)}{\vw }} \ind_{\vw \in \calX} \propto \exp(-F(\vw))\ind_{\vw \in \calX}.
\end{align*}
Next, we compute the acceptance probability of each step. Let $\vp$ denote the Euclidean projection of $\vm = \vy - h\nabla V(\hvx)$ onto $\calX$. The key observation is that for $\vx^\star \defeq \arg\min_{\vw \in \calX} F(\vw)$, first-order optimality implies that $\vx^\star$ is the Euclidean projection of $\vy - h\nabla V(\vx^\star)$ onto $\calX$. We thus have
\begin{equation}\label{eq:approx_proj}
\begin{aligned}
\norm{\vp - \hvx}_2 &\le \norm{\vp - \vx^\star}_2 + \norm{\hvx - \vx^\star}_2 \\
&\le \norm{h\nabla V(\hvx) - h\nabla V(\vx^\star)}_2 + \norm{\hvx - \vx^\star}_2 \\
&\le (1 + Lh)\norm{\hvx - \vx^\star}_2 \le (1 + Lh) \cdot \sqrt{\frac{2}{\mu + \frac 1 h} \cdot \frac 1 {200}} \le \frac 1 {5\sqrt{L}},
\end{aligned}
\end{equation}
where the second line used non-expansiveness of Euclidean projection, and the third used smoothness and strong convexity of $V$ and our definition of $\hvx$ as satisfying $F(\hvx) - F(\vx^\star) \le \frac 1 {200}$. 
We also claim that for $\vw \sim q$, the law of $\BG(\bvx, r, \vm, h)$,
\begin{equation}\label{eq:intbyparts}
\E\Brack{\norm{\vw - \vp}_2^2} \le dh.
\end{equation}
This follows from adding the optimality condition $\ip{\vp - \vw}{\vp - \vm} \le 0$ for all $\vw \in \calX$, and
\[\E\Brack{\ip{\vp - \vw}{\vm - \vw}} = dh - h \int_{\partial \calX} \ip{\vw - \vp}{\vn(\vw)} q(\vw) \dd s(\vw) \le dh. \]
The above expression used integration by parts, 
where $\partial \calX$ is the boundary of the sphere, $\dd s(\vw)$ is the corresponding boundary measure, and $\vn(\vw)$ is the normal vector, so that $\ip{\vw - \vp}{\vn(\vw)} \ge 0$ for all $\vp \in \calX$. Finally, combining \eqref{eq:approx_proj} and \eqref{eq:intbyparts}
we have
\[\E\Brack{\norm{\vw - \hvx}_2^2} \le 2\Par{\frac 1 {25 L} + dh} \le \frac{52}{25L}.\]
The conclusion follows from Jensen's inequality and smoothness:
\begin{align*}
\E\Brack{\exp\Par{-V(\vw) + V(\hvx) + \ip{\nabla V(\hvx)}{\vw - \hvx}}} &\ge \exp\Par{\E\Brack{-V(\vw) + V(\hvx) + \ip{\nabla V(\hvx)}{\vw - \hvx}} } \\
&\ge \exp\Par{\E\Brack{-\frac L 2 \norm{\vw - \hvx}_2^2 }} \ge \exp\Par{-\frac{26}{25}} \ge \frac 1 3.
\end{align*}
\end{proof}

\begin{proof}[Proof of Proposition~\ref{prop:ball_wc}]
We use Algorithm~\ref{alg:ball-prox} with $T \gets O(\kappa d \log(\frac{d\kappa}{\xi}))$ for an appropriate constant, implemented with early stopping. We first discuss correctness without early stopping. Because Line~\ref{line:forwards} implements the forwards conditional draw from \eqref{eq:joint_rgo}, and 
Lemma~\ref{lem:backwards} shows that Lines~\ref{line:approx_prox_mode} to~\ref{line:backwards_end} implement the backwards draw, each iteration is one step of the Euclidean proximal sampler (Algorithm 1, \cite{LeeST21}). Thus, Lemma~\ref{lem:warmness_rgo} and Theorem 3 of \cite{ChenCSW22} show that $T$ iterations of Algorithm~\ref{alg:ball-prox} suffice to sample from $\pi$ up to KL error $\frac{\xi^2} 8$, which implies TV error $\frac \xi 2$.

We next discuss the runtime. The only randomness in our runtime comes from the calls to $\BG$ (see Lemma~\ref{lem:ball_rgo}) and the loop in Lines~\ref{line:check_rejections} to~\ref{line:reject_end}. Both of the randomized iteration counts are geometric random variables with constant mean (see Lemmas~\ref{lem:ball_rgo} and~\ref{lem:backwards}). Thus, over the course of $T$ iterations, a Chernoff bound shows that with probability $\ge 1 - \frac \xi 2$, the number of total loops for both subroutines will be within a constant factor of their expectation. We therefore early stop the algorithm if either runtime budget is exceeded, incurring an additional $\frac \xi 2$ in the TV error.

Finally, the cost of our (early stopped) algorithm is $O(T)$ times the expected cost of a call to $\BG$, plus the cost of implementing Line~\ref{line:approx_mode} once and Line~\ref{line:approx_prox_mode} $T$ times. The former cost is simply $O(dT)$ by Lemma~\ref{lem:ball_rgo}, and the latter cost is bounded by Lemma~\ref{lem:approx_wc_mode}.
\end{proof}
\section{Helper Results for Section~\ref{sec:mlr}}
\label{app:curvature_molr}

In this section, we prove the estimation guarantee (Proposition~\ref{prop:molr-parameter-est}) and regularity conditions (Lemma~\ref{lem:molr-regularity}) used in Section~\ref{sec:mlr}. We also prove helper guarantees used in analyzing the small-noise regime in Section~\ref{ssec:mlr_noise}. These three sets of results are given in Appendices~\ref{ssec:molr-posterior-concentration},~\ref{ssec:molr-FI-bound}, and~\ref{ssec:molr-low-noise} respectively.

Because the setup of this section is almost identical to Appendix~\ref{app:curvature}, with the means $\vmu_{[k]} \in (\R^d)^k$ under Model~\ref{model:gmm} replaced with regression coefficients $\vbeta_{[k]} \in (\R^d)^k$ under Model~\ref{model:molr}, we repurpose much of the notation. In particular, we reuse $\Theta$, $\calT$, and $\calR(\tau)$ from Appendix~\ref{ssec:gmm-posterior-concentration}, replacing $\vmu_{[k]}$ by $\vbeta_{[k]}$. The conditional likelihood in this section is as in \eqref{eq:mlr_likelihood}, defining $\md \defeq \{\vxn, y_{[n]}\}$:
\[ p_{\vth}(y\mid\vx) \defeq\sum_{i\in[k]}\vw_i\varphi_\sig(y-\vbeta_i^\top\vx), \qquad L_{\vth}(\vD)\defeq\prod_{j\in[n]}p_{\vth}(y_j\mid\vx_j), \] We also again let $p_{\vth}(\vx, y)$ denote the overall likelihood of a feature-label pair, and write
\begin{align*}
\ell(\vth;\vx,y)&=-\log p_{\vth}(y\mid\vx), \quad \ell_n(\vth;\vD)=\frac1n\sum_{j\in[n]}\ell(\vth;\vx_j,y_j),\quad
\calI(\vth)=\bbE_{(\vx, y) \sim p_{\vth}}\Brack{ \nabla^2\ell(\vth;\vx, y)}.
\end{align*}
The corresponding marginal and conditional potentials in \eqref{eq:mlr-marginal-potential} and \eqref{eq:mlr-conditional-potential} are
\begin{align*}
V(\vth) &=n\ell_n(\vth;\vD) +\frac d2\sum_{i\in[k]}\normtwo{\vbeta_i}^2 -\log Z_{\valpha}(\vw),\\
V_c(\vth) &=n\ell_n(\vth;\vD) +\frac d2\sum_{i\in[k]}\normtwo{\vbeta_i}^2 -\sum_{i\in[k]}(\alpha_{c(i)}-1)\log\vw_i,
\end{align*}
where $Z_{\valpha}(\vw)= \sum_{c\in\calS_k}\prod_{i\in[k]}\vw_i^{\alpha_{c(i)}-1}$.
Other than $\ell_n$, the terms agree with Appendix~\ref{app:curvature}. 

\subsection{Parameter recovery}
\label{ssec:molr-posterior-concentration}

We prove Proposition~\ref{prop:molr-parameter-est} by adapting Algorithm~5 of~\cite{CMPC21}. Throughout, we use $\calR(\tau)$ and the population moments $\mm_r(\vth)$ defined in \eqref{eq:moment-identity} from Appendix~\ref{app:curvature}, with $\vmu_i$ replaced by $\vbeta_i$. Since the prior is unchanged, Lemma~\ref{lem:prior-concentration} and the bounds~\eqref{eq:prior_good_event} and~\eqref{eq:mean_bound} apply here as well. 

\restatemolrparameterest*
\begin{proof}
Our strategy is to first show the claim for a constant failure probability $\delta$, and then to apply a routine geometric aggregation to boost the failure probability. This is because the sample complexity of our learner derived from \cite{YCS16, CMPC21} is stated as having a $\poly(\frac 1 \delta)$ dependence: we believe that the arguments of \cite{YCS16, CMPC21} may be directly strengthened to improve this to $\polylog(\frac 1 \delta)$, but we instead present a black-box reduction for simplicity. For convenience, the unboosted variant of the learner is presented as $\LearnMLRB$ (Algorithm~\ref{alg:learnMLR}).

Let $\bvth$ be the output of Algorithm~\ref{alg:learnMLR} run with $\eta \defeq \min\{\frac r 3, \frac{c_0}{\sqrt k}\}$ and failure tolerance $ \frac \delta 4$, for a sufficiently small universal constant $c_0 > 0$.
We first define a good event. By Lemma~\ref{lem:prior-concentration}, $\bbP[\vths\in\calR(\tau)]\ge1-\frac \delta 2$. Our good event is the intersection of $\vths \in \calR(\tau)$ and the success event specified in Theorem 4 of \cite{CMPC21}, applied with $\delta \gets \frac \delta 2$.

First, observe that $\vths \in \calR(\tau)$ shows that 
the parameter bounds required by~\cite{CMPC21} satisfy
\begin{equation}\label{eq:param_mlr}
p_{\min}=\vws_{\min}\ge\tau,\quad
s=\lambda_k(\mm_2(\vths))\ge\frac{3\tau}{4},\quad
B^2=\max_{i \in [k]}\{\normtwo{\vbetas_i}^2+\sigma^2\}\le\frac54+\sigma^2.
\end{equation}
We substitute these bounds into equations~(49a) and~(49c) of~\cite{CMPC21}. Using $(d+k^2)\tau^2\le2d$, our choice of $\eps$, and enlarging the logarithmic factors to $O(\log(\frac k \delta)\log^3(n))$, the sample requirement in~\eqref{eq:molr-model-estimation-samples} suffices to guarantee accuracy $\epsilon$ with total conditional failure probability at most $\frac \delta 2$, as specified in Theorem 4 of~\cite{CMPC21}: defining
\[\widetilde{\ma} \defeq \Brack{\widetilde{\vbeta}_{c(1)} | \cdots | \widetilde{\vbeta}_{c(k)}},\quad \ma^\star \defeq \Brack{\vbetas_{1} | \cdots | \vbetas_{k}},\]
we have by Theorem 4 of \cite{CMPC21} and Lemma 4 of \cite{YCS16} respectively that
\[
\norm{\widetilde{\ma}-\ma^\star}_{\rm F}\le C\sqrt{k}\epsilon,\quad
\max_{i\in[k]}|\widehat\lambda_{c(i)}-\lambda_i|\le C\epsilon,
\]
for a universal constant $C > 0$,
where $\lambda_i=(\vws_i)^{-\half}\ge1$.

Since $\lambda_i\ge1$ and $\widehat\lambda_i\ge\half$, it follows that $\normtwo{\widetilde{\vw}-\vws}\le 16C\sqrt{k}\epsilon$ after transforming $\widetilde{\vw}$ by $c$:
\[\max_{i \in [k]}\abs{\widetilde{\vw}_{c(i)} - \vws_i} = \max_{i \in [k]} \abs{\widehat{\lambda}_{c(i)}^{-2} - \lambda_i^{-2}} \le 16C\eps,\]
because the maximum derivative of $x^{-2}$ on $[\half, \infty)$ is $16$.

Thus, because projections to sets containing $\vws$ cannot increase distances to it,
\begin{equation}\label{eq:good_batch}
\min_{\vth' \in \Orb(\bvth)}\normtwo{\vth'-\vths}
\le \Par{ \normtwo{\{\bar{\vw}_{c(i)}\}_{i \in [k]}-\vws}^2+\norm{\widetilde{\ma}-\ma^\star}_{\rm F}^2}^{\half}
\le 17C\sqrt{k}\epsilon\le\eta \le \frac r 3.
\end{equation}
The disjointness argument is then the same as in Appendix~\ref{ssec:gmm-posterior-concentration}.

We now bound the runtime. Computing $\widehat{\mm}_2$ takes $O(nd^2)$ operations, and its eigendecomposition takes $O(d^3)$ operations. Computing $\widehat \mw^\top\widehat \mw$ and the projected observations takes $O(dk^2+ndk)$ operations. Each summand defining $\widehat \mt$ has $k^3$ entries, so forming $\widehat \mt$ takes $O(nk^3)$ operations. By Remark~2 of~\cite{YCS16}, their Algorithm~2 takes $O(k^4LN)$ operations. Finally, recovering the coefficients takes $O(dk^2)$ operations, and projecting the weights by sorting takes $O(k\log k)$ operations.

Since $k\le d$ and the sample-size requirement implies $n\ge d$,
the total runtime is
\[
O\Par{
nd^2+d^3+ndk+nk^3+dk^2+k^4LN+k\log k}=
O\Par{
n(d^2+k^3)
+k^6\log\frac{k}{\tau r}
}.
\]
The second term does not dominate at our stated sample complexity $n$.

We now explain how to boost the confidence at a $\log\frac 1 \delta$ overhead in $n$. We run Algorithm~\ref{alg:learnMLR} over $B \defeq \Theta(\log\frac 1 \delta)$ disjoint batches of samples under Model~\ref{model:molr}, preserving independence. Conditional on $\vths \in \calR(\tau)$, a Chernoff bound shows that with probability $\ge 1 - \frac \delta 4$, more than half of the batches will have the event \eqref{eq:good_batch}. We define the final good event $\calE$ to be any subset of the intersection of $\vths \in \calR(\tau)$ and a successful Chernoff bound, with probability $1 - \delta \le 1 - \frac{3\delta}4$, leaving room for an additional event as in Proposition~\ref{prop:parameter_est}.
Under the good event $\calE$, the claimed recovery guarantee now follows from standard geometric aggregation (e.g., Propositions 8 and 9, \cite{HsuS16}).
\end{proof}

\SetKw{KwReturn}{return}
\begin{algorithm}[ht]
\DontPrintSemicolon
\caption{$\LearnMLRB(\vxn, y_{[n]}, k, \tau, \eta, \delta)$
(adapted from Algorithm~5 of~\cite{CMPC21})}
\label{alg:learnMLR}
\KwIn{Dataset $\{\vxn,y_{[n]}\} \in (\R^d \times \R)^n$;
number of components $k \in \N$, minimum weight threshold $\tau\in(0,\frac 1 k]$, accuracy parameter
$\eta > 0$, failure probability
$\delta\in(0,\half)$}
\KwOut{Estimated parameters $\bar{\vth}$}
$(\epsilon, L, N) \gets (\frac{\eta}{17C\sqrt{ k}}, \lceil Ck^2 \log \frac{4k}{\delta} \rceil, \lceil C\log(\frac{k}{\tau\epsilon})\rceil)$\;
\tcp*{See the proof of Proposition~\ref{prop:molr-parameter-est} for the choice of $C$.}
$(I_1, I_2) \gets $ partition of $n$ into index subsets of size $m \defeq \frac n 2$\;
$\widehat{\mm}_2\gets
\frac 1 {2|I_1|}\sum_{j\in I_1}
y_j^2(\vx_j\vx_j^\top-\Id_d)$\;
$\{\widehat{s}_{[k]}, \widehat{\vu}_{[k]}\} \gets $ top-$k$ eigenvalues and eigenvectors of $\widehat{\mm}_2$\;
\If{$\widehat s_k<\frac\tau 2$}{
\KwReturn $(\frac 1 k\mathbf1_k,\0_d,\ldots,\0_d)$\;
}
 $\widehat \muu \gets [\widehat{\vu}_1|\cdots|\widehat{\vu}_k]$\;
$\widehat \ms \gets \diag\{[\widehat s_1,\ldots,\widehat s_k]\}$\;
$\widehat \mw \gets \widehat \muu\widehat \ms^{-1/2}$\;
$\vz_j\gets\widehat \mw^\top\vx_j$ for all $j\in I_2$\;
$\widehat \mt\gets
\frac 1 {6|I_2|}\sum_{j\in I_2}y_j^3
(\vz_j^{\otimes3}
-\operatorname{Sym}(\vz_j\otimes
(\widehat \mw^\top\widehat \mw)))$\tcp*{See \eqref{eq:sym_def}.}
Run Algorithm~2 of~\cite{YCS16} on $\widehat \mt$
with parameters $(L,N)$, obtaining
$\{\widehat\lambda_{[k]},\widehat{\vv}_{[k]}\}$, terminating the algorithm and returning $(\frac 1 k \1_k, \0_d, \ldots, \0_d)$ if it fails\;
$(\widetilde{\vw}_i, \widetilde{\vbeta}_i) \gets(\widehat\lambda_i^{-2}, \widehat\lambda_i\widehat \muu\widehat \ms^{1/2}\widehat{\vv}_i)$ 
for all $i\in[k]$\;
$\bar{\vw} \gets \arg\min_{\vw \in \Delta^k: \min_{i \in [k]} \vw_i \ge \frac \tau 2} \norm{\widetilde{\vw} - \vw}_2$\;
\KwReturn $\bar{\vth} \defeq (\bar{\vw},\widetilde{\vbeta}_{[k]})$\;
\end{algorithm}

\begin{remark}\label{rem:learnmlr_params}
Consistently with Algorithm~\ref{alg:learnMLR}, when we call $\LearnMLR$ as a subroutine, we specify its inputs as $(\vxn, \yn, k, \tau, \eta, \delta)$, with the intention that its outputs $\bar{\vth} = (\bar{\vw}, \bar{\vbeta}_{[k]})$ satisfy the guarantee of Proposition~\ref{prop:molr-parameter-est}, i.e., that with probability $\ge 1 - \delta$ over Model~\ref{model:molr} and $\LearnMLR$,
\[\min_{\vth' \in \Orb(\bvth)} \norm{\bvth - \vths} \le \eta.\]
\end{remark}

\subsection{Curvature bounds}
\label{ssec:molr-FI-bound}
\label{ssec:molr-param-perturb}

We next prove the curvature bounds in Lemma~\ref{lem:molr-regularity}, by following 
the Hessian decomposition in~\eqref{eq:gmm-hessian-decomposition}.
As in Corollary~\ref{cor:fi-lb-population}, we begin by bounding the population-level Fisher information term.

To set up our bound, we define modified test statistics for the linear regression setting, analogously to \eqref{eq:fv}. For $r\in\{2,3\}$, let $\mh_r$ denote the polynomials
in~\eqref{eq:denoised_moment} with $\sigma^2 \gets 1$,
and define 
\begin{equation}\label{eq:mf_def}\mf_r(\vx,y)\defeq \frac 1 {r!}y^r\mh_r(\vx).\end{equation}
Lemma 1, \cite{YCS16} then gives the linear regression analog of the Hermite identities \eqref{eq:moment-identity}:
\begin{equation}\label{eq:molr-moment-identity}
\bbE_{(\vx, y) \sim p_{\vth}}\Brack{\mf_r(\vx, y)}=\mm_r(\vth).
\end{equation}
In the following proof, we define the analog to \eqref{eq:fv},
\[f_{\vv}(\vx, y) \defeq \ip{\mt_2(\vv)}{\mf_2(\vx, y)} + \ip{\mt_3(\vv)}{\mf_3(\vx, y)}.\]

\begin{corollary}
\label{cor:molr-fi-lb}
For $\tau \in [0, 1]$, $\sigma \ge 0$, let $\lam_\star \defeq \frac{c\tau^2}{(1 + \sigma^2)^3}$ for a universal constant $c > 0$. Then for every $\vths\in\calR(\tau)$, \[ \bbE_{(\vx, y) \sim p_{\vths}}\Brack{\nabla^2\ell(\vths;\vx,y)} =\calI(\vths)\succeq \lam_\star\Id. \]
\end{corollary}
\begin{proof}
Our strategy is again to use the Cram\'er-Rao lower bound \eqref{eq:fi_lb_test_func}. 
Defining the directional derivatives $\mt_r$ as before in \eqref{eq:mtr_def}, Lemma~\ref{lem:gmm-test-derivative} carries through verbatim.

It remains to bound the variance of test statistics, analogously to Lemma~\ref{lem:gmm-test-variance}.
For $r\in\{2,3\}$ and a fixed symmetric order-$r$ tensor $\muu$, define
\[G(\vx)=\ip{\muu}{\mh_r(\vx)}.\] 
Conditional on $(\vx, y)$ arising from component $i \in [k]$, performing a Gaussian change of mean gives 
\begin{align*}
    \bbE[\exp(ty)G(\vx)^2\mid i] &= \E_{\vx \sim \calN(\0_d, \id_d), \eps \sim \calN(0, \sigma^2)}\Brack{\exp\Par{t\vx^\top\vbetas_i + t\eps}G(\vx)^2} \\
    &=\exp\Par{\frac{t^2}{2}\Par{\norm{\vbetas_i}_2^2 + \sigma^2}} \E_{\vz \sim \calN(t\vbetas_i, \Id_d)}\Brack{G(\vz)^2}.
\end{align*} 
Applying Lemma~\ref{lem:hermite-second-moment} to the right-hand side gives
\[\E\Brack{\ip{\muu}{\mf_r(\vx, y)}^2 \mid i} = \frac{(2r)!}{(r!)^2} \sum_{j = 0}^r \binom{r}{j}^2\Par{\frac{\norm{\vbetas_i}_2^2 + \sigma^2}{2}}^j \normF{\muu[\vbetas_i^{\otimes (r - j)}, \cdot^{\otimes j}]}^2,\]
and comparing coefficients of $t^{2r}$ between the above two displays then yields
\begin{equation}
\label{eq:molr-moment-second}
\bbE_{(\vx, y) \sim p_{\vths}}\Brack{\ip{\muu}{\mf_r(\vx,y)}^2} \le C_r(1+\sigma^2)^r\normF{\muu}^2,
\end{equation}
for $\vths \in \calR(\tau)$, using \eqref{eq:param_mlr}.
This provides an analogous bound to Lemma~\ref{lem:gmm-test-variance} up to a constant factor, and the rest of the proof proceeds using Lemma~\ref{lem:test-function-information} as before.
\end{proof}
We next state a set of good deterministic events used in our finite-sample proofs.

\begin{lemma}
\label{lem:molr-observation-concentration}
Fix $\vths\in\calR(\tau)$, $\delta\in(0,\frac 1 2)$, and $p\in\{3,6\}$. There is a universal constant $C>0$ such that, if $n\ge C(d+\log(\frac 1 \delta))^{p/2}$, then under Model~\ref{model:molr}, defining 
\[\eps_j \defeq y_j - \vx_j^\top \vbetas_{\iota^\star_j}\text{ for all } j \in [n],\]
the following sets of conditions hold simutaneously with probability $1- \delta$: for all $j \in [n]$,
\begin{equation}
    \normtwo{\vx_j} \le C\sqrt{d+\log \frac n \delta}, \quad |\varepsilon_j|
\le C\sigma\sqrt{\log \frac n \delta}, \quad |y_j|
\le C\sqrt{(1+\sigma^2)\log\frac n \delta},\label{eq:data-noise-norm-control}
\end{equation}
and
\begin{equation}\label{eq:2top_bounds}
\sup_{\normtwo{\vu}=1}\frac1n \sum_{j\in[n]}|\vu^\top\vx_j|^p\le C, \quad \frac1n\sum_{j\in[n]}|y_j|^p \le C(1+\sigma^2)^{\frac p 2}, \quad \normop{\frac 1 n\sum_{j\in[n]}\vx_j\vx_j^\top}\le C.
\end{equation}
\end{lemma}
\begin{proof}
Since $\vths\in\calR(\tau)$, we have $\max_{i \in [k]}\normtwo{\vbetas_i}^2\le\frac 54$. Conditional on the component labels, the responses are thus independent centered Gaussians with $\Var(y_j\mid\iota_j^\star)\le \frac 54+\sigma^2$. Also, $\vx_j\sim\calN(\0_d,\Id_d)$ and $\varepsilon_j\sim\calN(0,\sigma^2)$. Thus, Gaussian concentration (Proposition 2.5.2 and Theorem 3.1.1, \cite{vershynin2018high}) on each sample $j \in [n]$ and a union bound gives~\eqref{eq:data-noise-norm-control} with failure probability $\frac \delta 3$.

We move on to \eqref{eq:2top_bounds}. Let $\mg$ be the matrix with rows $\vx_j^\top$. The same application of Chevet's inequality as in Lemma~\ref{lem:gmm-third-order-curvature} gives for $p \in \{3, 6\}$, with probability at least $1-\frac \delta 3$, \[ \norm{\mg}_{2\to p} \le C\Par{n^{\frac 1 p}+\sqrt d+\sqrt{\log\frac 3 \delta}} \le Cn^{\frac 1 p}. \]
Thus $\sup_{\normtwo{\vu}=1}\frac 1 n\sum_j|\vu^\top\vx_j|^p\le C$. Conditioned on this event, H\"older's inequality gives
\[
\normop{\frac1n\sum_{j\in[n]}\vx_j\vx_j^\top}
=\sup_{\normtwo{\vu}=1}\frac1n
\sum_{j\in[n]}|\vu^\top\vx_j|^2
\le
\Par{\sup_{\normtwo{\vu}=1}\frac1n
\sum_{j\in[n]}|\vu^\top\vx_j|^p}^{\frac 2 p}
\le C.
\]
Finally, let $\vy \defeq \{y_j\}_{j \in [n]} \in \R^n$. Conditioned on the component labels, $\bbE\norm{\vy}_p \le C\sqrt{1+\sigma^2}\,n^{\frac 1 p}$ by Jensen's inequality and standard Gaussian moment bounds (Proposition 2.5.2, \cite{vershynin2018high}).
As a function of the underlying standard Gaussian vector, this norm is $\sqrt{5/4+\sigma^2}$-Lipschitz, so the same concentration argument as in Lemma~\ref{lem:gmm-third-order-curvature} gives, with probability at least $1-\frac \delta 3$,
\[
\norm{\vy}_p
\le C\sqrt{1+\sigma^2}
\Par{n^{\frac 1 p}+\sqrt{\log \frac 3 \delta}}
\le C\sqrt{1+\sigma^2}\,n^{\frac 1 p},
\]
where the last inequality uses the assumed lower bound on $n$ and adjusted $C$ as necessary.
\end{proof}

Our next step is to bound the finite-sample error, i.e., the second term in \eqref{eq:gmm-hessian-decomposition}.

\begin{lemma}
\label{lem:molr-errors}
Let $\delta \in (0, \half)$. If $\vths \in \calR(\tau)$ and, defining $\lam_\star$ as in Corollary~\ref{cor:molr-fi-lb}, \[n\ge\frac{C}{\lam_\star^2}\Par{\frac 1 {\tau^2} + \frac d {\sigma^2} + \frac d {\sigma^4}}^2\log^4\Par{\frac{nk}{\delta \lam_\star}}\log\Par{\frac{dk}{\delta}},\]
for a universal constant $C > 0$, then
\[\Pr_{\md \sim p_{\vths}^{\otimes n}}\Brack{\normop{\nabla^2\ell_n(\vths;\vD)-\calI(\vths)}\le\frac{\lam_\star}{4}} \ge 1 - \delta.\]
\end{lemma}
\begin{proof}
The proof is largely the same as Lemma~\ref{lem:gmm-sampling-error}, except we cannot directly call the matrix Bernstein inequality in Lemma~\ref{lem:matrix-bernstein}, because the log-likelihood Hessian under Model~\ref{model:molr} contains a product of Gaussians, whose square is not subexponential. We instead directly define a high-probability event where draws under Model~\ref{model:molr} are bounded, and then apply Lemma~\ref{lem:matrix-bernstein}.

More concretely, let $\vv=(\dvw,\vh_{[k]})\in\calT$. Then repeating the calculations in Lemma~\ref{lem:gmm-score-hessian} gives
\[\nabla\ell(\vth;\vx,y)[\vv]=-\bbE_{i \sim \Cat(\vrho(\vth; \vx, y))}[\va_i],\] 
where \begin{equation}\label{eq:molr-a} \rho_i(\vth; \vx, y) \defeq \frac{\vw_i\varphi_\sig(y-\vbeta_i^\top\vx)}{p_\vth(y\mid\vx)}, \quad \va_i \defeq \frac{\dvw_i}{\vw_i}+\frac{(y-\vbeta_i^\top\vx)\vx^\top\vh_i}{\sigma^2},\text{ for all } i \in [k].\end{equation}
Note that our definition of $\va_i$ is the analog of taking $t \gets 0$ in \eqref{eq:abdef}.
Another derivative yields
\begin{equation}
\label{eq:molr-derivatives}
\nabla^2\ell(\vth;\vx,y)[\vv,\vv]
=\bbE_{i \sim \Cat(\vrho(\vth; \vx, y))}[\vb_i]-\Var_{i \sim \Cat(\vrho(\vth; \vx, y))}[\va_i],
\quad
\vb_i \defeq \frac{\dvw_i^2}{\vw_i^2}
+\frac{(\vx^\top\vh_i)^2}{\sigma^2}.
\end{equation}
Notably, the Hessian contains a variance of a product of Gaussians, which is not compatible with Lemma~\ref{lem:matrix-bernstein}. We instead condition throughout on a good event $\calE$ that controls the Hessians.

We now define $\calE$. Let $\calE_1$ be the good event \eqref{eq:data-noise-norm-control} invoked with failure probability $\half(\frac{\delta \lam_\star}{n})^2 \le \frac \delta 4$. Let $\calE_2$ denote the event:
\[\max_{\substack{i \in [k] \\ j \in [n]}} \abs{\vx_j^\top(\vbetas_{\iota_j^\star} - \vbetas_i)} \le C\sqrt{\log\Par{\frac{nk}{\delta\lam_\star}}}.\]
By a Gaussian tail bound, under $\vths \in \calR(\tau)$, we have that $\calE_2$ occurs except with probability $\half(\frac{\delta \lam_\star}{n})^2$. Therefore, letting $\calE \defeq \calE_1 \cap \calE_2$, we have that $\Pr[\calE] \ge 1 - (\frac{\delta \lam_\star}{n})^2\ge 1 - \frac \delta 2$. Moreover, all events in $\calE$ are defined sample-wise, so conditioning preserves independence among samples. Finally, on $\calE$,
\begin{equation}\label{eq:error_bound}
\max_{i \in [k]} \abs{y_j - \vx_j^\top \vbetas_i}^2 \le C\Par{1 + \sigma^2}\log\Par{\frac{nk}{\delta\lam_\star}} \text{ for all } j \in [n],
\end{equation}
which follows by combining the second event in \eqref{eq:data-noise-norm-control} with $\calE_2$.

Next we bound the empirical Hessians 
$\mh_j \defeq \nabla^2\ell(\vths;\vx_j,y_j)$ under $\calE$. Using $\vw_i^\star \ge \tau$, $\Var_{i\sim\Cat(\vrho)}[\va_i] \le \E_{i \sim \Cat(\vrho)}[\va_i^2]$, and the form of \eqref{eq:molr-derivatives}, we have conditional on $\calE$ that
\begin{align*}\max_{j \in [n]} \normop{\mh_j} &\le C'\Par{\frac 1 {\tau^2} + \frac{d + \log \frac{nk}{\delta\lam_\star}}{\sigma^2} + \frac{(1 + \sigma^2)\log\Par{\frac{nk}{\delta\lam_\star}}\Par{d + \log\Par{\frac{nk}{\delta\lam_\star}}}}{\sigma^4}} \\
&\le M \defeq C''\Par{\frac 1 {\tau^2} + \frac d {\sigma^2} + \frac{d}{\sigma^4}}\log^2\Par{\frac{nk}{\delta\lam_\star}}, \end{align*}
for universal constants $C', C''$.
Also, since $\bbE[\mh_j]=\calI(\vths)$, the Cauchy-Schwarz inequality and standard Gaussian moment bounds applied to \eqref{eq:molr-derivatives} gives
\[
\normop{\bbE[\mh_j \mid \calE]-\calI(\vths)}
\le
\frac 1 {\Pr[\calE]}\Par{\bbE\normop{\mh_j}^2\,
(1 - \bbP[\calE])}^{\half}
\le C\Par{\frac 1 \tau + \frac d {\sigma^2}}^2
\Par{\frac{\delta \lam_\star}{n}}
\le\frac{\lam_\star}{8}.
\]
Finally, let $\my_j \defeq \mh_j - \E[\mh_j \mid \calE]$, so that under $\calE$, $\normop{\my_j} \le 2M$ by Jensen's inequality. This verifies Lemma~\ref{lem:matrix-bernstein} with $R \gets 2M$, $p \le 2dk$, so with probability
at least $1-\frac \delta 2$,
\[
\normop{\frac1n\sum_{j\in[n]}\mh_j -\bbE[\mh_j \mid \calE]}
\le CM\sqrt{\frac{\log \frac {2dk} \delta}{n}}
\le\frac{\lam_\star}{8},
\]
adjusting $C$ appropriately.
Under this event and $\calE$,
\[
\normop{\nabla^2\ell_n(\vths;\vD)-\calI(\vths)}
\le
\normop{\frac1n\sum_{j\in[n]}\mh_j-\bbE[\mh_j \mid \calE]}
+\normop{\bbE[\mh_j \mid \calE]-\calI(\vths)}
\le\frac{\lam_\star}{4}.
\]
The failure probability follows by taking a union bound.
\end{proof}

We next bound the Lipschitz constant of the Hessian, so that following the integral argument in \eqref{eq:hess_integral}, \eqref{eq:hess_control}, we can bound the third term in \eqref{eq:gmm-hessian-decomposition}.

\begin{lemma}
\label{lem:molr-third-order-curvature}
Let $\delta, \tau \in (0, \half)^2$ and $\vths \in \calR(\tau)$. If 
$n\ge C(d+\log\frac 1 \delta)^3$ for a universal constant $C > 0$, then with probability $1-\delta$ over $\md \sim p_{\vths}^{\otimes n}$, \[\sup_{\vth: \norm{\vth - \vths}_2 \le \frac \tau 2}\normop{\nabla^3\ell_n(\vth;\vD)}\le C\Par{\frac 1 {\tau^3} + \frac 1 {\sigma^6}}=:K.\]
\end{lemma}
\begin{proof}
We follow the proof of Lemma~\ref{lem:gmm-third-order-curvature}. The key difference is that the component score $\va_i$ in \eqref{eq:molr-a} now contains a regression term $(y - \vbeta_i^\top \vx)(\vx^\top \vh_i)$, so bounding its cube requires the empirical sixth-moment estimates in Lemma~\ref{lem:molr-observation-concentration} in place of \eqref{eq:gaussian_cubic_claim}.

To proceed, fix $\vth = (\vw, \vbeta_{[k]})$ with $\norm{\vth - \vths}_2 \le \frac \tau 2$, and a unit vector $\vv = (\dvw, \vh_{[k]}) \in \calT$. Let $\vrho \defeq \vrho(\vth; \vx, y)$, and define $\va_i$, $\vb_i$ as in \eqref{eq:molr-a}, \eqref{eq:molr-derivatives} with $\bar{a} \defeq \E_{i \sim \Cat(\vrho)}[\va_i]$.

Now, performing the same calculations leading to \eqref{eq:neg-log-likelihood-tensor3} shows that
\[\nabla^3\ell (\vth; \vx, y)[\vv,\vv,\vv] = -2\E_{i \sim \Cat(\vrho)}\Brack{\frac{\dvw_i^3}{\vw_i^3}} + 3\Cov_{i\sim \Cat(\vrho)}[\va_i, \vb_i] - \bbE_{i \sim \Cat(\vrho)}[(\va_i - \bara)^3].\]
Since $\min_{i \in [k]} \vw_i \ge \frac \tau 2$, substituting the expressions in \eqref{eq:molr-a}, \eqref{eq:molr-derivatives} yields
\[
\abs{\nabla^3\ell_n(\vth;\vD)[\vv,\vv,\vv]}
\le \frac{C}{\tau^3}
+\frac{C}{n\sigma^6}\sum_{\substack{i\in[k] \\j\in[n]}}
|y_j-\vbeta_i^\top\vx_j|^3|\vx_j^\top\vh_i|^3
+\frac{C}{n\sigma^3}\sum_{\substack{i\in[k] \\j\in[n]}}
|\vx_j^\top\vh_i|^3.
\]
On the event of Lemma~\ref{lem:molr-observation-concentration}, the
Cauchy-Schwarz inequality gives
\begin{align*}
\frac1n\sum_{j\in[n]}
|y_j-\vbeta_i^\top\vx_j|^3|\vx_j^\top\vh_i|^3
&\le
\Par{\frac1n\sum_{j\in[n]}
|y_j-\vbeta_i^\top\vx_j|^6}^{\half}
\Par{\frac1n\sum_{j\in[n]}
|\vx_j^\top\vh_i|^6}^{\half}\\
&\le C(1+\sigma^2)^{\frac 3 2}\normtwo{\vh_i}^3,
\end{align*}
adjusting $C$ appropriately. We also have by
H\"older's inequality that
\[\frac 1 n \sum_{j \in [n]}|\vx_j^\top\vh_i|^3\le \Par{\frac 1 n \sum_{j \in [n]} |\vx_j^\top \vh_i|^6}^{\half} \le C\normtwo{\vh_i}^3.\]
Combining the above three displays with $\sum_{i \in [k]} \norm{\vh_i}_2^3 \le 1$ now yields the final bound, upon simplifying terms with the fact that $\tau \in (0, 1)$, and adjusting $C$ appropriately.
\end{proof}

Finally, we put together the pieces to prove Lemma~\ref{lem:molr-regularity}.

\restatemolrregularity*
\begin{proof}
The proof is identical to the proof of Lemma~\ref{lem:gmm-regularity}, where we replace the uses of Corollary~\ref{cor:fi-lb-population} and Lemmas~\ref{lem:gmm-sampling-error},~\ref{lem:gmm-third-order-curvature}, with Corollary~\ref{cor:molr-fi-lb} and Lemmas~\ref{lem:molr-errors},~\ref{lem:molr-third-order-curvature} and adjust the sample size requirement accordingly. The only other difference is the smoothness bound: by the form of $V_c$ in \eqref{eq:mlr-conditional-potential}, we repeat the steps in Lemma~\ref{lem:gmm-regularity} combined with the regularity assumptions in Lemma~\ref{lem:molr-observation-concentration} to obtain
\[\nabla^2 V_c(\vth)[\vv, \vv] \le \Par{\frac{8n}{\tau^2}\norm{\dvw}_2^2 + \Par{d + \frac{Cn}{\sigma^2}} \norm{\vh_{[k]}}_2^2} \le L,\]
for any unit vector $\vv = (\dvw, \vh_{[k]}) \in \calT$.
\end{proof}
\subsection{Posterior sampling with small noise} \label{ssec:molr-low-noise}

Here, we prove Proposition~\ref{prop:molr-low-noise}, our solution to Problem~\ref{problem:molr} in the low-noise regime. Our algorithm proceeds in two parts. The first is Algorithm~\ref{alg:molr-low-noise-preprocess}, which freezes a large fraction of ``obvious'' labels, and uses them to refine parameter estimates. Its guarantees are proven in Lemma~\ref{lem:molr-low-noise-preprocessing}.

\SetKw{KwReturn}{return}
\begin{algorithm}[ht]
\DontPrintSemicolon
\caption{$\PreprocessMLR(\md, k,\tau,\delta)$}
\label{alg:molr-low-noise-preprocess}
\KwIn{Dataset $\md = (\vxn, \yn) \in (\R^d)^n \times \R^n$, 
number of components $k\in \N$,
minimum weight threshold $\tau\in(0,\frac 1 k]$,
failure probability $\delta\in(0,\half)$}
\KwOut{Estimated parameters and frozen labels $(\bvth, F, \widehat{\iota}_F)$}
$(\Lambda, g, R)\gets (C\log \frac n \delta, \frac{c\tau^3}{k^2\Lambda^3}, c\min\{\frac{g}{\sqrt{\Lambda}},\sqrt{\frac{g}{d + \Lambda}}\})$\;\tcp*{See the proof of Lemma~\ref{lem:molr-low-noise-preprocessing} for the choices of $c$, $C$.}
$(m, I_1, I_2) \gets (\lceil nk^2g\rceil, [m], [n]\setminus I_1)$\;
$(\widehat{\vw},\widehat{\vbeta}_{[k]})
\gets\LearnMLR(\vx_{I_1},y_{I_1},k,\tau,\frac R {100},\frac {\delta} {C})$\;\tcp*{See Remark~\ref{rem:learnmlr_params}.}\label{line:learnmlr_initial}
$F\gets\{j\in I_2:
\min_{i\ne\ell}|\vx_j^\top(\widehat{\vbeta}_i-
\widehat{\vbeta}_\ell)|\ge g\}$\;\label{line:frozen}
$\widehat\iota_j\gets \arg\min_{i\in[k]}
|y_j-\vx_j^\top\widehat{\vbeta}_i|$
for all $j\in F$\;
\For{$i\in[k]$}{
$F_i\gets\{j\in F:\widehat\iota_j=i\}$
and $\mm_i\gets\sum_{j\in F_i}\vx_j\vx_j^\top$\;
\If{$\mm_i \textup{ is singular}$}{
\KwReturn $(\0_{k + kd}, \emptyset, \emptyset)$\;
}
$\bar{\vbeta}_i\gets\mm_i^{-1}\sum_{j\in F_i}\vx_jy_j$\;\label{line:ols_fixed}
}
\KwReturn $((\widehat{\vw},\bar{\vbeta}_{[k]}),
F,\widehat\iota_F)$\;
\end{algorithm}

\begin{lemma}
\label{lem:molr-low-noise-preprocessing}
In the setting of Proposition~\ref{prop:molr-low-noise}, there is an event $\calE'$ that occurs with
probability $\ge 1-\delta$ over the randomness of
Model~\ref{model:molr} and
Algorithm~\ref{alg:molr-low-noise-preprocess}.
On $\calE'$, $\vths \in \calR(\tau)$, \eqref{eq:data-noise-norm-control} and \eqref{eq:2top_bounds} hold with $p = 3$, and Algorithm~\ref{alg:molr-low-noise-preprocess} returns
$(\bar{\vth},F,\widehat\iota_F)$ such that, after a common permutation of $[k]$ in Model~\ref{model:molr},
\begin{equation}
\label{eq:molr-low-noise-anchors}
\begin{aligned}
\widehat\iota_j=\iota_j^\star\text{ for all } j \in F,\quad
\quad |[n] \setminus F|\le\frac{n\tau}{C},\quad \normop{\sum_{j \in [n]\setminus F} \vx_j\vx_j^\top} \le \frac{n\tau}{C\Lambda},
\end{aligned}
\end{equation}
for a universal constant $C > 0$, and
\begin{equation}\label{eq:molr-low-noise-anchors-2}
|F_i| \ge \frac{n\tau}{4},\quad \mm_i \succeq \frac{n\tau}{4}\id_d,\text{ for all } i \in [k].
\end{equation}
Moreover, $\bar{\vth} = (\bar{\vw}, \bar{\vbeta}_{[k]})$ satisfies 
\begin{equation}
\label{eq:molr-low-noise-estimate}
\normtwo{\bar{\vw}-\vws}^2
+\frac1{\sigma^2}\sum_{i \in [k]}
\normtwo{\bar{\vbeta}_i-\vbetas_i}^2
\le \frac{R^2}{100}.
\end{equation}
\end{lemma}

\begin{proof}
By Lemma~\ref{lem:prior-concentration} and the choice of $\tau$ in Proposition~\ref{prop:molr-low-noise}, we have $\vths \in \calR(\tau)$ except with probability $\frac{\delta}{8}$. Moreover, Lemma~\ref{lem:molr-observation-concentration} gives \eqref{eq:data-noise-norm-control} and \eqref{eq:2top_bounds} with $p = 3$, except with probability $\frac \delta 8$. Finally, by Proposition~\ref{prop:molr-parameter-est}, the outputs $\hvth \defeq (\widehat{\vw}, \widehat{\vbeta}_{[k]})$ of Line~\ref{line:learnmlr_initial} satisfy 
\[\norm{\hvth - \vths}_2 \le \frac R {100},\]
(up to a common permutation of $[k]$), except with probability $\frac \delta 8$. 
Working under the intersection of these events incurs a failure probability of $\frac{3\delta}{8}$.

We next establish correctness of the frozen labels $F$. Since $\hvth$ is independent of the observations with indices in $I_2$, conditional on $\hvth$ and $\vths$, we have
\[\vx_j^\top(\hvbeta_i - \vbetas_i) \sim \calN\Par{0, \norms{\hvbeta_i - \vbetas_i}_2^2}, \text{ for all } i \in [k],\; j \in I_2.\]
Thus, by a standard Gaussian tail bound (Proposition 2.1.2, \cite{vershynin2018high}), we have
\[\max_{i \in [k], j \in I_2} \abs{\vx_j^\top(\hvbeta_i - \vbetas_i)} \le O\Par{R\sqrt{\Lambda}},\]
except with probability $\frac \delta 8$, where $\Lambda = O(\log \frac n \delta)$ from Algorithm~\ref{alg:molr-low-noise-preprocess}.
Combined with \eqref{eq:data-noise-norm-control}, for every $j \in I_2$, letting $\iota^\star_j$ denote the true component generating $(\vx_j, y_j)$ under Model~\ref{model:molr},
\[\abs{y_j - \vx_j^\top \hvbeta_{\iota^\star_j}} \le \abs{\eps_j} + \abs{\vx_j^\top(\hvbeta_{\iota^\star_j} - \vbetas_{\iota^\star_j})} = O\Par{(\sigma + R)\sqrt{\Lambda}} \le \frac g 4.\]
Combined with our rule in Line~\ref{line:frozen}, the triangle inequality shows that any $j \in F$ uniquely satisfies the above inequality with respect to a component. Therefore, $\iota^\star_j = \widehat{\iota}_j$ for all $j \in F$.

Next, let $U \defeq [n] \setminus F$ be the unfrozen labels. By the definition of $\calR(\tau)$ (applied to the test vector $\ve_i - \ve_\ell$), we have for all distinct pairs $(i, \ell) \in [k] \times [k]$ that
\[\norm{\hvbeta_i - \hvbeta_\ell}_2 \ge \norm{\vbetas_i - \vbetas_\ell}_2 - \frac{2R}{100} \ge \sqrt{\frac 3 2} - \frac{2R}{100} \ge \half.\]
For each $j \in I_2$, Gaussian anti-concentration and a union bound over all $\le \frac{k^2} 2$ label pairs shows
\[\Pr\Brack{j \not\in F} \le \sum_{1 \le i < \ell \le k} \Pr\Brack{\abs{\vx_j^\top(\hvbeta_i - \hvbeta_\ell)} < g} \le k^2 g.\]
Since $nk^2 g = \Omega(\log \frac 1 \delta)$ by our assumptions, a Chernoff bound gives
\[|U| \le m + |I_2 \setminus F| = O(nk^2 g),\]
except with probability $\frac \delta 8$,
which proves the second bound in \eqref{eq:molr-low-noise-anchors} by taking $C$ large enough. The last bound in \eqref{eq:molr-low-noise-anchors} follows from \eqref{eq:2top_bounds} and H\"older's inequality:
\begin{align*}
\normop{\sum_{j \in U} \vx_j\vx_j^\top} \le |U|^{\frac 1 3} \sup_{\norm{\vu}_2 = 1}\Par{\sum_{j \in [n]} |\vu^\top \vx_j|^3}^{\frac 2 3} = O(n(k^2 g)^{\frac 1 3}) \le \frac{n\tau}{C\Lambda},
\end{align*}
again by using our choice of $g$ and taking $c$ small enough.

Next, we prove \eqref{eq:molr-low-noise-anchors-2}. For all $i \in [k]$, let
\[I^\star_{2,i} \defeq \Brace{j \in I_2: \iota^\star_j = i}\]
denote the sample indices in $I_2$ with true component $i$. By a Chernoff bound, $\vw^\star_i \ge \tau$, and our choice of $n$, we have that $|I_{2,i}^\star| \ge \frac{3n\tau}{4}$ for all $i \in [k]$, except with probability $\frac \delta 8$. By Gaussian covariance bounds, e.g., Theorem 4.6.1, \cite{vershynin2018high}, we then have
\[\sum_{j \in I^\star_{2,i}} \vx_j\vx_j^\top \succeq \frac{n\tau}{2}\id_d,\text{ for all } i \in [k],\]
except with probability $\frac \delta 8$.
Combined with our bounds in \eqref{eq:molr-low-noise-anchors}, \eqref{eq:molr-low-noise-anchors-2} follows: for all $i \in [k]$,
\begin{align*}
|F_i| \ge |I^\star_{2,i}| - |U| \ge \frac{n\tau}{4},\quad
\mm_i \succeq \sum_{j \in I^\star_{2,i}}\vx_j\vx_j^\top - \sum_{j \in U} \vx_j\vx_j^\top\succeq \frac{n\tau}{4}\id_d.
\end{align*}

It remains to establish~\eqref{eq:molr-low-noise-estimate}. By the formula on Line~\ref{line:ols_fixed},
\[\bar{\vbeta}_i - \vbetas_i = \mm_i^{-1} \sum_{j \in F_i} \vx_j \eps_j.\]
Further, conditional on $\vths$, the observations in $I_1$, the randomness of $\LearnMLR$, and $\{\vx_j, \iota^\star_j\}_{j \in I_2}$, the sets $F \cap I^\star_{2, i}$ are fixed, and the $\{\eps_j\}_{j \in I_2}$ are i.i.d.\ $\sim \calN(0, \sigma^2)$. Thus, 
\[\Par{\sum_{j \in F \cap I^\star_{2, i}} \vx_j\vx_j^\top}^{-1}\Par{\sum_{j \in F \cap I^\star_{2, i}} \vx_j y_j} \sim \calN\Par{\vbeta_i^\star, \sigma^2\Par{\sum_{j \in F \cap I^\star_{2, i}} \vx_j\vx_j^\top}^{-1}},\]
whenever $\sum_{j \in F \cap I^\star_{2,i}}\vx_j\vx_j^\top$ is nonsingular,
where we use that $y_j = \vx_j^\top \vbeta_i^\star + \eps_j$ for $j \in I^\star_{2, i}$. By standard $\chi^2$ concentration bounds (e.g., Lemma 1, \cite{LaurentM00}), and intersecting with our previous good events which give $F_i = F \cap I^\star_{2, i}$ and $\mm_i \defeq \sum_{j \in F_i} \vx_j\vx_j^\top \succeq \frac{n\tau}{4}\id_d$, we therefore have
\[\norm{\bar{\vbeta}_i - \vbetas_i}_2^2 = O\Par{\frac{\sigma^2(d + \Lambda)}{n\tau}},\]
for all $i \in [k]$, except with an additional failure probability of $\frac \delta 8$.
Together with $\normtwo{\bar{\vw}-\vws}\le \frac R {100}$,
this proves~\eqref{eq:molr-low-noise-estimate} using our choice of $n$:
\[\norm{\bar{\vw} - \vw^\star}_2^2 + \frac 1 {\sigma^2}\sum_{i \in [k]} \norm{\bar{\vbeta}_i - \vbetas_i}_2^2 \le \frac{R^2}{10^4} + O\Par{\frac{k(d + \Lambda)}{n\tau}} \le \frac{R^2}{100},\]
where we used that our choice of $R$ satisfies
\[R^{-2} = O\Par{\frac{k^4\Lambda^7}{\tau^6} + \frac{k^2\Lambda^3(d + \Lambda)}{\tau^3}}.\]
The total failure probability of all events is at most $\delta$, giving the claim.
\end{proof}

The key advantage of Lemma~\ref{lem:molr-low-noise-preprocessing} is that our parameter estimate is accurate even after rescaling the error in the $\vbeta$ coordinates by $\sigma^{-2}$. Accordingly, we define a rescaled $\ell_2$ norm on our parameter space $\Theta$ and tangent space $\calT$ (cf.\ \eqref{eq:param_space_def}): for $\vth = (\vw, \vbeta_{[k]}) \in \Theta$ and $\vv = (\dvw, \vh_{[k]}) \in \calT$, let
\[\norm{\vth}_\sigma^2\defeq\normtwo{\vw}^2 +\frac1{\sigma^2}\sum_i\normtwo{\vbeta_i}^2, \quad \norm{\vv}_\sigma^2 \defeq\normtwo{\dvw}^2 +\frac1{\sigma^2}\sum_i\normtwo{\vh_i}^2,\]
and for $R > 0$, let
\begin{equation}\label{eq:molr-low-noise-ball}\calB_\sigma(\vth, R) \defeq \Brace{\vth' \in \Theta: \norm{\vth - \vth'}_\sigma \le R}.\end{equation}
In particular, Lemma~\ref{lem:molr-low-noise-preprocessing} establishes that up to a common permutation, $\vths \in \calB_\sigma(\bvth, \frac R {10})$ under $\calE'$.

We next prove an analog of the curvature condition in Lemma~\ref{lem:molr-regularity}, after freezing the labels in $F$ obtained from Lemma~\ref{lem:molr-low-noise-preprocessing}. Let $(\bvth, F, \hiota_F)$ denote the output of Algorithm~\ref{alg:molr-low-noise-preprocess}, and let $U \defeq [n] \setminus F$ denote the unfrozen labels. For each candidate permutation $c \in \calS_k$, after restricting the labels $\iota_j \gets c(\hiota_j)$ for $j \in F$, the resulting conditional potential, analogous to \eqref{eq:mlr-conditional-potential}, is
\begin{align*}V_c^F(\vth)&\defeq
\sum_{j\in F}\Par{
\frac{(y_j-\vx_j^\top\vbeta_{\widehat\iota_j})^2}{2\sigma^2}
-\log\vw_{\widehat\iota_j}}
-\sum_{j\in U}\log p_\vth(y_j\mid\vx_j)\\
&+\frac d2\sum_{i \in [k]}\norm{\vbeta_i}_2^2
-\sum_{i \in [k]}(\valpha_{c(i)}-1)\log\vw_i,\end{align*}
because the mixture likelihood of each $j \in F$ is replaced by its component likelihood $\vw_{\hiota_j}\varphi_\sigma(y_j - \vx_j^\top \vbeta_{\hiota_j})$. The corresponding marginal potential, analogous to \eqref{eq:mlr-marginal-potential}, is thus
\[V^F(\vth) \defeq -\log\sum_{c\in\calS_k}\exp\Par{-V_c^F(\vth)}.\]

\begin{lemma}
\label{lem:molr-low-noise-curvature}
In the setting of Proposition~\ref{prop:molr-low-noise}, let $\lam \defeq \frac{n\tau} 8$ and $L \defeq \frac{Cn}{\tau^2}$ for a universal constant $C > 0$. Under the event $\calE'$ in Lemma~\ref{lem:molr-low-noise-preprocessing}, for every $\vth \in \calB_\sigma(\bvth, 3R)$, $c \in \calS_k$, and $\vv \in \calT$,
\begin{equation}\label{eq:molr-low-noise-curvature}
\begin{aligned}
\nabla^2V^F(\vth)[\vv,\vv]
&\ge\lam\norm{\vv}_\sigma^2, \quad \lam\norm{\vv}_\sigma^2\le\nabla^2V_c^F(\vth)[\vv,\vv]
\le L\norm{\vv}_\sigma^2.
\end{aligned}
\end{equation}
\end{lemma}
\begin{proof}
Throughout, we use the definitions of $\Lambda,R$ from
Algorithm~\ref{alg:molr-low-noise-preprocess}, fix $\vth \in \calB_\sigma(\bvth, 3R)$ and $\vv \defeq (\dvw, \vh_{[k]}) \in \calT$, and work under $\calE'$. Because $\vths \in \calR(\tau)$ and $R \le \frac \tau {100}$, we have under $\calE'$ that
\[\vw_i \ge \bar{\vw}_i - 3R \ge \vws_i - \frac{R}{10} - 3R \ge \frac \tau 2.\]
Next, for $j\in U$, let
\[r_{ji} \defeq \frac 1 \sigma(y_j-\vx_j^\top\vbeta_i),\quad 
\rho_{ji}\defeq \frac{\vw_i \exp\Par{-\half r_{ji}^2}}{
\sum_{\ell \in [k]} \vw_\ell \exp\Par{-\half r_{j\ell}^2}}.\]
Applying~\eqref{eq:molr-derivatives}, we compute a quadratic form in $\nabla^2 V^F_c$:
\begin{equation}
\label{eq:molr-low-noise-conditional-hessian}
\begin{aligned}
\nabla^2V_c^F(\vth)[\vv,\vv]
&=
\underbrace{
\sum_{i \in [k]}\Par{
|F_i|\frac{\dvw_i^2}{\vw_i^2}
+\frac{\vh_i^\top\mm_i\vh_i}{\sigma^2}}
}_{\defeq H_F}\\
&+
\underbrace{
\sum_{j\in U}\Par{
\bbE_{i\sim\Cat(\rho_j)}
\Brack{\frac{\dvw_i^2}{\vw_i^2}
+\frac{(\vx_j^\top\vh_i)^2}{\sigma^2}}
-\Var_{i\sim\Cat(\rho_j)}
\Brack{\frac{\dvw_i}{\vw_i}
+\frac{r_{ji}\vx_j^\top\vh_i}{\sigma}}}
}_{\defeq H_{U}}\\
&+
\underbrace{
d\sum_{i \in [k]}\normtwo{\vh_i}^2
+\sum_{i \in [k]}(\valpha_{c(i)}-1)\frac{\dvw_i^2}{\vw_i^2}
}_{H_{{\rm prior},c}}.
\end{aligned}
\end{equation}
Similarly, for $\nabla^2 V^F$, we have
\begin{equation}
\label{eq:molr-low-noise-marginal-hessian}
\nabla^2V^F(\vth)[\vv,\vv]
=
\bbE_c\Brack{\nabla^2V_c^F(\vth)[\vv,\vv]}
-\Var_c\Brack{
\sum_{i \in [k]}(\valpha_{c(i)}-1)\frac{\dvw_i}{\vw_i}},
\end{equation}
where the law of $c$ above is proportional to $\exp(-V_c^F(\vth))$.

We first bound each of the terms in \eqref{eq:molr-low-noise-conditional-hessian}, starting with $H_F$.
By applying~\eqref{eq:molr-low-noise-anchors-2},
\[
H_F
\ge\frac{n\tau}{4}\Par{
\sum_{i \in [k]}\frac{\dvw_i^2}{\vw_i^2}
+\frac1{\sigma^2}\sum_{i \in [k]}\normtwo{\vh_i}^2}.
\]

We next bound $H_U$.
Since its expectation terms are nonnegative, it suffices
to control the variance terms.
By~\eqref{eq:molr-low-noise-estimate}, \eqref{eq:molr-low-noise-ball}, and \eqref{eq:data-noise-norm-control} (all of which hold under $\calE'$), we first have for all $j \in U$ that
\[
\begin{aligned}
|r_{j\iota_j^\star}|
&\le \frac{|\varepsilon_j|}{\sigma}
+\frac{\normtwo{\vx_j}}{\sigma}
\normtwo{\vbeta_{\iota_j^\star}
-\vbetas_{\iota_j^\star}}\\
&\le \frac{|\varepsilon_j|}{\sigma}
+\frac{\normtwo{\vx_j}}{\sigma}\Par{
\normtwo{\vbeta_{\iota_j^\star}
-\bar{\vbeta}_{\iota_j^\star}}
+\normtwo{\bar{\vbeta}_{\iota_j^\star}
-\vbetas_{\iota_j^\star}}}\\
&\le \frac{|\varepsilon_j|}{\sigma}
+\Par{3R+\frac R{10}}\normtwo{\vx_j}\\
&\le \frac{|\varepsilon_j|}{\sigma}
+4R\normtwo{\vx_j}
\le C\sqrt{\Lambda}.
\end{aligned}
\]
The last bound uses $R = O(1/\sqrt{d+\Lambda})$.
By $\vw_{\iota_j^\star}\ge \frac \tau 2$ and $\vw_i\le1$, we thus have 
\[
\log\rho_{ji}
\le\log\Par{\frac 2 \tau}
+\frac{r_{j\iota_j^\star}^2-r_{ji}^2}{2},
\]
for all $j \in U$, $i \in [k]$, where we lower bounded the denominator of $\rho_{ji}$ using the true component $\ell = \iota^j_\star$.
Rearranging and using $\rho_{ji} \le 1$ and $-t\log t\le \frac 1 e$ for $t > 0$ gives
\begin{align*}
\rho_{ji}r_{ji}^2 
&\le \rho_{ji} \Par{r^2_{j\iota_j^\star} + 2\log\Par{\frac 2 \tau} - 2\log \rho_{ji}}\\
&\le r_{j\iota_j^\star}^2+2\log\Par{\frac 2 \tau}+ \frac 2 e
\le C\Lambda.
\end{align*}
Bounding the variance by the second moment therefore yields
\begin{align*}
\Var_{i\sim\Cat(\rho_j)}
\Brack{\frac{\dvw_i}{\vw_i}
+\frac{r_{ji}\vx_j^\top\vh_i}{\sigma}}
&\le
2\sum_{i \in [k]}\rho_{ji}\frac{\dvw_i^2}{\vw_i^2}
+\frac2{\sigma^2}\sum_{i \in [k]}
\rho_{ji}r_{ji}^2(\vx_j^\top\vh_i)^2\\
&\le
2\sum_{i \in [k]}\frac{\dvw_i^2}{\vw_i^2}
+\frac{2C\Lambda}{\sigma^2}
\sum_{i \in [k]}(\vx_j^\top\vh_i)^2.
\end{align*}
Summing over $j\in U$, we conclude that
\[
H_U \ge
-2|U|\sum_{i \in [k]}\frac{\dvw_i^2}{\vw_i^2}
-\frac{2C\Lambda}{\sigma^2}
\normop{\sum_{j\in U}\vx_j\vx_j^\top}
\sum_{i \in [k]}\normtwo{\vh_i}^2\ge -\frac{n\tau}{16}\Par{
\sum_{i \in [k]}\frac{\dvw_i^2}{\vw_i^2}
+\frac1{\sigma^2}\sum_{i \in [k]}\normtwo{\vh_i}^2},
\]
where the last step uses \eqref{eq:molr-low-noise-anchors}. 

Finally, since $\valpha \in [a, A]^k$, we have $H_{\textup{prior},c} \ge -\sum_{i \in [k]} \frac{\dvw_i^2}{\vw_i^2}$ for all $ c \in \calS_k$. Also, bounding the variance by the second moment gives
\[\Var_c\Brack{\sum_{i \in [k]}(\valpha_{c(i)}-1)\frac{\dvw_i}{\vw_i}} = \Var_c\Brack{\sum_{i \in [k]}\valpha_{c(i)}\frac{\dvw_i}{\vw_i}} \le kA^2\sum_{i\in[k]}\frac{\dvw_i^2}{\vw_i^2} ,\]
where the law of $c \in \calS_k$ is proportional to $\exp(-V^F_c(\vth))$. Thus,
\[
\bbE_c[H_{{\rm prior},c}]
-\Var_c\Brack{
\sum_{i \in [k]}(\alpha_{c(i)}-1)\frac{\dvw_i}{\vw_i}}\ge
-(1+kA^2)\sum_{i \in [k]}\frac{\dvw_i^2}{\vw_i^2}\ge
-\frac{n\tau}{16}\sum_{i \in [k]}\frac{\dvw_i^2}{\vw_i^2},
\]
where the last inequality uses
$n\tau\ge C(1+kA^2)$ for a sufficiently large constant $C$, as specified in Proposition~\ref{prop:molr-low-noise}. The same lower bound holds for $H_{{\rm prior},c}$ for each fixed $c \in \calS_k$.

Plugging these bounds into \eqref{eq:molr-low-noise-conditional-hessian} and \eqref{eq:molr-low-noise-marginal-hessian}, both
$\nabla^2V^F(\vth)[\vv,\vv]$ and
$\nabla^2V_c^F(\vth)[\vv,\vv]$ are at least
\[
\begin{aligned}
\frac{n\tau}{8}\sum_{i \in [k]}\frac{\dvw_i^2}{\vw_i^2}
+\frac{3n\tau}{16\sigma^2}\sum_{i \in [k]}\normtwo{\vh_i}^2
&\ge
\frac{n\tau}{8}\Par{
\normtwo{\dvw}^2
+\frac1{\sigma^2}\sum_{i \in [k]}\normtwo{\vh_i}^2}\ge \lam\norm{\vv}_\sigma^2,
\end{aligned}
\]
where we used $\vw_i\le1$ in the first inequality.
This proves both lower bounds in \eqref{eq:molr-low-noise-curvature}.

For the upper bound in \eqref{eq:molr-low-noise-curvature}, \eqref{eq:2top_bounds} gives $\sum_{j \in [n]}\vx_j\vx_j^\top\preceq Cn\Id_d$. Dropping the nonpositive variance terms in $H_U$ and using $F\cup U=[n]$ yields
\[
H_F + H_U
\le n\sum_{i \in [k]}\frac{\dvw_i^2}{\vw_i^2}
+\frac{Cn}{\sigma^2}\sum_{i \in [k]}\normtwo{\vh_i}^2.
\]
Since
$H_{{\rm prior},c}
\le A\sum_{i \in [k]}\frac{\dvw_i^2}{\vw_i^2}
+d\sum_{i \in [k]}\normtwo{\vh_i}^2$,
we obtain the desired
\[
\nabla^2V_c^F(\vth)[\vv,\vv]
\le(n+A)\sum_{i \in [k]}\frac{\dvw_i^2}{\vw_i^2}
+\Par{\frac{Cn}{\sigma^2}+d}\sum_{i \in [k]}\normtwo{\vh_i}^2
\le L\norm{\vv}_\sigma^2,
\]
using $\vw_i\ge \frac \tau 2$, $\max\{\sigma, \tau\}\le1$, and $\max\{A, d\} \le n$.
\end{proof}

We are now ready to prove Proposition~\ref{prop:molr-low-noise}. Analogously to \eqref{eq:molr-lifted-posterior}, for $\calB$ defined on Line~\ref{line:samplemlr_b} of Algorithm~\ref{alg:molr-low-noise-sample}, we define the lifted posterior over $(\vth, c) \in \calB \times \calS_k$ by
\begin{equation}\label{eq:lifted_F}\tPi^F_{\calB}(\vth, c) \defeq \frac{\ind_{\vth \in \calB}\exp(-V^F_c(\vth))}{\sum_{c' \in \calS_k} \int_{\calB}\exp(-V_{c'}^F(\vth'))\dd\vth'}.\end{equation}
The $\vth$-conditional law $\tPi_{\calB}^F(\vth \mid c)$ has density $\propto \exp(-V^F_c(\vth))\ind_{\vth \in \calB}$, and the $c$-conditional law $\tPi^F_{\calB}(c \mid \vth)$ is identical to \eqref{eq:gmm-conditional-c}. 
As in Theorem~\ref{thm:main_mlr_formal}, we implement Lines~\ref{line:samplemlr_theta} and~\ref{line:samplemlr_c} using $\xi$-conditional sampling oracles (Definition~\ref{def:gmm-conditional-oracles}), for $\xi \gets \frac{\delta}{16T}$, where $T$ is the iteration count specified on Line~\ref{line:samplemlr_T}.

\begin{algorithm}[H]
\DontPrintSemicolon
\caption{$\SampleMLR(\md,k,\delta)$}
\label{alg:molr-low-noise-sample}
\KwIn{Dataset $\md = (\vxn, \yn) \in (\R^d)^n \times \R^n$, 
number of components $k\in \N$,
failure probability $\delta\in(0,\frac 1 6)$}
$\tau\gets \frac{1}{8Ak} (\frac{\delta^2}{Ck})^{1/a}$\;
$(\bar{\vth},F,\widehat\iota_F)
\gets\PreprocessMLR(\md,k,\tau, \frac{\delta^2}{16})$\;
\If{$\bvth = \0_{k + kd}$}{
\textbf{Return: }$\mathbf1_n$\;
}
$\calB\gets\calB_\sigma(\bar{\vth},3R)$,
taking $R$ as in Algorithm~\ref{alg:molr-low-noise-preprocess} with failure probability $\frac{\delta^2}{16}$\;\label{line:samplemlr_b}
$T\gets\lceil4\log(\frac 4 {\tau\delta})\rceil$\;\label{line:samplemlr_T}
$c_0\sim\Unif(\calS_k)$\;\label{line:samplemlr_gibbs_start}
\For{$t=0,\ldots,T-1$}{
$\vth_{t+1}\sim\tPi_{\calB}^F(\cdot\mid c_t)$ as in \eqref{eq:lifted_F}\;\label{line:samplemlr_theta}
$c_{t+1}\sim\tPi_{\calB}^F(\cdot\mid\vth_{t+1})$
as in \eqref{eq:gmm-conditional-c}\;\label{line:samplemlr_c}
}\label{line:samplemlr_gibbs_end}
$\iota_j\gets\widehat\iota_j$, $j\in F$\;\label{line:samplemlr_label_start}
$\iota_j \sim $ \eqref{eq:mlr_conditional_label}
with $\vth=\vth_T$ independently for $j\in[n]\setminus F$\;
\textbf{Return: }$\{\iota^{{\rm out}}_j \defeq c_T(\iota_j)\}_{j\in[n]}$\label{line:samplemlr_label_end}
\end{algorithm}

\restatemolrlownoise*
\begin{proof}
Let $\calE'$ denote the good event in Lemma~\ref{lem:molr-low-noise-preprocessing}, with failure probability $\frac{\delta^2}{16}$.

We first bound the mixing of the Gibbs sampler in Lines~\ref{line:samplemlr_gibbs_start} to~\ref{line:samplemlr_gibbs_end}, to the stationary distribution $\tPi^F_{\calB}$. Under the event $\calE'$, by using the guarantees of Lemma~\ref{lem:molr-low-noise-preprocessing} with $R \le \frac \tau {100}$, $\sigma \le 1$, we have
\begin{equation}\label{eq:disjoint_low_noise}\min_{\vth \in \calB, i \in [k]} \vw_i \ge \frac \tau 2,\quad \Phi_c(\calB) \cap \Phi_{c'}(\calB) = \emptyset \text{ for all } (c, c') \in \calS_k \times \calS_k,\; c \neq c'. \end{equation}
Let $\vgamma_i \defeq \frac{\vbeta_i - \bar{\vbeta}_i}{\sigma}$ for all $i \in [k]$, and restrict the $\vw$ coordinates to the tangent space $\calT$ in \eqref{eq:param_space_def}. Under this change of coordinates, $\calB$ is a Euclidean ball of radius $3R$, and our assumption on $n$ ensures
\[\lam = \frac{n\tau}{8}\ge\frac{4A^2k}{\tau^2}.\]
Thus, the proof of Corollary~\ref{cor:mlr-intermediate-oracle} applies verbatim, using Lemma~\ref{lem:molr-low-noise-curvature} in place of Lemma~\ref{lem:molr-regularity}, with $V$, $V_c$ replaced by $V^F$, $V^F_c$, and accuracy parameter $\frac \delta 2$. Using Proposition~\ref{prop:ball_wc} and Lemma~\ref{lem:gmm-permutation-oracle} to implement the $\xi$-conditional sampling oracles with $\xi = \frac \delta {16T}$, we obtain on $\calE'$ that
\[\TV\Par{\Law\Par{(\vth_T, c_T) \mid \md, \bvth, F, \hiota_F }, \tPi^F_{\calB}} \le \frac \delta 4.\]
We next account for the total variation loss due to freezing the labels. Let $\Pi_{\md}^{\textup{joint}}$ denote the joint posterior of $(\vth, \iotan)$ given $\md$, and define
\[\calM \defeq\Brace{
(\Phi_c(\vth),\iotan):
\vth\in\calB, c\in\calS_k,
\iota_j=c(\widehat\iota_j) \text{ for all }j\in F},\]
taking $\calM = \emptyset$ if $\bvth = \0_{k+kd}$. In other words, $\calM$ is all parameter-label pairs in the orbit of $\calB$ that agree with $F$ up to the same permutation. Under $\calE'$, we have $(\vths, \iotan^\star) \in \calM$ by combining \eqref{eq:molr-low-noise-anchors} and \eqref{eq:molr-low-noise-estimate}. Since the output of Algorithm~\ref{alg:molr-low-noise-preprocess} is independent of $(\vths, \iotan^\star)$ given $\md$,
\[\E\Brack{\Pi^{{\rm joint}}_{\md}(\calM^c)} = \Pr\Brack{(\vths, \iotan^\star)\not\in\calM} \le 1 - \calP\Brack{\calE'} \le \frac{\delta^2}{16},\]
where the expectations are over $\md$ and the randomness of 
$(\bvth, F, \hiota_F)$ from Algorithm~\ref{alg:molr-low-noise-preprocess}. Further, the disjointness condition in \eqref{eq:disjoint_low_noise} combined with Lemma~\ref{lem:lifted_suffices} shows that an exact draw $(\vth, c)$ from \eqref{eq:lifted_F} followed by Lines~\ref{line:samplemlr_label_start} to~\ref{line:samplemlr_label_end} yields an exact sample from the label marginal of $\Pi^{{\rm joint}}_{\md}(\cdot \mid \calM)$. Combining the three above displays, and taking expectations over Algorithm~\ref{alg:molr-low-noise-preprocess}, 
\[\TV\Par{\Law\Par{\iota^{{\rm out}}_{[n]} \mid \md}, \pi} \le \frac \delta 4 + \E\Brack{\Pi^{{\rm joint}}_{\md}(\calM^c) \mid \md} + \Pr\Brack{(\calE')^c \mid \md}.\]
The last two terms above have total expectation at most $\frac{\delta^2}{8} \le \frac{3\delta^2}{4}$, so by Markov's inequality, their sum is at most $\frac{3\delta} 4$ except with probability $\le \delta$. Thus, with probability $\ge 1 - \delta$ over $\md$, the above sum is at most $\delta$ 
as required by Problem~\ref{problem:molr}, completing the correctness proof.

Finally, apart from the single call to $\LearnMLR$,
the preprocessing in Algorithm~\ref{alg:molr-low-noise-preprocess} takes $O(nkd+nd^2+kd^3)$ time. The dimensionality of our call to Proposition~\ref{prop:ball_wc} is $O(kd)$, with a condition number $ \frac L \lam = O(\tau^{-3})$, and a range bound
$L(3R)^2 = O(n)$.
Each gradient evaluation takes $O(nkd)$ time, so
Proposition~\ref{prop:ball_wc} implements each parameter
draw on Line~\ref{line:samplemlr_theta} in 
\[O\Par{\frac{nd^2k^2}{\tau^3}\log^2\Par{\frac n \delta}}\]
time. Using $T=O(\log \frac n \delta)$, this runtime over all $T$ iterations dominates the preprocessing cost and the cost of all calls to Line~\ref{line:samplemlr_c}, using 
Lemma~\ref{lem:gmm-permutation-oracle} to implement each 
permutation draw in $O(k^4\log^7(\frac k \xi))$ time. The final label draws take $O(nkd)$ time (Lemma~\ref{lem:lifted_suffices}), which also does not dominate.
\end{proof}
\section{Applications of Lemma~\ref{lem:mixture}}
\label{app:applications}

In this section, we expand upon two additional applications of the \emph{functional inequalities for mixtures} technique in Lemma~\ref{lem:mixture}, to demonstrate its versatility.

\subsection{Gaussian probit regression}
\label{app:probit}
\label{subsec:probit}

In this subsection, we show how to apply Lemma~\ref{lem:mixture} to derive mixing time guarantees for another well-studied problem in posterior sampling: Gaussian probit regression.

In probit regression, the dataset contains 
binary responses indicating whether a noisy linear prediction is nonnegative. We place a Gaussian prior on the regression coefficients and seek to sample from the posterior distribution, given observations under the following model.

\begin{model}[Gaussian probit regression]
\label{model:probit}
Let $(n, d) \in \N^2$, and fix $\mx\in\R^{n \times d}$ with rows $\vxn^\top$, $\sigma>0$, and a prior mean and covariance $(\vmu, \msig) \in\R^d, \mathbb{S}_{\succ \0}^{d \times d}$. Independently draw $\boldsymbol{\varphi}^\star\sim\Normal(\vmu,\msig)$ and $\eps^\star_1,\ldots,\eps^\star_n\overset{\iid}{\sim}\Normal(0,\sigma^2)$. We observe $\vs \in\{0,1\}^n$, where
\[
 \vs_i=\ind_{\{\vx_i^\top\boldsymbol{\varphi}^\star+\eps^\star_i\geq0\}},
 \text{ for all } i\in[n],
\]
but not $\vphi^\star$ or $\eps^\star_{[n]}$. We assume knowledge of $\mx$, $\vmu$, $\msig$, and $\sigma$.
\end{model}

Under Model~\ref{model:probit}, the binary responses $\vs$ reveal only the signs of the latent Gaussian random variables 
\[y^\star_i \defeq  \vx_i^\top\vphi^\star+\eps^\star_i, \text{ for all } i \in [n].\]
Observing $\vs$ therefore restricts $\yn^\star$ to the orthant 
\[\calC_{\vs}\defeq\{\yn\in\R^n:(2\vs_i-1)y_i\geq0\text{ for all }i\in[n]\}.\]
Albert and Chib~\cite{AC93} use the latent $\yn^\star$ to construct a Gibbs sampler for $\pi$, which we use to denote the posterior distribution under Model~\ref{model:probit} given observations $\vs$. 
The \cite{AC93} sampler alternates between sampling the regression parameter $\vphi$ given $\vs$ and a current estimate $\yn$ of the latent $\yn^\star$, and resampling the $\yn$ given $\vs$ and $\vphi$. This idea of \emph{data augmentation}, i.e., ``simulating'' latent data $\yn$ in a hierarchical Bayesian model, inspired our development of the toolkit in Section~\ref{sec:framework}, and greatly informed the approach we took in this paper.

We now set up some notation to analyze the \cite{AC93} sampler. We take $\mx$ to be fixed throughout, identify $\yn$ with $\vy \in \R^n$, and let $\sfP: \R^d \to \R^d$ be the kernel over the $\vphi$ marginal of the Gibbs sampler over $(\boldsymbol{\varphi}, \vy)$. Consistently with Section~\ref{subsec:mixture-inequalities}, each Gibbs update from $\vphi \in \R^d$ draws
\begin{equation}\label{eq:probit-gibbs}\vy \sim \Law(\vy^\star \mid \vphi^\star = \vphi, \vs),\quad \vphi' \sim \Law(\vphi^\star \mid \vy^\star = \vy),  \end{equation}
and steps to $\vphi'$. Since $\vy$ determines $\vs$, the law of $\vphi'$ in \eqref{eq:probit-gibbs} does not depend on $\vs$. 

We next describe the Gibbs sampler steps. Conditional on $(\boldsymbol{\varphi},\vs)$, the coordinates $y_i$ are independent, each with distribution $\Normal(\vx_i^\top\boldsymbol{\varphi},\sigma^2)$ truncated to $[0,\infty)$ if $\vs_i=1$ and $(-\infty,0)$ if $\vs_i=0$. For the second draw, Gaussian conditioning gives $\boldsymbol{\varphi}'\sim\Normal(\vm(\vy),\mc)$, where
\begin{equation}
 \mc \defeq \Par{\msig^{-1}+\frac 1 {\sigma^2}\mx^\top\mx}^{-1},
 \quad
 \vm(\vy) \defeq \mc\Par{\msig^{-1}\vmu+\frac 1 {\sigma^2}\mx^\top\vy}.
 \label{eq:probit-conditional}
\end{equation}
We also define the problem-specific quantity
\begin{equation}\label{eq:probit_kappa}\kappa \defeq \frac 1 {\sigma^2} \normop{\mx\msig\mx^\top}.\end{equation}
We now briefly overview the literature on posterior sampling under Model~\ref{model:probit}. Recently, \cite{LeeZ26} gave the first non-asymptotic polynomial-time mixing guarantees for this problem, using a conductance-based approach. Specifically, Theorem 3.1 of \cite{LeeZ26} proves a mixing time of $\approx 1 + \kappa$ on the Gibbs sampler, up to a doubly logarithmic overhead on the initial warmness.

A follow-up work \cite{AZ26} then directly proved a KL contraction result on the Gibbs sampler, with contraction factor $1 - \frac 1 {1 + \kappa}$ (see Eq.\ (49) in that paper). Notably, the proof of Theorem 1, \cite{AZ26} proceeded via a general approximate entropy tensorization theorem derived from \cite{AscolaniLZ26}.
We show that our Proposition~\ref{prop:gibbs_mixture} also recovers the KL contraction of Eq.\ (49), \cite{AZ26}.

\begin{corollary}
\label{cor:probit}
Under Model~\ref{model:probit}, define $\kappa$ as in \eqref{eq:probit_kappa}. Then for every $\mu \in \calP(\R^d)$,
\[
 \KL\Par{\mu\sfP \| \pi} \le \Par{1 - \frac 1 {1 + \kappa}}\KL\Par{\mu\|\pi}. 
\]
\end{corollary}

\begin{proof}
Throughout the proof, identify $\vy \in \R^n$ with $\yn$. We express
the joint posterior of $(\vy,\boldsymbol{\varphi})$ in the form \eqref{eq:joint} and apply Proposition~\ref{prop:gibbs_mixture} to the Gibbs kernel $\sfP$ in \eqref{eq:probit-gibbs}. 

To express the conditional law as an exponential tilt, let $q_{\vy}\defeq\Law(\boldsymbol{\varphi}\mid\vy)$ under Model~\ref{model:probit}. Multiplying the Gaussian prior by the likelihood of $\vy$ and expanding the quadratic gives
\[
\begin{aligned}
 q_{\vy}(\boldsymbol{\varphi})
 &\propto\exp\left(-\frac12(\boldsymbol{\varphi}-\vmu)^\top\msig^{-1}(\boldsymbol{\varphi}-\vmu)
 -\frac1{2\sigma^2}\normtwo{\vy-\mx\boldsymbol{\varphi}}^2\right)\\
 &\propto\exp\left(-\frac12\boldsymbol{\varphi}^\top\mc^{-1}\boldsymbol{\varphi}
 +\boldsymbol{\varphi}^\top\msig^{-1}\vmu\right)
 \exp\left(\frac 1 {\sigma^2}\ip{\vy}{\mx\boldsymbol{\varphi}}\right),
\end{aligned}
\]
where $\mc$ is defined in \eqref{eq:probit-conditional}. Thus, with
\begin{equation}\label{eq:probit-expfam}
 \vt(\boldsymbol{\varphi})\defeq\frac 1 {\sigma^2}\mx\boldsymbol{\varphi},
 \quad q_{\0}\defeq\Normal(\mc\msig^{-1}\vmu,\mc),
\end{equation}
we have $q_{\vy}=\calT_{\vy,\vt}q_{\0}=\Normal(\vm(\vy),\mc)$ for every $\vy\in\R^n$, where $\vm(\vy)$ is given in \eqref{eq:probit-conditional}. In particular, every tilt has finite partition function, since $\mc$ is positive definite.

Let $\nu\defeq\Law(\vy\mid\vs)$. Since $\vy$ determines $\vs$, we have $\Law(\boldsymbol{\varphi}\mid\vy,\vs)=q_{\vy}$ for $\vy\in\calC_{\vs}$. Thus the joint posterior of $(\vy,\boldsymbol{\varphi})$ given $\vs$ has density
\[
 \tpi(\vy,\boldsymbol{\varphi})=\nu(\vy)q_{\vy}(\boldsymbol{\varphi}).
\]
This places $\tpi$ in the form \eqref{eq:joint}, with $(\vw,\omega)\equiv(\vy,\boldsymbol{\varphi})$ and base measure $q_{\0}$. The tilt map is the identity, whose Jacobian is $\Id_n$, hence \eqref{eq:gammadef} holds with $\gamma\gets1$.

To verify the covariance assumption in \eqref{eq:var_assumptions}, we bound the covariance of $\vt$ in \eqref{eq:probit-expfam} uniformly over all tilts $q_{\vy}$. Set $\ma\defeq\mx\msig\mx^\top$. The definition of $\mc$ in \eqref{eq:probit-conditional} gives
\[
 (\sigma^2\Id_n+\ma)\mx\mc
 =\sigma^2\mx\msig\Par{\msig^{-1}+\frac 1 {\sigma^2}\mx^\top\mx}\mc
 =\sigma^2\mx\msig.
\]
Consequently, for every $\vy\in\R^n$,
\[
 \Cov_{q_{\vy}}[\vt]
 =\frac 1 {\sigma^4}\mx\mc\mx^\top
 =\frac 1 {\sigma^2}(\sigma^2\Id_n+\ma)^{-1}\ma
 \preceq\frac{\kappa}{\sigma^2(1 + \kappa)}\Id_n,
\]
where the last inequality uses that the eigenvalues of $\ma$ lie in $[0,\sigma^2 \kappa]$ and $u\to \frac u {\sigma^2 + u}$ is increasing on $\R_{\geq0}$. Hence $\beta\gets \frac{\kappa}{\sigma^2(1 + \kappa)}$ satisfies the covariance assumption in \eqref{eq:var_assumptions} and, by Lemma~\ref{lem:mgf_cov}, the moment-generating function assumption in \eqref{eq:ent_assumptions}.

It remains to verify the log-Sobolev assumptions for $\nu$ in \eqref{eq:ent_assumptions}. Under Model~\ref{model:probit}, $\vy=\mx\boldsymbol{\varphi}+\veps$, where $\veps \sim \calN(\0_n, \sigma^2 \id_n)$ is independent of $\boldsymbol{\varphi}$. Thus, before conditioning on $\vs$, we have $\vy\sim\Normal(\mx\vmu,\sigma^2\Id_n+\ma)$. Conditioning on $\vs$ restricts this Gaussian to $\calC_{\vs}$, so $\nu(\vy)\propto\exp(-V(\vy))$ on $\calC_{\vs}$, where
\[
\begin{aligned}
 V(\vy)&\defeq\frac12(\vy-\mx\vmu)^\top(\sigma^2 \Id_n+\ma)^{-1}(\vy-\mx\vmu),\\
 \nabla^2V(\vy)&=(\sigma^2\Id_n+\ma)^{-1}\succeq\frac1{\sigma^2(1 + \kappa)}\Id_n.
\end{aligned}
\]
The Hessian bound follows from $\ma\preceq \sigma^2 \kappa\Id_n$. Since $\calC_{\vs}$ is convex, the Bakry--\'Emery criterion~\cite[Theorem~A1]{Sch19} gives \eqref{eq:ent_assumptions} with $\lam\gets\frac 1 {\sigma^2(1 + \kappa)}$.
Proposition~\ref{prop:gibbs_mixture} applied to the Gibbs kernel $\sfP$ in \eqref{eq:probit-gibbs} now obtains the claimed contraction factor of
\[
 \frac{\lam}{\lam+\beta\gamma^2} = \frac{\frac 1 {\sigma^2(1 + \kappa)}}{\frac 1 {\sigma^2(1 + \kappa)} + \frac{\kappa}{\sigma^2(1 + \kappa)}} 
 =\frac{1}{1 + \kappa}.
\]
\end{proof}

\textbf{Other applications.} The argument in this section extends readily to a broad class of models considered commonly in econometrics, where observations (e.g., decisions made by participants in a study) constrain latent Gaussian variables to lie in a convex set. Examples of other direct applications of this argument include Tobit and ordered probit regression, as discussed in Appendix B, \cite{AZ26}. Our analysis also straightforwardly extends to capture multinomial probit models \cite{AFDZ23}, and Heckman sample selection models (e.g., the model in Section 2, \cite{vanH11} with known error covariances). We omit these derivations for brevity, as they are straightforward extensions. 

\subsection{Glauber dynamics on Ising models}
\label{subsec:ising}

In this subsection, we show how Lemma~\ref{lem:mixture} gives a simple proof of the spectral gap bound of Eldan, Koehler, and Zeitouni~\cite{EKZ22}, on Glauber dynamics in Ising models. Notably, our proof avoids stochastic localization as used by \cite{EKZ22} (and indeed, uses no stochastic calculus). In fact, we prove the strengthened KL contraction variant as shown in \cite{AJKPV21}; the proof of Theorem 1, \cite{EKZ22} follows in the same way, using Lemma~\ref{lem:mixture} with variance instead of entropy.

Let $d \in \N$ denote the number of spins, $\mj\in\R^{d\times d}$ a symmetric interaction matrix, and $\vh\in\R^d$ an external field of an Ising model. We consider sampling from the Ising distribution
\begin{equation}
 \pi(\vx)\propto\exp\left(\frac12\vx^\top\mj\vx+\vh^\top\vx\right),
 \quad \vx\in\{-1,1\}^d.
 \label{eq:ising}
\end{equation}
Writing $\vx_{-i}$ for all spins except $\vx_i$, the discrete-time Glauber kernel $\sfP$ chooses $i$ uniformly from $[d]$ and resamples $\vx_i$ from $\pi(\cdot\mid\vx_{-i})$. Its Dirichlet form \eqref{eq:dirichlet-form} is
\begin{equation}\label{eq:ising-dirichlet}
 \calE_{\sfP}(f,f)=\frac1d\sum_{i\in[d]}
 \E_{\vx\sim\pi}\Brack{\Var\Brack{f(\vx)\mid\vx_{-i}}},
 \quad f:\{-1,1\}^d\to\R.
\end{equation}

Theorem 12(a), \cite{AJKPV21} shows that, when $\mj\in \PSD^{d \times d}$ and $\normsop{\mj}<1$, the MLSI constant of $\sfP$ \eqref{eq:markov-mlsi} is at least $\frac 1 d (1-\normsop{\mj})$. We recover this bound through our framework in Lemma~\ref{lem:mixture}, and the fact that KL contraction implies an MLSI (cf.\ Lemma 2.1, \cite{BlancaCCPSV22}).

\begin{corollary}[Theorem 12(a), \cite{AJKPV21}]
\label{cor:ekz}
If $\mj\in \PSD^{d \times d}$ and $r\defeq\normsop{\mj}<1$, then for every $\mu \in \calP(\{-1,1\}^d)$,
\[
 \KL\Par{\mu\sfP \| \pi} \le \Par{1 - \frac {1 - r} d}\KL\Par{\mu\|\pi}. 
\]
\end{corollary}

\begin{proof}
Our strategy is to express $\pi$ as a mixture of product distributions, apply Lemma~\ref{lem:mixture}, Item~\ref{item:entropy_mix}, and then bound the average component entropy by entropy tensorization under product measures.

We first introduce a dual variable. Let $\mb=\mj^{\half}$ and define a joint density on $\{-1,1\}^d\times\R^d$ by
\begin{equation}\label{eq:ising-joint}
\begin{aligned}
 \tpi(\vx,\vg)
 &\propto\exp\!\left(-\frac12\normtwo{\vg}^2+\ip{\mb\vg+\vh}{\vx}\right)\\
 &=\exp\!\left(-\frac12\normtwo{\vg-\mb^\top\vx}^2\right)
 \exp\!\left(\frac12\vx^\top\mj\vx+\vh^\top\vx\right).
\end{aligned}
\end{equation}
The second line completes the square using $\mb\mb^\top=\mj$. Integrating its Gaussian factor over $\vg$ gives a constant independent of $\vx$, so the $\vx$-marginal is $\pi$ in \eqref{eq:ising}. We remark that this decomposition is the \emph{Hubbard-Stratonovich transform} used in~\cite{BB19}.

Conditioning \eqref{eq:ising-joint} on $\vg$ gives
\[
 \pi_{\vg}(\vx)\defeq\tpi(\vx\mid\vg)
 \propto\exp\!\left(\ip{\mb\vg+\vh}{\vx}\right)
 =\prod_{i\in[d]}\exp\left([\mb\vg+\vh]_i \vx_i\right).
\]
Thus each $\pi_{\vg}$ is a product distribution. Define $\pi_{\0}(\vx)\propto\exp(\vh^\top\vx)$ and $\vt(\vx)=\mb^\top\vx$; then $\pi_{\vg}$ is the exponential tilt $\calT_{\vg,\vt}\pi_{\0}$ of $\pi_{\0}$.
This gives us the mixture decomposition \eqref{eq:mixture}, with components of the form \eqref{eq:component} on $\Omega=\{-1,1\}^d$ and $\mu \gets \pi_{\0}$. Every partition function is finite because $\Omega$ is finite.

To apply Lemma~\ref{lem:mixture}, Item~\ref{item:entropy_mix}, we need a covariance bound for $\vt$ under each $\pi_{\vg}$ and a log-Sobolev inequality for $\nu$, as specified in \eqref{eq:ent_assumptions}. We first bound the covariance. For every $\vg\in\R^d$, the spins under $\pi_{\vg}$ are independent and satisfy
\[
 \E_{\pi_{\vg}}[\vx_i]
 =\frac{\exp([\mb\vg+\vh]_i)-\exp(-[\mb\vg+\vh]_i)}
 {\exp([\mb\vg+\vh]_i)+\exp(-[\mb\vg+\vh]_i)}
 =\tanh([\mb\vg+\vh]_i).
\]
Since $\vx_i^2=1$, we have $\Var_{\pi_{\vg}}[\vx_i]=1-\tanh^2([\mb\vg+\vh]_i)$. Independence therefore gives
\begin{equation}\label{eq:ising-covariance}
 \Cov_{\pi_{\vg}}[\vt]
 =\mb^\top\diag\Par{\left\{1-\tanh^2([\mb\vg+\vh]_i)\right\}_{i\in[d]}}\mb\preceq\mb^\top\mb=\mj\preceq r\Id_d,
\end{equation}
where the first inequality uses $1-\tanh^2(u)\leq1$.

Next, to verify the log-Sobolev assumption for the mixing measure $\nu$ in \eqref{eq:ent_assumptions}, we bound the Hessian of its negative log-density. Summing \eqref{eq:ising-joint} over $\vx$ gives
\[
\begin{aligned}
 \nu(\vg)
 &=\sum_{\vx\in\{-1,1\}^d}\tpi(\vx,\vg)\\
 &\propto \exp\left(-\frac12\normtwo{\vg}^2\right)
 \prod_{i\in[d]}\sum_{\vx_i\in\{-1,1\}}\exp\left([\mb\vg+\vh]_i \vx_i\right)\\
 &=\exp\left(-\frac12\normtwo{\vg}^2\right)
 \prod_{i\in[d]} 2\cosh([\mb\vg+\vh]_i).
\end{aligned}
\]
Writing $\nu\propto \exp(-V)$, we have
\[
 V(\vg)=\frac12\normtwo{\vg}^2-\sum_{i\in[d]}\log\bigl(2\cosh([\mb\vg+\vh]_i)\bigr).
\]
Differentiating $V$ and using \eqref{eq:ising-covariance} gives
\[
\begin{aligned}
 \nabla^2V(\vg)
 &=\Id_d-\mb^\top\diag\Par{\left\{1-\tanh^2([\mb\vg+\vh]_i)\right\}_{i\in[d]}}\mb=\Id_d-\Cov_{\pi_{\vg}}[\vt]\succeq(1-r)\Id_d.
\end{aligned}
\]
Since $1-r>0$, the Bakry-\'Emery criterion (Theorem~A1,~\cite{Sch19}) gives the log-Sobolev inequality for $\nu$ in \eqref{eq:ent_assumptions} with $\lam=1-r$. Applying Lemma~\ref{lem:mixture}, Item~\ref{item:entropy_mix}, to $\pi$ with $(\mu,\beta,\lam)\gets(\pi_0,r,1-r)$ gives
\begin{equation}\label{eq:ising-mixture-variance}
 \Ent_\pi[f]\leq\left(1+\frac{r}{1-r}\right)
 \E_{\vg\sim\nu}\Brack{\Ent_{\pi_{\vg}}[f]}
 =\frac1{1-r}\E_{\vg\sim\nu}\Brack{\Ent_{\pi_{\vg}}[f]}.
\end{equation}

To conclude from \eqref{eq:ising-mixture-variance}, it remains to compare the average component entropy, $\E_{\vg\sim\nu}[\Ent_{\pi_{\vg}}[f]]$, to the entropy of $\sfP f$. Since each $\pi_{\vg}$ is a product distribution, we use the tensorization of entropy principle from Section 3, \cite{BBLM05}: every product distribution $\mu$ on $\{-1,1\}^d$ satisfies
\begin{equation}\label{eq:ising-product-variance}
 \Ent_\mu[f]\leq\sum_{i\in[d]}
 \E_{\vx\sim\mu}\Brack{\Ent\Brack{f(\vx)\mid\vx_{-i}}},
 \quad f:\{-1,1\}^d\to\R_{>0}.
\end{equation}

Applying \eqref{eq:ising-product-variance} with $\mu\gets\pi_{\vg}$ and averaging over $\vg\sim\nu$ gives
\begin{equation}\label{eq:product_tensorize}
 \E_{\vg\sim\nu}\Brack{\Ent_{\pi_{\vg}}[f]}
 \leq\sum_{i\in[d]}
 \E_{(\vx,\vg)\sim\tpi}\Brack{\Ent\Brack{f(\vx)\mid\vg,\vx_{-i}}}
 \leq\sum_{i\in[d]}
 \E_{\vx\sim\pi}\Brack{\Ent\Brack{f(\vx)\mid\vx_{-i}}}.
\end{equation}
On the other hand, let $\sfP_i$ be the operator that resamples the $i^{\text{th}}$ coordinate, so that
\[\sfP_i f(\vx) = \E[f(\vx) \mid \vx_{-i}]. \]
By conditional decomposition of the entropy, we also have
\[\Ent_\pi[f] = \Ent_\pi[\sfP_i f] + \E_{\vx \sim \pi}[\Ent[f(\vx) \mid \vx_{-i}]]. \]
Finally, combining the above display with convexity of entropy and $\sfP = \frac 1 d \sum_{i \in [d]} \sfP_i$ yields
\begin{align*}
\Ent_\pi[\sfP f] &\le \frac 1d \sum_{i \in [d]} \Ent_\pi[\sfP_i f] \\
&= \Ent_\pi[f] - \frac 1d \sum_{i \in [d]} \E_{\vx \sim \pi}\Brack{\Ent[f(\vx)\mid \vx_{-i}]} \\
&\le \Par{1 - \frac{1 - r}{d}} \Ent_\pi[f],
\end{align*}
where we used \eqref{eq:ising-mixture-variance} and \eqref{eq:product_tensorize} in the last inequality. The conclusion follows by taking $f \gets \frac{\mu}{\pi}$.
\end{proof}

We note that Corollary~\ref{cor:ekz} also extends to Ising models with an additive spectral gap of $r < 1$, because 
replacing $\mj$ with $\mj-\lambda_{\min}(\mj)\Id_d$ leaves $\pi$ unchanged, cf.\ Section 2, \cite{EKZ22}.

\end{document}